%% file: main.tex
\documentclass[11pt,letterpaper]{cmu}

\usepackage[utf8]{inputenc}
\usepackage[T1]{fontenc}
\usepackage{lmodern}
\usepackage{microtype}
\microtypecontext{spacing=nonfrench}

\usepackage[comma,numbers,sort,compress]{natbib}
\usepackage[all]{hypcap}
\usepackage{caption}
\usepackage{url}
\hypersetup{
    colorlinks=true,
    linkcolor=magenta,
    citecolor=magenta,
    urlcolor=brown,
    anchorcolor=magenta
}

\usepackage{amsmath}
\usepackage{amssymb}
\usepackage{amsfonts}
\usepackage{amsthm}
\usepackage{mathtools}
\usepackage{mathrsfs}
\usepackage{nicefrac}
\usepackage{dsfont}
\usepackage{bbm}

\input{math_commands.tex}

\newcommand{\x}{\mathbf{x}}

\usepackage{graphicx}
\usepackage{wrapfig}
\usepackage{subcaption}
\usepackage{caption}
\usepackage{booktabs}
\usepackage{multirow}
\usepackage{tabularx}
\usepackage[export]{adjustbox}
\usepackage{float}
\usepackage{placeins}

\usepackage[table]{xcolor}

\definecolor{myblue}{RGB}{224,240,255}
\definecolor{lightblue}{rgb}{0.22,0.45,0.70}

\definecolor{deepblue}{rgb}{0,0,0.5}
\definecolor{deepred}{rgb}{0.6,0,0}
\definecolor{deepgreen}{rgb}{0,0.5,0}

\definecolor{rliableolive}{HTML}{BBCC33}
\definecolor{rliableblue}{HTML}{77AADD}
\definecolor{rliablered}{HTML}{EE8866}
\definecolor{figurebackground}{HTML}{F9F8F3}

\definecolor{lightbluez}{RGB}{187,214,238}
\definecolor{lightorangez}{RGB}{247,202,172}

\definecolor{highlightmistake}{RGB}{255,179,179}
\definecolor{highlightcorrect}{RGB}{179,255,179}

\theoremstyle{plain}

\theoremstyle{definition}

\theoremstyle{remark}

\usepackage{algorithm}
\usepackage{algorithmic}

\usepackage{enumitem}
\usepackage{xspace}
\usepackage{setspace}
\usepackage{verbatim}
\usepackage{pifont}
\usepackage{soul}
\usepackage{fancyvrb}
\usepackage{tikz}

\newcommand{\ignore}[1]{}

\usepackage[textsize=tiny]{todonotes}

\usepackage[capitalize,noabbrev]{cleveref}

\Crefformat{equation}{#2Eq.\;(#1)#3}
\Crefformat{figure}{#2Figure #1#3}
\Crefformat{assumption}{#2Assumption #1#3}
\Crefname{assumption}{Assumption}{Assumptions}

\usepackage[most,skins,theorems]{tcolorbox}
\tcbuselibrary{listings,breakable,skins}

\tcbset{
  aibox/.style={
    before upper={\setlist[itemize]{itemsep=0.2pt}},
    width=\linewidth,
    top=7pt,
    bottom=2pt,
    colback=rliableolive!15!white,
    colframe=black,
    colbacktitle=black,
    enhanced,
    center,
    attach boxed title to top left={
        yshift=-0.1in,
        xshift=0.15in
    },
    boxed title style={
        boxrule=0pt,
        colframe=white
    },
  }
}

\newtcolorbox{AIbox}[2][]{aibox,title=#2,#1}

\newtcolorbox{analysisbox}[1][]{
    enhanced jigsaw,
    colback=white,
    colframe=blue!75!black,
    fonttitle=\bfseries,
    boxsep=5pt,
    left=5pt,
    right=5pt,
    top=5pt,
    bottom=5pt,
    title=#1,
}

\newtcolorbox{examplebox}[1]{
    enhanced,
    breakable,
    colback=gray!3,
    colframe=gray!45,
    boxrule=0.5pt,
    arc=2pt,
    left=8pt,
    right=8pt,
    top=6pt,
    bottom=6pt,
    fonttitle=\small\bfseries,
    colbacktitle=gray!12,
    coltitle=black,
    title={#1},
    fontupper=\small,
    after skip=10pt
}

\newtcblisting{promptbox}[1]{
    enhanced,
    breakable,
    listing only,
    listing options={
        basicstyle=\footnotesize\ttfamily,
        breaklines=true,
        columns=fullflexible,
        keepspaces=true,
        showstringspaces=false,
        mathescape=false,
        breakautoindent=false,
        breakindent=0pt,
    },
    colback=gray!3,
    colframe=gray!45,
    boxrule=0.5pt,
    arc=2pt,
    left=8pt,
    right=8pt,
    top=6pt,
    bottom=6pt,
    fonttitle=\small\bfseries,
    colbacktitle=gray!12,
    coltitle=black,
    title={#1},
    after skip=10pt,
}

\usepackage{listings}

\title{Scaling Test-Time Compute by Learning to\\ Orchestrate Exploration}

\title{Training Language Models to Orchestrate Their Own Exploration}

\author[1]{Ian Wu}
\author[1]{Yuxiao Qu}
\author[1]{Amrith Setlur}
\author[2]{Shilun Li}
\author[2]{Xuandi Ren}
\author[3]{Satyaki Chakraborty}
\author[2]{Venkatesan Guruswami}
\author[1]{Aviral Kumar}

\affil[1]{Carnegie Mellon University}
\affil[2]{University of California, Berkeley}
\affil[3]{Amazon AGI SF Lab}

\correspondingauthor={ianwu@andrew.cmu.edu}
\coderepository={https://github.com/IanYHWu/LOrE}
\projectwebsite={https://cmu-aire.github.io/LOrE}

\date{}

\begin{document}

\newcommand{\methodname}{\texttt{\textbf{LOrE}}}
\newcommand{\ak}[1]{\textcolor{red}{[AK: #1]}}
\newcommand{\shilun}[1]{\textcolor{blue}{[SL: #1]}}
\newcommand{\xuandi}[1]{\textcolor{magenta}{[XR: #1]}}

\maketitle

\setlength{\textfloatsep}{8pt}
\setlength{\belowcaptionskip}{0pt}

\begin{figure}[h]
\vspace{-1.4cm}
    \centering
    \begin{subfigure}[c]{0.67\textwidth}
     \captionsetup{font=small,skip=2pt}
        \centering
        \includegraphics[width=0.99\linewidth]{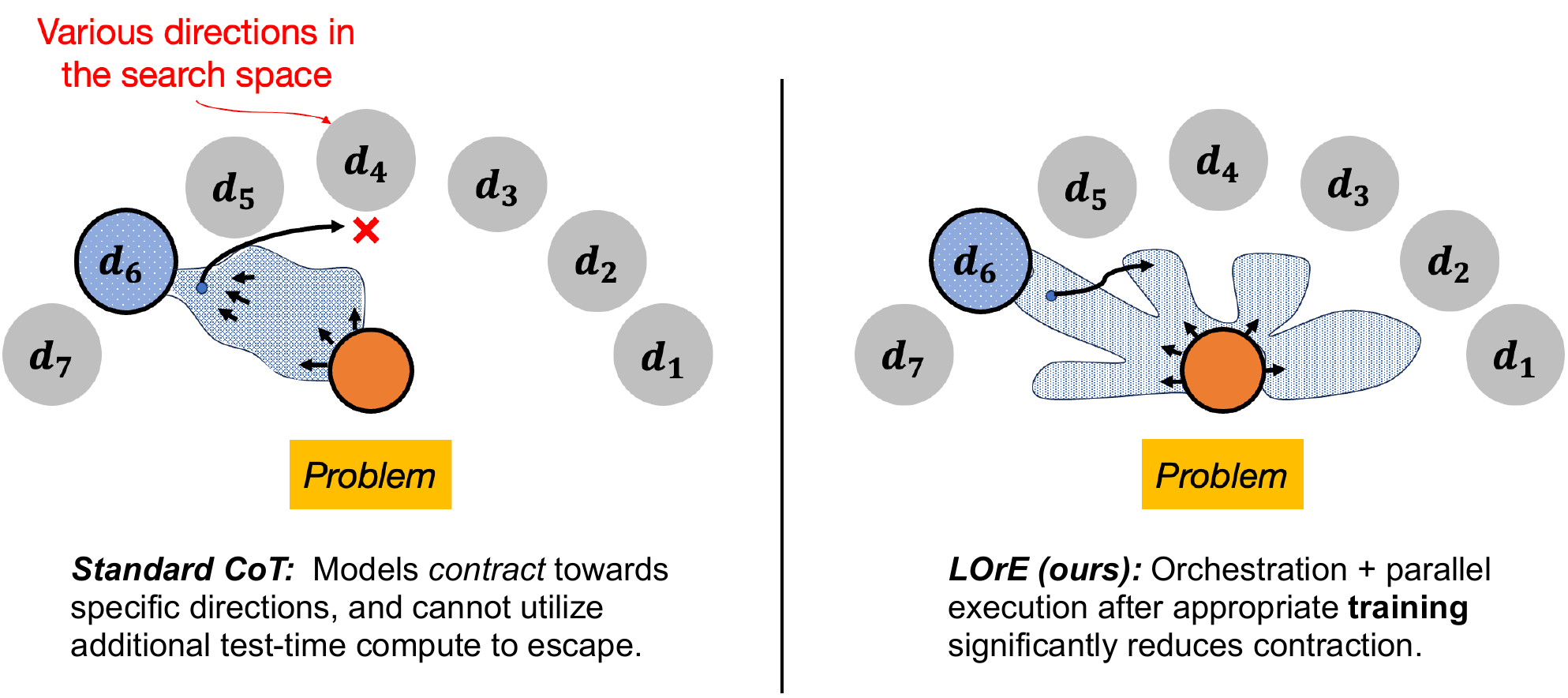}
        \caption*{}
    \end{subfigure}~~\hfill~~
    \begin{subfigure}[c]{0.31\textwidth}
     \captionsetup{font=small,skip=2pt}
        \centering
        \raisebox{-0.3cm}[\height][\depth]{\includegraphics[width=0.99\linewidth]{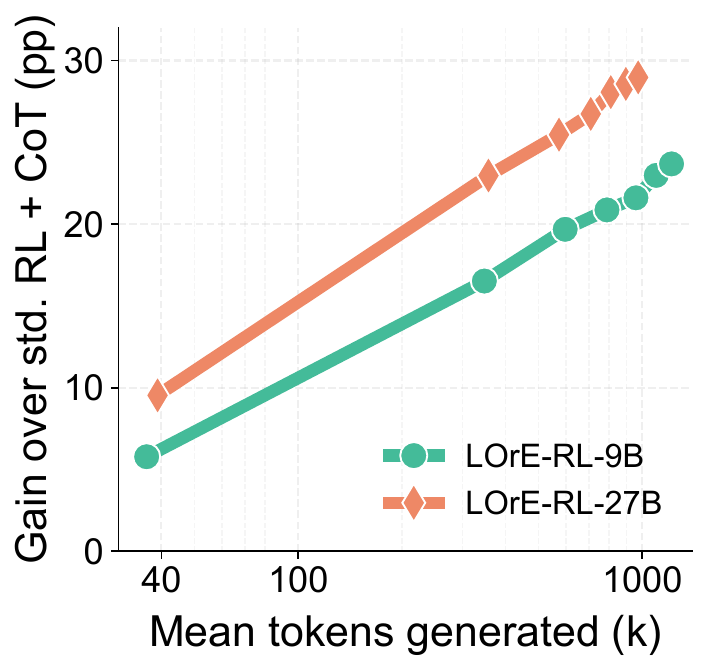}}
        \caption*{}
    \end{subfigure}
    \vspace{-0.5cm}
    \caption{\footnotesize{
    \textbf{\emph{(Left) Illustration of exploration contraction.}}
    With standard CoT reasoning, LLMs increasingly commit to existing approaches rather than exploring new directions. \methodname{} trains an orchestrator LLM to spend test-time compute exploring, and delegates the resulting directions to executor LLMs. This significantly reduces exploration contraction.
    \textbf{\emph{(Right) Test-time scaling of \methodname{}-trained models.}}
    Plot of performance gains over the corresponding models trained with standard RL and evaluated with CoT inference, averaged across TCSBench, ArxivMath, and IMO-ProofBench. \methodname{} enables models to scale test-time compute on difficult reasoning problems by improving exploration and reducing exploration contraction.
    }}
    \label{fig:main_fig}
    \vspace{-0.1cm}
\end{figure}

{\absfont \textbf{Abstract:} LLMs have become increasingly capable of solving difficult problems, with much of this progress driven by scaling test-time compute through chain-of-thought (CoT) reasoning. However, we find that as generated CoT grows longer, an increasing fraction of computation is spent developing and refining approaches already pursued earlier in the same CoT, rather than exploring new directions. We call this phenomenon \emph{exploration contraction}. Multi-agent orchestration offers a promising way to sustain further exploration: an orchestrator explicitly reasons about which directions to explore, while separate agents execute these directions in parallel. However, we find that existing LLMs struggle to orchestrate exploration effectively. They often spend substantial compute solving problems themselves, propose redundant directions, and terminate exploration prematurely, and these pathologies do not reduce as we scale model size. Consequently, multi-agent orchestration with existing LLMs yields only minor improvements over simple CoTs. To address this, we introduce \methodname{} (\emph{Learning to Orchestrate Exploration}), a two-stage procedure for training an orchestrator LLM to coordinate multi-agent exploration. We first midtrain the model on synthetic rollouts designed to instill effective orchestration behaviors. We then optimize the orchestrator via multi-turn RL, combining downstream task rewards with an exploration bonus. Our 9B and 27B orchestrators trained with \methodname{} sustain broader exploration and continue improving performance as test-time compute scales beyond 1M tokens on research-level benchmarks in computer science, mathematics, and the natural sciences.}

\input{sections/introduction}
\input{sections/related_work}

\input{sections/exploration}

\input{sections/synthetic}

\input{sections/training}

\input{sections/discussion}

\input{sections/conclusion}

\input{sections/extras}
\bibliography{iclr2027_conference}

\appendix
\hypersetup{allcolors=blue}
\input{sections/appendix}

\end{document}

%% file: math_commands.tex
\usepackage{amsmath,amsfonts,bm}

\def\eqref#1{equation~\ref{#1}}

\def\1{\bm{1}}

\DeclareMathAlphabet{\mathsfit}{\encodingdefault}{\sfdefault}{m}{sl}
\SetMathAlphabet{\mathsfit}{bold}{\encodingdefault}{\sfdefault}{bx}{n}



%% file: sections/introduction.tex
\vspace{-0.2cm}
\section{Introduction}
\label{sec:introduction}
\vspace{-0.2cm}

The most difficult reasoning problems often involve vast search spaces, where promising approaches are difficult to identify and solutions may require discovering unexpected connections between ideas~\citep{feng2026towards}. Solving them requires substantial \emph{exploration}: a model may need to try many strategies, rule out unproductive ones, and use what it learns from one approach to guide another. There are two complementary axes to improve this exploration. First, pretraining can equip models with richer abstractions and knowledge, which enables them to recognize and pursue more promising approaches directly. Second, mid- or post-training can teach models how to allocate test-time compute, whether through longer chains of thought (CoT)~\citep{wei2022chain} or by coordinating multiple agents in parallel. While improvements in base models have been a major driver of recent advances in reasoning~\citep{pachocki2026perplexity}, our focus is directed towards the second axis: given a fixed base model, how much further can we improve its reasoning by training it to explore, and what form should this exploration take?

We start by asking whether training models to generate longer CoTs suffices to sustain exploration, as, in principle, a CoT can implement an arbitrarily long search process. In practice, however, outcome-based supervision offers us little explicit control over how models allocate test-time compute. In particular, current post-training rewards reaching a correct answer within a finite budget, which encourages models to settle on promising approaches and spend their remaining tokens refining, verifying, or repairing them. We refer to this tendency to concentrate computation on previously established approaches as \emph{exploration contraction}\footnote{This notion of contraction is analogous to the notion of ``idea basins'' that has appeared in concurrent literature~\citep{cai2026forkandflushescapingideabasins}.}. In Section~\ref{sec:cot-contract}, we find that the fraction of CoT reasoning devoted to new high-level directions falls sharply with depth, consistent with prior observations~\citep{xu2026unveiling}. Later reasoning also becomes increasingly local, with recent context substantially more informative than earlier reasoning. Importantly, contraction is not always undesirable: developing and refining a promising approach is often necessary to complete a solution. The challenge then is knowing when to move beyond an existing approach and explore qualitatively different approaches instead. How can we enable models to make these exploratory ``jumps'' while also preserving their ability to fully develop promising solutions?


One natural approach is to distribute reasoning across multiple model calls, which allows each call to develop an approach coherently while providing opportunities to explore different directions across calls. Reasoning harnesses can be used to coordinate these model calls through operations such as parallel sampling, sequential compaction, and aggregation~\citep{reasoning_cache,rsa}. While these harnesses enable test-time scaling beyond a single CoT, we find that the rate at which new directions emerge still declines sharply as more compute is spent (Section~\ref{sec:harness-contract}). We hypothesize that this is because the discovery of new directions remains implicit within individual CoTs, rather than being explicitly coordinated across reasoning attempts. This motivates \emph{multi-agent orchestration} as a natural approach to sustaining exploration, where an orchestrator explicitly reasons about which complementary directions to explore, delegates their execution to parallel agents, and uses their findings to guide subsequent exploration.

\textbf{Can current LLMs serve as effective orchestrators?} We find that they often spend substantial compute solving the problem themselves before delegating, propose redundant directions, and terminate exploration prematurely (Section~\ref{sec:lore-harness}). Moreover, simply scaling model size does not appear to reliably improve these orchestration behaviors, even though larger models are better at problem solving themselves. This motivates \methodname{} (Learning to Orchestrate Exploration), a procedure for training LLMs to orchestrate exploration. First, we midtrain the model on synthetic exploration rollouts that demonstrate effective orchestration behaviors, e.g., focusing on exploration rather than direct problem-solving, proposing good directions, and sustaining exploration across turns (Section~\ref{sec:synthetic}). We then optimize the model through multi-turn RL with task reward and an exploration bonus to encourage productive exploration.

We train 9B and 27B orchestrators with \methodname{}, using training problems drawn from theoretical computer science and mathematics datasets, and evaluate them on challenging research-level computer science and mathematics benchmarks, as well as out-of-domain natural science reasoning tasks. We find that \methodname{} training enables substantial test-time scaling, with performance continuing to improve beyond one million generated tokens. Our subsequent analysis further shows that: \textbf{(1)} the trained orchestrators exhibit substantially improved orchestration behaviors (Section~\ref{sec:main-results}); \textbf{(2)} both behavioral midtraining and multi-turn RL are necessary, with neither stage alone nor standard reasoning RL or existing multi-agent RL methods able to match the full \methodname{} recipe (Section~\ref{sec:additional}); and \textbf{(3)} improved exploration and diversity of directions are directly responsible for \methodname{}'s gains (Section~\ref{sec:discussion}).

%% file: sections/related_work.tex
\vspace{-0.3cm}
\section{Related Work}
\label{sec:related_work}
\vspace{-0.2cm}

\textbf{Test-time compute and reasoning harnesses.}
Early approaches to scaling test-time compute largely viewed exploration through the lens of stochastic sampling: a model explores by generating diverse candidate solutions, which are then selected or aggregated through methods such as best-of-$N$ and majority voting~\citep{cobbe2021verifiers,wang2023selfconsistency,brown2024monkeys,wu2025betterinstructionfollowingminimumbayes}. Rather than sampling complete solutions independently, other early approaches instead perform search over intermediate reasoning states and allow exploration to branch from these partial solutions~\citep{yao2023tree,hao2023rap,zhou2024lats}. However, such methods still largely depend on sampling a successful reasoning path within a single reasoning trace. To overcome this limitation, a complementary line of work investigates how to extend reasoning over longer horizons by allowing additional computation to build upon previous attempts. Approaches include iterative refinement~\citep{madaan2023selfrefine,qu2024recursive,kumar2024training}, budget forcing~\citep{muennighoff2025s1}, and adaptive allocation of sequential and parallel compute~\citep{snell2025scaling}. More recent approaches support longer or more structured inference through repeated model calls, compaction, and aggregation~\citep{composer2,reasoning_cache,rsa,deepseekmathv2,qednano}, while Recursive Language Models (RLMs)~\citep{zhang2025rlm} further generalize this paradigm by allowing models to recursively decompose problems and invoke additional model calls. Although these approaches substantially expand the amount of test-time compute used by the model, the discovery of new problem-solving directions remains largely driven by the CoTs generated within individual model calls. As we show in Section~\ref{sec:exploration}, these CoTs tend to contract toward previously established approaches, which in turn limits the extent to which additional computation enables exploration of different regions of the search space. This motivates our focus on explicitly learning to direct exploration across model calls, rather than relying on new directions to emerge implicitly through sampling or continued reasoning.

\textbf{Multi-agent RL and orchestration.}
Another line of work studies how multiple LLMs can jointly allocate computation to solve tasks, including through multi-agent debate, mixture-of-agents, and multi-agent training~\citep{du2024debate,wang2025moa,motwani2024malt,park2025maporl}. Methods such as APR~\citep{pan2025apr} and PARL~\citep{kimi2026k25} learn to coordinate parallel reasoning through adaptive subagent invocation and delegation, while others train shared policies for recursive delegation~\citep{gandhi2026recursiveagentoptimization} or task decomposition and tool selection~\citep{paramanager,toolorchestra}. These approaches often consider tasks such as browsing or software engineering, where problems admit relatively natural decompositions into independent subtasks. Here, models already have access to easy priors for identifying and delegating subtasks, with training primarily aiming to improve the coordination and utilization of parallel compute. In contrast, our work considers open-ended reasoning problems where promising directions of exploration are not known in advance and must be identified by the model on the fly. We find that existing LLMs struggle to exhibit the behaviors required for effective exploration orchestration, often solving problems themselves rather than delegating, proposing redundant directions, or terminating prematurely (Section~\ref{sec:lore-harness}). Our direct comparison with PARL-style training (Section~\ref{sec:ablations}) further demonstrates that existing parallel-agent RL architectures do not readily induce these behaviors in our setting. Thus, while \methodname{} shares architectural similarity with prior multi-agent RL methods, our central contribution is to study and train the distinct behaviors required to sustain productive exploration on long-horizon reasoning tasks.

\textbf{Exploration on hard problems.}
Recent work identifies exploration within CoTs as a major bottleneck when solving difficult, long-horizon reasoning tasks~\citep{setlur2026e3,setlur2026prefixrl,qu2026pope,li2026questa}. Prior work addresses this through prompt-length curricula~\citep{setlur2026e3}, hint-guided training~\citep{li2026questa,qu2026pope,zhang2026bread}, or selectively optimizing high-entropy tokens within the CoT~\citep{wang2025beyond}. However, sustaining exploration over long reasoning horizons remains challenging. In particular, \citet{xu2026unveiling} find that uncertainty decreases as reasoning progresses, consistent with our observation that CoTs increasingly concentrate on previously established approaches rather than exploring new directions. Concurrently, \citet{cai2026forkandflushescapingideabasins} identify ``idea basins'' in long-horizon autoresearch agents, and find that agents often  become stuck in localized regions of the solution space. They propose periodically forking trajectories and resetting conversational context to encourage exploration beyond these basins. Together, these findings point to a common challenge: additional test time compute does not necessarily lead to exploration of new directions. We instead study how to sustain exploration \emph{across} coordinated reasoning trajectories by explicitly training an orchestrator to allocate test-time compute toward complementary directions rather than repeatedly revisiting the same regions of the search space.

%% file: sections/exploration.tex
\vspace{-0.2cm}
\section{Exploration through Orchestration}
\label{sec:exploration}
\vspace{-0.2cm}

Much of the success of modern reasoning models has come from scaling chain-of-thought (CoT) reasoning, which enables LLMs to explore possible solutions through a sequential process of proposing approaches, developing them, backtracking, and verification~\citep{gandhi2025cognitivebehaviorsenableselfimproving}. But can this process sustain effective exploration as test-time compute increases? In this section, we investigate this question by first examining how the diversity of problem-solving directions evolves over the course of autoregressive CoT generation. We then ask whether reasoning harnesses, which extend computation through mechanisms such as parallel sampling, aggregation, and sequential refinement, can sustain exploration over longer horizons.

\textbf{A dataset of research-level TCS proof problems.} To study exploration on challenging, previously unseen reasoning problems, we construct \textbf{TCSBench}, a benchmark of research-level theoretical computer science (TCS) problems derived from recent research papers. Our pipeline extracts proofs from papers published in 2026 at major TCS conferences, and then converts them into self-contained proof-writing and proof-strategy problems, each accompanied by a reference solution and grading rubric. The resulting benchmark contains 120 problems drawn from 60 papers. These problems provide a challenging setting for studying exploration, where solving a problem may require identifying and developing difficult proof techniques not covered fully by the base model. Further details are provided in  Appendix~\ref{app:tcsbench}.

\vspace{-0.2cm}
\subsection{Exploration within CoTs Tends to Contract}
\label{sec:cot-contract}
\vspace{-0.1cm}

\begin{figure}[!t]
    \centering
    \vspace{-0.2cm}
    \includegraphics[width=0.95\textwidth]{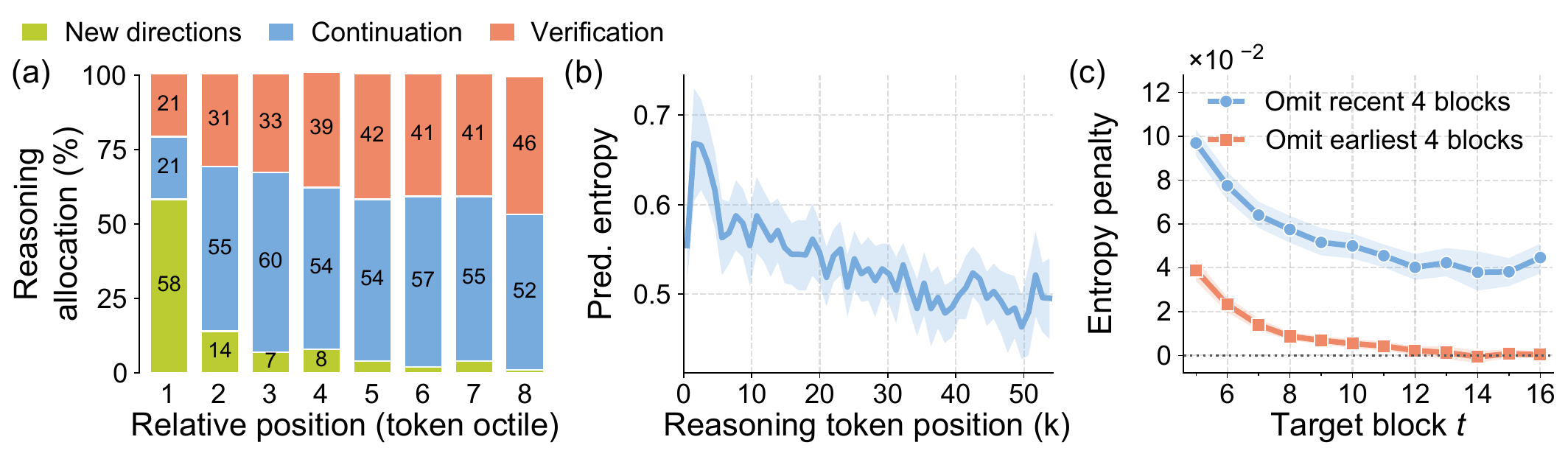}
    \vspace{-0.2cm}
\caption{\footnotesize{\emph{\textbf{Understanding exploration contraction.}}
\textbf{(a)} The share of reasoning devoted to new directions by incorrect CoT traces on TCSBench declines, while continuation and verification increase.
\textbf{(b)} Next-token entropy, measured in 1,024-token windows, generally decreases with token position.
\textbf{(c)} Removing either four recent or four earliest 4,096-token blocks incurs a diminishing entropy penalty with reasoning depth. Recent blocks remain more predictive than equally sized distant context.}}
    \label{fig:reasoning-uncertainty-exploration}
\end{figure}

\textbf{CoTs devote progressively less reasoning to new directions.} We first examine how the exploration of new problem-solving directions changes with CoT depth. We define a direction as a distinct, high-level, single line of work toward solving the problem or (more typically) a substantial subproblem. A direction may either start from scratch or build on previous directions and their findings. In principle, an autoregressive reasoning process can introduce new directions --- that is, directions encoding qualitatively new strategies for making progress on the problem or a subproblem --- at any point in its trajectory. But does it continue doing so as additional computation is spent? Or is compute mostly spent continuing, refining or verifying existing directions instead? To investigate this, we sample Qwen3.5-9B~\citep{qwen3.5} reasoning trajectories on TCSBench, select only incorrect trajectories (those scoring $<5/7$) and divide each into eight equal-token segments or \emph{token octiles}. We then prompt GPT-6.1-Sol to identify the high-level directions contained inside each segment, and then to label each direction as belonging to one of three categories: \textbf{(a)} \emph{New Directions}, which introduce either a qualitatively different approach to solving the problem or a major subproblem; \textbf{(b)} \emph{Continuation}, which further develops and refines an established direction without introducing a change in the high-level approach; and \textbf{(c)} \emph{Verification}, checking and then correcting previous work. We focus on substantive, high-level reasoning moves rather than individual calculations or minor modifications to an existing approach. See Appendix~\ref{app:direction-analysis} for further details.

We illustrate our findings in Figure~\ref{fig:reasoning-uncertainty-exploration}(a). We find that the proportion of reasoning spent exploring new directions falls from $58\%$ in the first octile to less than $5\%$ in the last, while continuation and verification become increasingly dominant. We refer to this tendency for computation to become progressively concentrated on previously established approaches as \emph{exploration contraction}. This decline is particularly notable because the model ultimately fails to solve these problems: even when its current approach is unsuccessful, it increasingly devotes computation to developing and verifying established directions rather than exploring alternatives. This suggests that exploration contraction still persists even when discovering a different high-level approach might be necessary for further progress.

\textbf{Later CoT predictions become more predictable and increasingly local.} Next, we investigate whether this semantic contraction is accompanied by changes in token-level predictability. Specifically, we ask whether later reasoning becomes more predictable under the model, and whether its predictions depend more strongly on recent rather than distant reasoning context. For the full-history entropy plot in Figure~\ref{fig:reasoning-uncertainty-exploration}(b), we average predictive entropy in non-overlapping 1,024-token windows. For the context-omission experiment in Figure~\ref{fig:reasoning-uncertainty-exploration}(c), we partition each CoT into non-overlapping blocks of 4,096 tokens. For each target block $b_i$, we teacher-force the observed tokens and measure their average next-token entropy under the full preceding context. We then remove either the $g=4$ immediately preceding blocks or the earliest $g$ preceding blocks and recompute the average predictive entropy on the same target tokens. We denote the resulting changes relative to the full-context entropy by $\Delta H_i^{\mathrm{recent}}(g)$ and $\Delta H_i^{\mathrm{early}}(g)$, respectively. The original problem $\x$ is always retained. See Appendix~\ref{app:tok-contraction} for formal definitions, implementation details, and results for other values of $g$.

We illustrate our results in Figures~\ref{fig:reasoning-uncertainty-exploration}(b) and (c). First, we find that full-context entropy decreases with reasoning depth, indicating that the model's next-token distribution becomes increasingly predictable. Second, removing recent context incurs a consistently larger entropy penalty than removing the same number of earliest blocks, which suggests that later predictions depend more strongly on recent reasoning than on equally sized portions of distant context. Third, the penalty from removing either recent or early context also decreases with depth: deleting a fixed amount of preceding reasoning becomes less consequential later in the trajectory, even when the deleted blocks immediately precede the target. Thus, later reasoning becomes more predictable and less sensitive to the removal of individual portions of its preceding context, while remaining more dependent on recent than distant reasoning. These findings are consistent with related observations by \citet{aghajohari2026markovian}, and we further observe similar trends using token NLL instead of predictive entropy (Appendix~\ref{app:tok-contraction}). Taken together with our direction-level analysis, these results paint a picture of exploration contraction: as reasoning progresses, models concentrate on established approaches, with subsequent reasoning becoming locally dependent on recent context.

\textbf{Why does CoT exploration contract?} An appealing mental model is to view CoT reasoning as a sequential search process over different regions of the solution space, as illustrated in Figure~\ref{fig:main_fig} (left), with each region representing a different high-level approach to solving the problem. As a CoT expends more computation developing one approach, a ``jump'' to a substantially different region may become increasingly difficult to generate as a natural continuation of the existing reasoning. One possible explanation is that natural pretraining and midtraining data provide relatively few examples of long reasoning trajectories that repeatedly abandon established approaches to explore qualitatively different ones. This tendency may be further reinforced by outcome-reward RL: as reasoning progresses, a newly initiated approach has progressively less remaining token budget in which to yield a  solution. Thus, outcome-based optimization may favor continued exploitation of established directions over further exploration.

\vspace{-0.25cm}
\subsection{Do Harnesses Fix CoT Contraction?}
\label{sec:harness-contract}
\vspace{-0.2cm}

\begin{wrapfigure}{r}{0.3\textwidth}
    \centering
    \vspace{-1.0cm}
    \includegraphics[width=\linewidth]{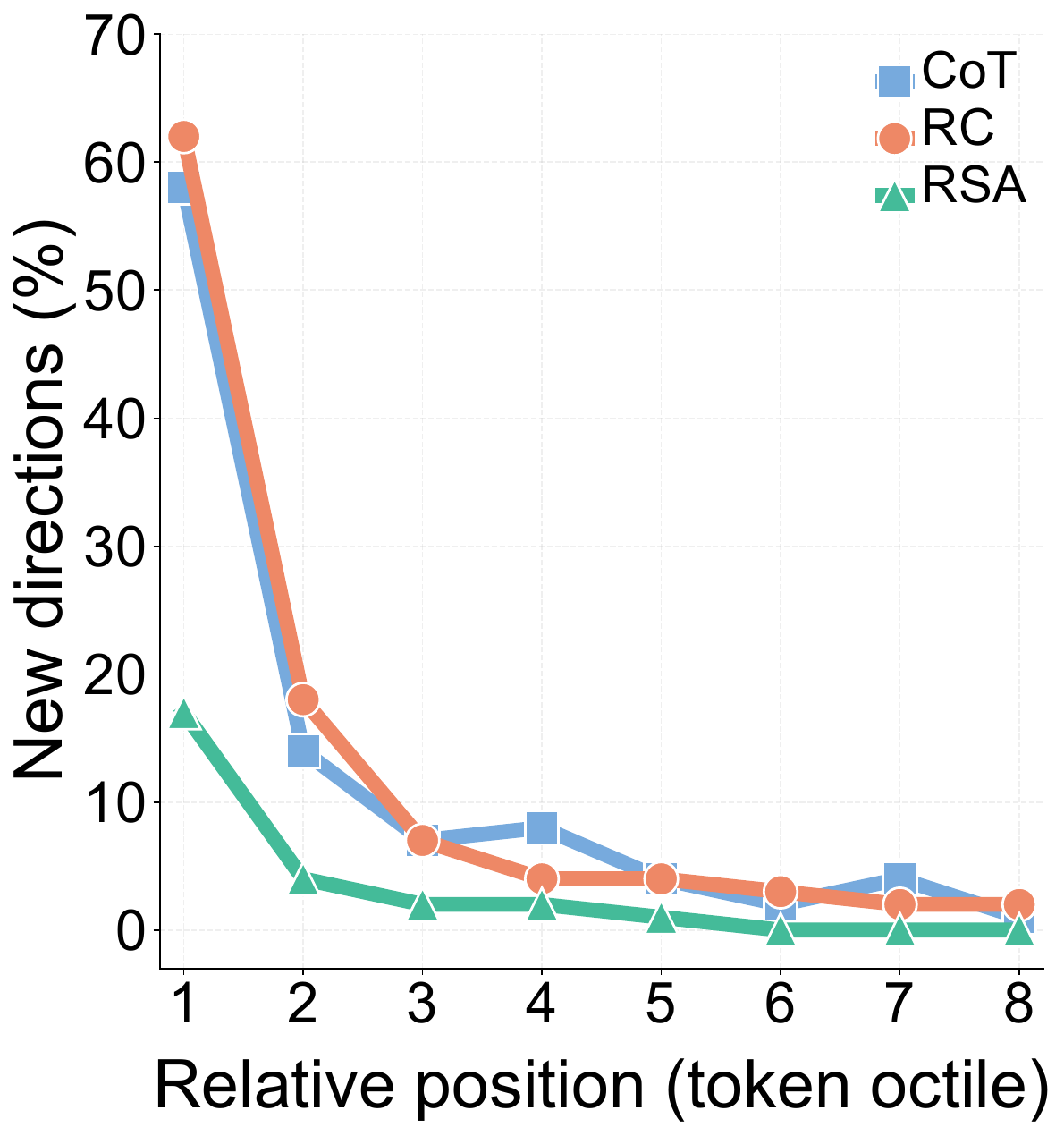}
    \vspace{-0.6cm}
    \caption{\footnotesize{\emph{\textbf{Analysis of new directions on TCSBench.}} The  fraction of new directions declines with reasoning depth (measured via the number of sequential turns) across all three harnesses.}}
    \label{fig:token-vs-directions}
    \vspace{-0.4cm}
\end{wrapfigure}
The next question to ask is whether reasoning harnesses can overcome the exploration contraction observed within individual CoTs. To investigate this, we repeat our direction-level analysis using two representative harnesses: Reasoning Cache (RC)~\citep{reasoning_cache}, which extends sequential reasoning through compaction, and Recursive Self-Aggregation (RSA)~\citep{rsa}, which combines parallel sampling with iterative aggregation. See Appendix~\ref{app:rc-rsa} for details of our harnesses, and Appendix~\ref{app:direction-analysis} on how we generate direction annotations for them. 

As shown in Figure~\ref{fig:token-vs-directions}, RC and standard CoT reasoning both expend significant computation on exploring new directions early on. RSA spends less compute on new directions due to the substantial overlap in directions between its parallel samples. Importantly, neither harness eliminates contraction: the proportion of reasoning devoted to new directions declines sharply as additional test-time compute is allocated. Thus, while these harnesses enable models to reason over longer horizons, they do not necessarily sustain the exploration of new directions as computation scales. 

One possible explanation is that, despite their mechanisms for extending CoTs, both harnesses still largely rely on the individual CoTs themselves to produce new directions. As in Section~\ref{sec:cot-contract}, these CoTs tend to concentrate on established approaches as reasoning progresses, even when they ultimately fail to solve the problem. This suggests that sustaining exploration may require more than organizing additional model calls, architecturally. This motivates studying explicit \emph{exploration orchestration}.

\vspace{-0.2cm}
\subsection{Orchestrating Exploration with the \methodname{} Harness}
\label{sec:lore-harness}
\vspace{-0.2cm}
How can we overcome exploration contraction? Our previous findings suggest that once a CoT settles on a promising approach, it devotes progressively less computation to exploring alternatives. Yet developing an approach in depth and then settling on a final answer is necessary for solving difficult problems. Thus, rather than preventing this concentration of reasoning altogether, we propose separating the process of developing individual approaches from deciding which approaches to explore. 

\begin{wrapfigure}{r}{0.55\textwidth}
    \vspace{-0.4cm}
    \centering
    \includegraphics[width=\linewidth]{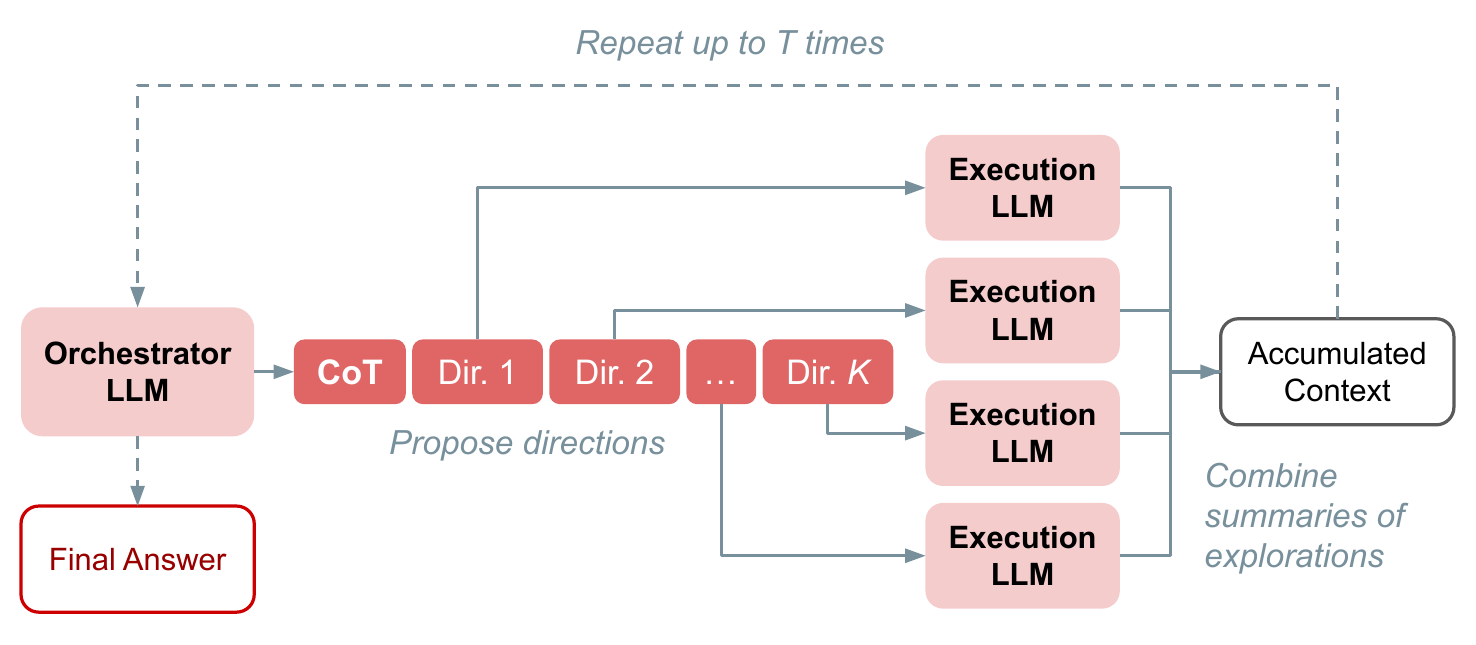}
    \vspace{-0.5cm}
    \caption{\footnotesize{\textbf{\emph{The \methodname{} harness.}} The orchestrator  proposes directions and delegates them to executors running in parallel. The executor outputs summaries of its reasoning, which are added to an accumulated context. This process repeats until the orchestrator decides to stop  or the turn limit is reached. The orchestrator then writes a final answer from the accumulated findings.}}
    \label{fig:mr-harness}
    \vspace{-0.5\baselineskip}
\end{wrapfigure}
\emph{Multi-agent orchestration} provides a natural way to achieve this separation. Here, an \emph{orchestrator} explicitly maintains context containing explored directions and expends test-time compute deciding on what to explore next, while separate \emph{executor} LLMs execute on each direction in parallel. Each executor can therefore devote its reasoning to developing a particular direction, while the orchestrator uses their findings to decide which directions to pursue further and what new approaches to try. Crucially, this separation allows exploration to proceed through explicit ``jumps'' between directions across model calls, rather than relying on such jumps to emerge spontaneously within a single CoT. Even after substantial computation has been invested in one approach, the orchestrator can allocate further compute to a qualitatively different direction without requiring an executor to abandon its ongoing line of reasoning. 



\textbf{The \methodname{} harness.} Our multi-agent harness, which we call the \methodname{} harness, consists of an orchestrator $\pi$ and an executor $\mu$, which may be the same or different LLMs. Given a problem $\x$, the harness proceeds for up to $T$ exploration turns, and maintains an accumulated exploration context $C_t$, initialized as $C_1=\varnothing$. At each turn $t$, we perform the following three operations:
\begin{align}
D_t = \{d_{t,k}\}_{k=1}^{K_t}
&\sim \pi(\cdot \mid \x, C_t, \mathcal{I}_{\pi}),
\label{eq:lore-orchestrate}\\
s_{t,k}
&\sim \mu(\cdot \mid \x, C_t, d_{t,k},
\mathcal{I}_{\mu}),
\quad k=1,\ldots,K_t,
\label{eq:lore-execute}\\
C_{t+1}
&= C_t \oplus
\{(d_{t,k},s_{t,k})\}_{k=1}^{K_t}.
\label{eq:lore-context}
\end{align}
Here, $\mathcal{I}_{\pi}$ and $\mathcal{I}_{\mu}$ are the orchestrator and executor instruction prompts, respectively, and $\oplus$ denotes concatenation. First, the orchestrator reasons about the problem and the accumulated findings, then proposes $K_t$ explicit exploration directions $D_t$, each specifying a line of investigation. Note that this set of directions is proposed with a serial CoT and not via independent parallel sampling attempts. Second, each direction is independently dispatched to an executor, which investigates it and returns a compact summary $s_{t,k}$ of its findings. These summaries, together with their corresponding
directions, are appended to the exploration context. The updated context is provided to the orchestrator at the next turn, allowing subsequent exploration decisions to build on previous findings. The orchestrator may choose to develop promising directions further, revisit earlier approaches, or explore entirely new directions.

At each turn, the orchestrator may either continue exploration or terminate. Upon termination, we replace the exploration instruction $\mathcal{I}_{\pi}$ with an answer instruction $\mathcal{I}_{A}$ and prompt the orchestrator to produce a final answer using the accumulated context:
$y
\sim
\pi(\cdot \mid x, C_t, \mathcal{I}_{A}).$
Termination may be selected by the orchestrator itself or forced at an arbitrary depth or after a maximum number of turns $T$. The separation between orchestration and execution allows us to scale exploration at the orchestration level, by increasing the number of directions considered, while preserving the useful pressure for each executor to contract toward a solution within a given direction.

\begin{table}[t]
    \centering
    \footnotesize
    \caption{\emph{\textbf{Benchmark performance (left) and orchestration behavior (right) for various open-weight models and reasoning harnesses.}} \emph{Solve} indicates significant problem solving, \emph{Back-Gen} indicates direction back-generation, \emph{Red} indicates redundant directions, while \emph{Term} indicates early termination on incorrect trajectories. RC and RSA match or outperform the \methodname{} harness for every model on both benchmarks, which indicates that explicit exploration orchestration does not consistently improve on alternative uses of test-time compute. Under \methodname{}, all models exhibit substantial orchestration pathologies, with frequent premature termination and either redundant delegation or substantive problem-solving within the orchestrator.}
    \setlength{\tabcolsep}{2.5pt}
    \definecolor{lorecolumnblue}{RGB}{235,245,255}
    \begin{tabular}{@{}l|ccc>{\columncolor{lorecolumnblue}}c|ccc>{\columncolor{lorecolumnblue}}c!{\hspace{5pt}\vrule width 0.7pt\hspace{5pt}}cccc@{}}
        \toprule
        & \multicolumn{4}{c|}{\textbf{TCSBench}}
        & \multicolumn{4}{c!{\hspace{5pt}\vrule width 0.7pt\hspace{5pt}}}{\textbf{ArxivMath}}
        & \multicolumn{4}{c}{\textbf{Orch. Behavior on TCSBench}} \\
        \cmidrule(lr){2-5}
        \cmidrule(lr){6-9}
        \cmidrule(lr){10-13}
        \textbf{Model}
        & CoT & RC & RSA & \methodname{}
        & CoT & RC & RSA & \methodname{}
        & \textbf{Solve$\downarrow$}
        & \textbf{Back-Gen$\downarrow$}
        & \textbf{Red$\downarrow$}
        & \textbf{Term$\downarrow$} \\
        \midrule
        Qwen3.5-9B
        & 11.0 & 13.6 & \textbf{17.9} & 13.5
        & 20.1 & 23.7 & \textbf{25.0} & 22.2
        & \textbf{21.7} & \textbf{14.2} & 46.5 & 66.4 \\
        Qwen3.5-122B-A10B
        & 21.9 & 24.9 & \textbf{32.3} & 23.5
        & 28.5 & 30.6 & \textbf{38.6} & 30.6
        & 22.7 & 17.7 & 31.7 & 68.3 \\
        DeepSeek-V4-Flash
        & 50.4 & 63.9 & \textbf{67.7} & 61.3
        & 46.5 & 61.9 & \textbf{68.8} & 55.9
        & 62.6 & 33.7 & \textbf{8.5} & \textbf{60.6} \\
        Inkling-2-Small
        & 64.0 & 69.0 & \textbf{77.2} & 69.0
        & 59.0 & 70.1 & \textbf{81.2} & 69.4
        & 60.7 & 31.8 & 11.0 & 86.0 \\
    \bottomrule
    \end{tabular}
    \label{tab:base-model-results}
\end{table}

\textbf{Open-weight LLMs are poor orchestrators of exploration.} Having introduced a harness that, in theory, should enable explicit exploration across multiple directions, the natural question to ask is whether pretrained LLMs can already make effective use of it, and whether this ability improves with model scale. To investigate this, we evaluate several open-weight LLMs on TCSBench and \textbf{ArxivMath-0626}~\citep{dekoninck2026matharena}, a research-level mathematics benchmark with final-answer evaluation. For each model, we use the same LLM as both orchestrator $\pi$ and executor $\mu$, allowing up to $K=5$ directions per turn and $T=8$ exploration turns. We compare performance under the \methodname{} harness against standard CoT reasoning and two alternative reasoning harnesses, RC~\citep{reasoning_cache} and RSA~\citep{rsa}, both with $T=8$ sequential turns, sample three trajectories per problem, and document our results in Table~\ref{tab:base-model-results}. See Appendix~\ref{app:eval} for evaluation details, Appendix~\ref{app:prompts} for the prompts, and Table~\ref{tab:inference-token-counts} for test-time compute  statistics. 

\textcolor{lightblue}{\emph{\textbf{Finding 1: The LLMs we study do not benefit from the \methodname{} harness.}}}
As shown in Table~\ref{tab:base-model-results}, both Qwen3.5 models and Inkling-2-Small obtain only modest improvements over direct CoT reasoning when using our harness, despite expending substantially more test-time compute. Moreover, scaling within the Qwen3.5 family from 9B to 122B~\citep{qwen3.5} does not qualitatively improve the relative effectiveness of orchestration. DeepSeek-V4-Flash-0731~\citep{deepseekai2026deepseekv4} and Inkling-2-Small~\citep{thinkingmachines2026inkling2} both obtain larger gains from the \methodname{} harness. However, both RC and RSA outperform \methodname{} for these models, which suggests that these gains may reflect the models' ability to benefit from additional sequential test-time computation rather than effective orchestration specifically.\footnote{RSA in particular yields strong results, although we note that it consumes significantly more test-time compute than the other harnesses (Table~\ref{tab:inference-token-counts}). When we control for test-time compute, RSA performs similarly to RC (Figure~\ref{fig:compute_matched_baselines}).} Overall, these findings suggest that simply placing capable LLMs within an  orchestration harness does not enable them to orchestrate exploration effectively.

\textcolor{lightblue}{\emph{\textbf{Finding 2: LLMs exhibit poor orchestration behaviors.}}} To understand why pretrained models struggle to make effective use of our harness, we use GPT-5.6-Sol to analyze their orchestration CoTs and identify three recurring behavioral pathologies that persist despite extensive prompt engineering: \emph{significant problem-solving}, where the orchestrator performs substantive reasoning that should be delegated to an executor; \emph{back-generation}, where it delegates directions it has already substantially explored itself; and \emph{redundant directions}, where it proposes directions that largely repeat previous or concurrent work, often through superficial rewording or other trivial modifications. We report these findings in the right-hand columns of Table~\ref{tab:base-model-results}. See Appendix~\ref{app:orchestration-behaviors} for further details on how we generate these annotations.

We observe different failure modes across our models. The Qwen3.5 orchestrators frequently propose redundant directions, with nearly 50\% of proposed directions being redundant in the case of Qwen3.5-9B. DeepSeek-V4-Flash and Inkling-2-Small meanwhile exhibit substantially less redundancy but often perform extensive problem-solving within their orchestration CoTs before delegating directions to  executors that largely reproduce this work.\footnote{This resembles sequential reasoning with context accumulation, similar to RC~\citep{reasoning_cache}, which may explain why these models benefit from the \methodname{} harness without outperforming existing reasoning harnesses.} We also observe frequent \emph{premature termination}: among trajectories that ultimately fail to solve the problem, all models tend to terminate exploration before exhausting their budget, with Inkling terminating early nearly 90\% of the time. We therefore conclude that our poor \methodname{} harness results stem from poor orchestration behavior. Moreover, there is no particular trend that indicates that as model size (and hence, pretraining quality) increases, orchestration improves. This suggests that effective exploration orchestration requires capabilities beyond what can be elicited through a prompted, pretrained model within a multi-agent harness.


\begin{AIbox}{Key Takeaways: existing LLMs are poor orchestrators of exploration}
\begin{itemize}[itemsep=-2pt]
 \setlength{\leftskip}{-15pt}
  \item Multi-agent orchestration via \methodname{} separates exploration of directions and parallel execution of these directions into separate steps. This allows the orchestrator to spend its reasoning budget reasoning about directions rather than solving the problem directly.
 \item Existing LLMs do not orchestrate
 exploration effectively using \methodname{}, and exhibit pathological behaviors including redundant delegation, substantive problem-solving within the orchestrator, and premature termination. This problem is not mitigated by scale alone.
\end{itemize}
\end{AIbox}




%% file: sections/synthetic.tex
\vspace{-0.2cm}
\section{Learning Exploration Priors via Synthetic Midtraining}
\label{sec:synthetic}
\vspace{-0.2cm}

Our results from Section~\ref{sec:exploration} suggest that many existing models lack the behavioral priors required to effectively orchestrate exploration. We therefore conduct \emph{midtraining} on synthetic data to instill these behavioral priors before optimizing the orchestrator end-to-end with RL. Unlike training that targets improving general problem-solving capabilities, the goal of this midtraining phase is to teach general orchestration behaviors: proposing promising directions, maintaining diversity, avoiding redundant exploration, and continuing exploration when useful work remains.

\vspace{-0.2cm}
\subsection{Constructing Synthetic Demonstrations of Effective Orchestration}
\vspace{-0.1cm}

\begin{wrapfigure}{r}{0.4\textwidth}
    \vspace{-0.1cm}
    \centering
    \includegraphics[width=\linewidth]{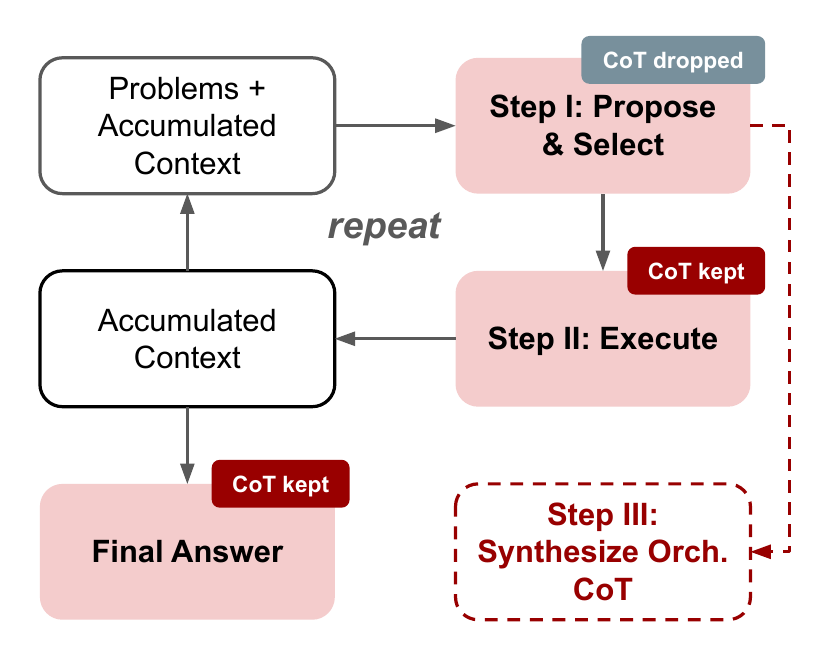}
    \vspace{-0.7cm}
    \caption{\footnotesize{\textbf{\emph{Constructing synthetic midtraining data.}} We iteratively propose and select directions, execute selected ones, and accumulate findings before generating a final answer. We discard the proposer's CoT and synthesize orchestration reasoning for the selected directions, and use execution reports and final-answer targets for midtraining.}}
    \label{fig:synthetic-data}
    \vspace{-1.\baselineskip}
\end{wrapfigure}

Because existing models are themselves poor orchestrators, we cannot simply distill orchestration rollouts from a bigger or stronger teacher, particularly when their CoTs exhibit the same pathological behaviors we aim to correct. Therefore, unlike prior midtraining approaches~\citep{wang2025octothinker} that directly train on long CoT traces, we never train on the original CoT used to generate exploration directions. Instead, we use only final outputs from models together with LLM-based judgments to construct demonstrations of desirable exploration behavior. Our pipeline consists of three stages (Figure~\ref{fig:synthetic-data}):

\textbf{Step I: Propose and select directions.} Our data generation pipeline proceeds over multiple turns. At each turn, we propose up to five candidate directions and select at most three for execution. At each turn, we generate candidate directions conditioned on the problem and accumulated context, using a mixture of closed-source and open-weight models (Appendix~\ref{app:sft-pipe}). We then use GPT-5.6-Luna to identify directions that overlap with previous or concurrent directions and rank the remaining candidates by their expected usefulness for further exploration. Importantly, we do not select directions based on their eventual correctness, as even unsuccessful investigations may yield useful information for exploration. We discard the direction proposers' CoTs, which often exhibit pathological behaviors identified in Section~\ref{sec:lore-harness}.

\textbf{Step II: Execute directions and accumulate findings.} We select up to three of the highest-ranked, non-redundant directions from Step I and independently execute each using DeepSeek-V4-Flash-0731. The 
resulting findings are summarized and added to the accumulated exploration context. We repeat Steps I and II until a separate judge (DeepSeek again) determines that the accumulated findings are sufficient to construct a correct solution, based on their coverage of the problem's reference answer. We then use DeepSeek to generate a final answer conditioned on this context. We collect the DeepSeek execution and final-answer CoTs for midtraining, as unlike for orchestration reasoning, learning problem-solving behavior is actually desirable here.

\textbf{Step III: Synthesize orchestration reasoning.} This final step is run only after a final answer has been generated in Step~II. For each turn in the trajectory, we provide DeepSeek with the accumulated context available at that point, the candidate directions, and judgments indicating which directions were selected or rejected. We then prompt DeepSeek to synthesize a forward-looking CoT that reasons about the current state of exploration, evaluates both selected and rejected directions, and culminates in proposing the selected ones. Crucially, the synthesized CoT explicitly considers and rejects lower-ranked or redundant directions. This serves to teach the orchestrator to backtrack in the space of exploration directions rather than pursuing every idea it generates. We also synthesize orchestration reasoning for the final termination decision. Given the accumulated context at the end of the trajectory, we instruct DeepSeek to reason about why the available findings are sufficient to construct a final answer and to conclude exploration without proposing further directions. In all cases, the model sees neither the original CoTs used to generate the directions nor the outcomes of future rounds. We further filter out synthesized CoTs containing substantial problem-solving rather than orchestration reasoning (as detected by GPT-5.6-Luna). 

We apply this synthetic midtraining pipeline to Olympiad-style proofs from FineProofs~\citep{fineproofs_sft_dataset_2026} and TCS problems from TCSTraining (Appendix~\ref{app:tcsbench-construction}). Our dataset contains about 30k orchestration examples, 50k execution examples and 6.5k final-answer examples. We then midtrain Qwen3.5-9B and Qwen3.6-27B on this dataset to obtain \methodname{}-MidT-9B and \methodname{}-MidT-27B. See Appendix~\ref{app:sft-details} for details about our midtraining procedure, and Appendix~\ref{app:sft-pipe} for details about our synthetic training pipeline.

\vspace{-0.2cm}
\subsection{Midtraining Improves Exploration Orchestration}
\vspace{-0.1cm}

\definecolor{lightblue}{RGB}{235,245,255}
\begin{table}[!t]
\centering
\begin{minipage}[t]{0.60\textwidth}
\vspace{0pt}

\centering
\footnotesize
\setlength{\tabcolsep}{2pt}
\renewcommand{\arraystretch}{0.95}

\begin{adjustbox}{max width=\linewidth}
\begin{tabular}{@{}ll|ccc@{}}
\toprule
\textbf{Model} & \textbf{Inference}
& \textbf{TCSBench}
& \textbf{ArxivMath}
& \textbf{IMO-ProofBench} \\
\midrule
\multirow{3}{*}{Qwen3.5-9B}
& CoT             & 11.1 & 20.8 & 25.8 \\
& \methodname{}   & 13.6 & 22.2 & 31.0 \\
\rowcolor{lightblue}
& $\Delta$        & +2.5 & +1.4 & +5.2 \\
\midrule
\multirow{3}{*}{\methodname{}-MidT-9B}
& CoT             & 20.3 & 19.4 & 40.1 \\
& \methodname{}   & 27.3 & 29.9 & 52.8 \\
\rowcolor{lightblue}
& $\Delta$        & +7.0 & +10.4 & +12.7 \\
\midrule
\multirow{3}{*}{Qwen3.6-27B}
& CoT             & 21.3 & 34.7 & 44.8 \\
& \methodname{}   & 30.4 & 38.2 & 49.1 \\
\rowcolor{lightblue}
& $\Delta$        & +9.1 & +3.5 & +4.3 \\
\midrule
\multirow{3}{*}{\methodname{}-MidT-27B}
& CoT             & 40.8 & 36.1 & 59.4 \\
& \methodname{}   & 52.9 & 56.2 & 83.6 \\
\rowcolor{lightblue}
& $\Delta$        & +12.1 & +20.1 & +24.2 \\
\bottomrule
\end{tabular}
\end{adjustbox}
\caption{\footnotesize{\emph{\textbf{Benchmark performance of our \methodname{} midtrained models.}}
Midtraining improves performance of the \methodname{} harness relative to standard CoT reasoning. \methodname{} evaluation conducted using $T=12$ maximum turns.}}
\label{tab:lore-midt-results}
\end{minipage}\hfill
\begin{minipage}[t]{0.355\textwidth}
\vspace{0pt}
\captionsetup{type=figure}
    \centering
    \includegraphics[width=0.98\linewidth]{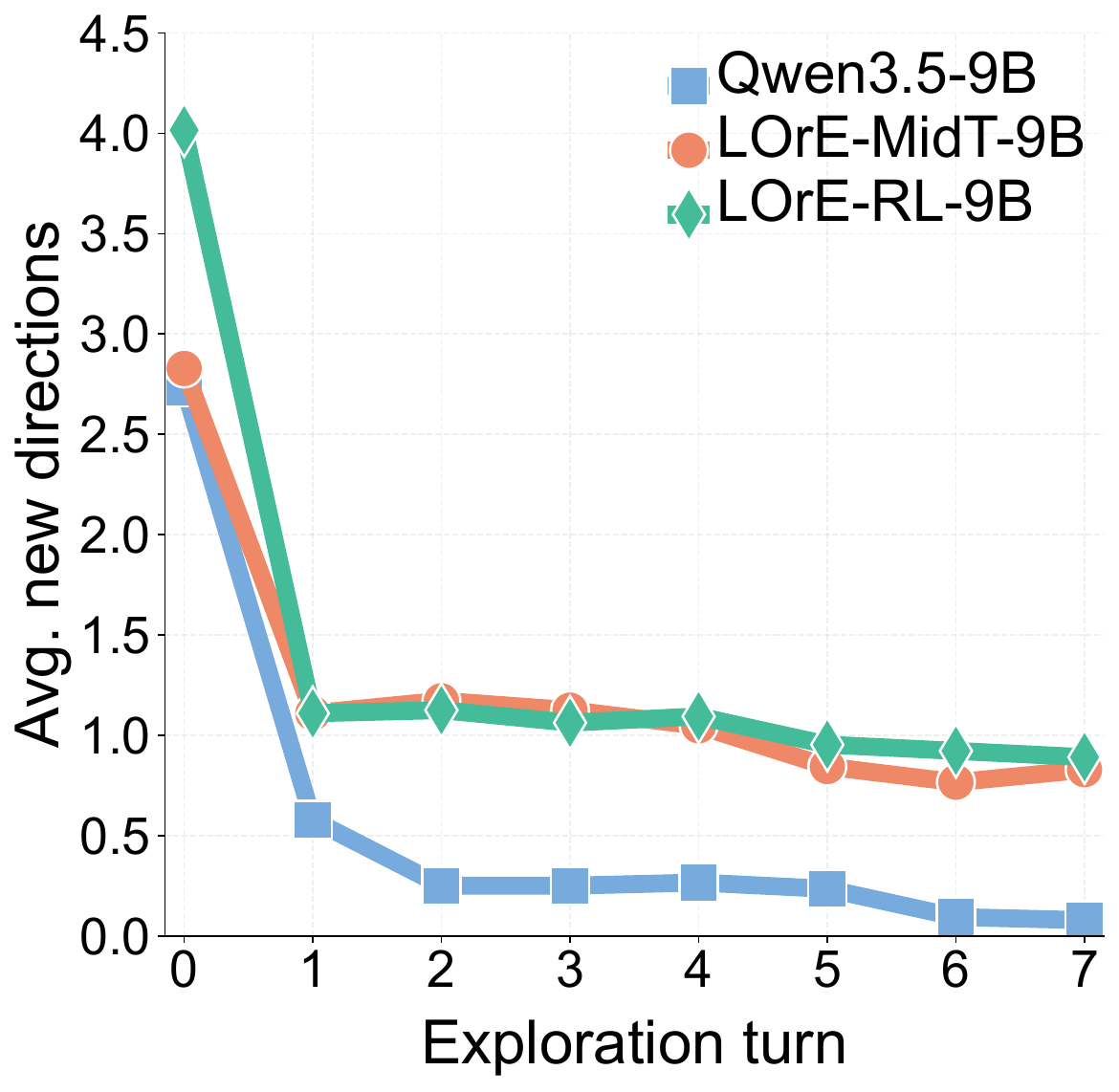}
    \vspace{-0.2cm}
    \caption{\footnotesize{\textbf{\emph{New directions on TCSBench}} for \methodname{}. Both the \methodname{} midtrained and RL models continue to explore more new directions late into reasoning.}}
    \label{fig:token-vs-directions-trained}
\end{minipage}
\end{table}

We assess whether midtraining enables more effective test-time scaling than the corresponding base models. We evaluate each model under the \methodname{} harness with up to $T=12$ orchestration turns, using the same model as both the orchestrator and executor. As shown in Table~\ref{tab:lore-midt-results}, midtraining substantially increases the gains from the \methodname{} harness, particularly for the 27B model. On the proof-based benchmarks most closely aligned with our midtraining data, TCSBench and \textbf{IMO-ProofBench}~\citep{luong2025robustmathematicalreasoning}, midtraining also improves direct CoT performance, potentially reflecting improvements in general proof-writing abilities. In contrast, direct CoT performance improves by only a limited amount on ArxivMath, an answer-based benchmark less closely aligned with our training tasks. Nevertheless, midtraining produces substantial improvements on ArxivMath when evaluated with the \methodname{} harness. These results suggest that the benefits of midtraining extend beyond improving the model's raw problem-solving capabilities, and instead reflect the learning of behaviors that support effective exploration through orchestration.

We repeat the behavioral analysis from Section~\ref{sec:lore-harness} to examine how midtraining changes orchestration behavior (Figure~\ref{fig:orchestration-behaviors}). We find that midtraining substantially reduces back-generation, direction redundancy and early termination. We also examine how the average number of new directions changes with exploration depth. Unlike for the experiments in Section~\ref{sec:exploration} where we only had access to CoT (and therefore needed to extract directions from them), we now have access to predefined directions produced by the orchestrator that we can directly analyze. We therefore use GPT-5.6-Sol to categorize each orchestrator direction directly, and report the results in Figure~\ref{fig:token-vs-directions-trained}. Unlike the base model, whose exploration contracts sharply, the midtrained model continues to introduce new directions even late into exploration, maintaining approximately one new direction per exploration turn per trajectory. This improved orchestration behavior, coupled with greater exploration tendency, provides plausible explanations for our midtrained model's significantly improved benchmark performances.

\begin{AIbox}{Summary: \methodname{} midtraining teaches effective  orchestration behaviors}
\begin{itemize}[itemsep=-2pt]
 \setlength{\leftskip}{-15pt}
 \item Midtraining substantially reduces pathological orchestration behaviors and enables exploration of new directions even deep into reasoning.
 \item These improved behaviors translate into stronger benchmark performance with the \methodname{} harness.  
\end{itemize}
\end{AIbox}

%% file: sections/training.tex
\vspace{-0.2cm}
\section{Improving the Orchestration of Exploration with RL}
\label{sec:training}
\vspace{-0.2cm}

Having instilled useful behavioral priors through midtraining, we now apply multi-turn RL to optimize orchestration for downstream task success. We train both 9B and 27B orchestrators, initialized from \methodname{}-MidT-9B and \methodname{}-MidT-27B respectively, with a frozen copy of the midtrained model serving as the executor. Our procedure builds on standard outcome-reward RL, in which the final-answer reward is propagated across all orchestration turns, thus optimizing both direction selection and final-answer generation. We introduce two additional design choices aimed at improving exploration.

\vspace{-0.1cm}
\begin{table}[!t]
\centering
\footnotesize
\setlength{\tabcolsep}{4pt}
\caption{\textbf{\emph{Benchmark performance of our \methodname{} midtrain and RL models.}} \methodname{} multi-turn RL training results in improved performance across both models on nearly all benchmarks. \methodname{} evaluation conducted using $T=12$ maximum turns.}
\label{tab:main-results}
\begin{adjustbox}{max width=\textwidth}
\begin{tabular}{@{}lccccc@{}}
\toprule
\textbf{Model} & \textbf{TCSBench} & \textbf{ArxivMath} & \shortstack{\textbf{IMO}\\\textbf{ProofBench}} & \shortstack{\textbf{FrontierScience}\\\textbf{Olympiad}} & \textbf{HLE-Diamond} \\
\midrule
Qwen3.5-9B (CoT) & 11.1 & 20.8 & 25.8 & 54.3 & 4.6 \\
\methodname{}-MidT-9B & 26.7 & 29.9 & 51.7 & 62.3 & 12.4 \\
\rowcolor{lightblue}
\methodname{}-RL-9B & \textbf{34.2} & \textbf{40.6} & \textbf{62.2} & \textbf{66.7} & \textbf{13.3} \\
\midrule
Qwen3.6-27B (CoT) & 21.3 & 34.7 & 44.8 & 68.3 & 11.5 \\
\methodname{}-MidT-27B & 52.9 & 56.2 & \textbf{83.6} & 71.0 & 22.8 \\
\rowcolor{lightblue}
\methodname{}-RL-27B & \textbf{56.7} & \textbf{64.6} & 82.5 & \textbf{74.0} & \textbf{26.5} \\
\bottomrule
\end{tabular}
\vspace{.2cm}
\end{adjustbox}
\end{table}

\textbf{Regularizing outcome-reward RL with an exploration bonus.} Standard outcome-based RL assigns the same reward to all orchestration decisions within a successful trajectory, regardless of whether individual directions contribute useful findings, rule out unproductive approaches, or merely duplicate previous work. Conversely, rewarding only directions that directly contribute to the final answer would overlook the value of exploratory directions that eliminate bad lines of work. Both strategies therefore provide suboptimal incentives for sustaining diverse exploration. To address this, we introduce a small \emph{exploration bonus} that encourages the generation of useful, nonredundant directions without prescribing which approaches to pursue. At each orchestration turn, an LLM judge (GPT-5.6-Luna) evaluates proposed directions along two dimensions: \emph{progress}, whether the direction is likely to advance problem-solving given accumulated findings, and \emph{redundancy}, whether it overlaps substantially with previous or concurrently proposed directions. During the first 100 training steps, each direction judged progressive and nonredundant adds $0.05$ to the rollout reward, capped at $0.25$ per turn. We then remove the bonus and continue optimizing the outcome reward alone. We ablate this schedule in Section~\ref{sec:ablations}.

\textbf{Reusing partial explorations via a context buffer.} Training at greater orchestration depths can be computationally expensive, as generating each multi-turn rollout from scratch requires repeatedly sampling the earlier exploration steps. To reduce this cost, we maintain a \emph{context buffer} of problems paired with accumulated exploration contexts, initialized from trajectories generated by the midtrained model and updated with new context as RL proceeds. We store contexts containing up to three completed exploration turns. For each rollout, we uniformly sample a starting depth up to 2, retrieve a buffered context at that depth (or start from an empty context for depth 0), and continue exploration from there. By reusing previously generated context, we can train the orchestrator at greater effective exploration depths without repeatedly incurring the cost of generating full trajectories from scratch. We also examine the effect of disabling the context buffer as part of our ablation studies in Section~\ref{sec:ablations}.

\textbf{Implementation details.} We train \methodname{}-MidT-9B and \methodname{}-MidT-27B using our multi-turn RL algorithm, with up to $T=8$ turns and $K=5$ directions per turn. We use CISPO~\citep{chen2025minimax}  and generate eight parallel \methodname{} trajectories per problem. For each model, a frozen copy of the midtrained model serves as the executor during training and evaluation. Training combines held-out (from the midtraining dataset) TCSTraining problems, Olympiad math problems from FineProofs~\citep{qednano}, and answer-based research-level problems from ArXivMath-Training~\citep{dekoninck2026matharena}. GPT-5.6 Luna (\texttt{high}) serves as the evaluator for the rubric-based problems. We denote the resulting RL-trained models as \methodname{}-RL-9B and \methodname{}-RL-27B, and train for approximately 200 optimizer steps. Appendices~\ref{app:tcsbench}, \ref{app:rl-details}, and~\ref{app:judge-cal} provide further details about our training data, RL setup, and judge choice, respectively.

\begin{figure}[!t]
    \centering
    \vspace{-0.2cm}
    \includegraphics[width=\textwidth]{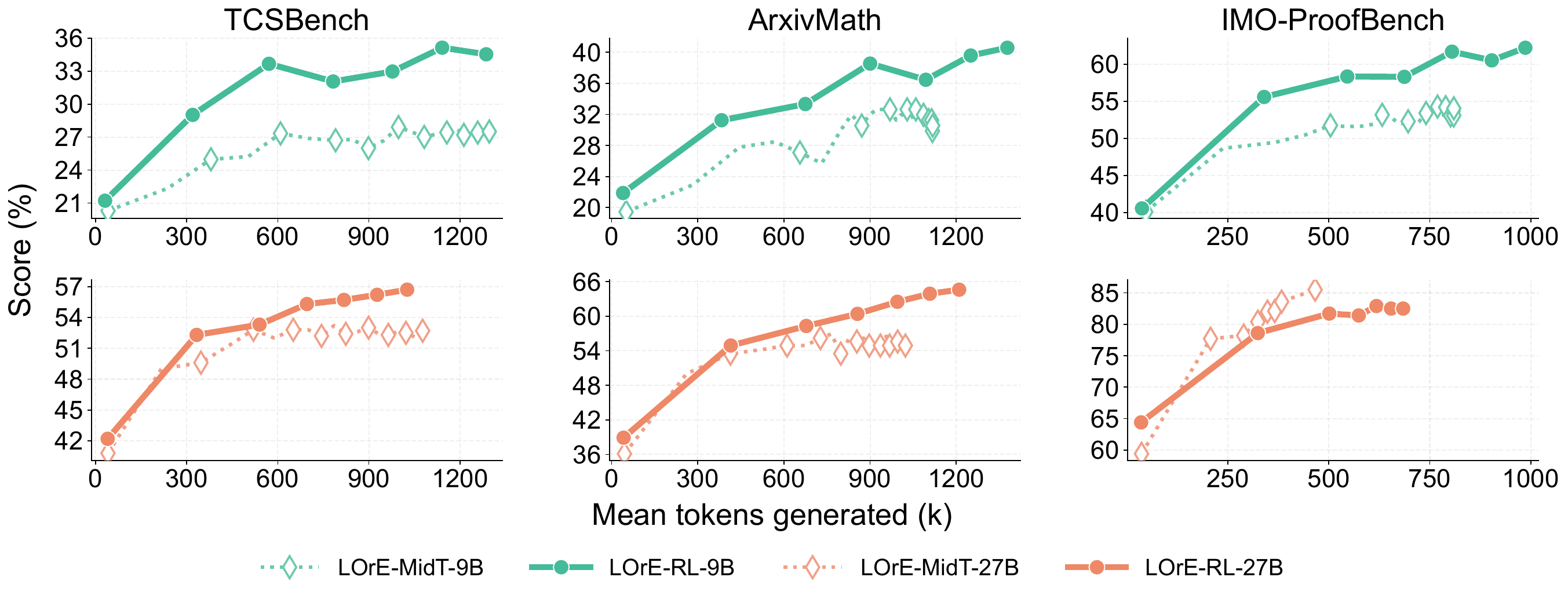}
    \vspace{-0.8cm}
    \caption{\textbf{\emph{Test-time scaling of the \methodname{}-MidT and \methodname{}-RL models.}}
    We evaluate both RL models at turns $T\in\{0,2, ...,12\}$ by forcing final-answer generation at each depth for non-terminated trajectories ($T=0$ corresponds to no exploration turns). We plot benchmark performance against the mean total number of tokens generated. To compare at matched compute budgets, we extend the exploration depth of the MidT models beyond $T=12$ where possible. Multi-turn RL substantially improves test-time scaling over midtraining alone, with performance continuing to increase beyond 1M generated tokens.}
    \label{fig:ttc}
\end{figure}

\vspace{-0.1cm}
\subsection{Main Results}
\label{sec:main-results}
\vspace{-0.1cm}
We compare \methodname{}-RL-9B and 27B against their base CoT and midtrained counterparts in Table~\ref{tab:main-results}, and evaluate all \methodname{} models with a maximum of $T=12$ orchestration turns. On TCSBench and ArxivMath, \methodname{} RL substantially improves performance over midtraining alone for both model sizes. On IMO-ProofBench, RL further improves the 9B model, while the 27B model already achieves near-saturating performance after midtraining, with no additional improvement from RL. We also evaluate on two out-of-domain benchmarks: \textbf{FrontierScience Olympiad}~\citep{wang2026frontierscience} and \textbf{HLE-Diamond}~\citep{phan2025lastexam}. The former consists of Olympiad-level physics, chemistry and biology problems, while the latter consists of challenging problems spanning a wide range of scientific and technical topics, including computer science, the natural sciences and engineering. For HLE-Diamond, we exclude image-based and knowledge-category questions, leaving us with 347 reasoning problems. RL improves over midtraining on both benchmarks, with particularly notable gains on HLE-Diamond. These results suggest that the exploration behaviors learned through \methodname{} generalize beyond our training domains.

{\textbf{\methodname{} enables effective test-time scaling.}} To investigate how performance scales with test-time compute, we evaluate our \methodname{} models at varying inference budgets and plot performance against mean total generated tokens in Figure~\ref{fig:ttc}. Specifically, we allow up to $T=12$ exploration turns and evaluate performance at intermediate depths by replacing the orchestration instruction with the final-answer instruction $\mathcal{I}_A$, which prompts the model to immediately produce an answer using the accumulated context. This allows us to measure performance as a function of exploration depth, rather than relying solely on the model's natural termination decisions. We compare the RL-trained models against their midtrained counterparts at comparable realized token budgets by increasing the permitted exploration depth for the midtrained models where necessary (although exact compute matching is not always possible, as midtrained models tend to terminate exploration earlier, even when given additional turns). We find that our RL models consistently outperform their midtrained counterparts, and continue improving beyond one million generated tokens on both TCSBench and ArxivMath. Compute-matched comparisons against other reasoning harnesses, including RC, RSA and parallel sampling, are provided in Appendix~\ref{app:compute-use}.

\begin{table}[!t]
\centering
\begin{minipage}[t]{0.52\textwidth}
\vspace{0pt}
\centering
\captionsetup{type=figure,font=footnotesize}
\includegraphics[width=\linewidth]{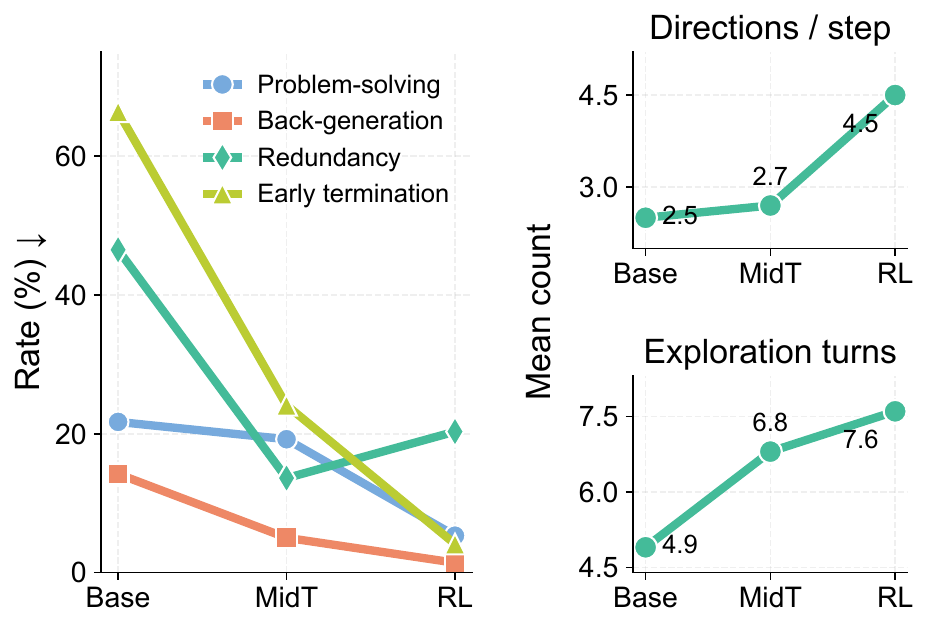}

\caption{\textbf{\emph{Orchestration behavior of 9B models across training stages.}} Evaluation on TCSBench using the \methodname{} harness with $T=12$. The left panel reports four orchestration pathologies, while the right panels show the mean number of directions proposed per turn (top) and exploration turns used (bottom). Midtraining and RL progressively improve orchestration behavior, while RL substantially increases exploration breadth and depth.}
\label{fig:orchestration-behaviors}

\end{minipage}\hfill
\begin{minipage}[t]{0.44\textwidth}
\vspace{0pt}
\centering
\captionsetup{type=table,font=footnotesize}
\footnotesize
\setlength{\tabcolsep}{2pt}
\renewcommand{\arraystretch}{1.0}

\begin{adjustbox}{max width=\linewidth}
\begin{tabular}{@{}lccc@{}}
\toprule
\textbf{Policy} & \textbf{TCSBench} & \textbf{ArxivMath} & \shortstack{\textbf{IMO-}\\\textbf{ProofBench}} \\
\midrule
\multicolumn{4}{@{}l}{\textit{CoT inference}} \\
Base & 11.1 & 20.8 & 25.8 \\
Base + Std. RL & 14.9 & 20.8 & 30.6 \\
MidT + Std. RL & \textbf{28.6} & \textbf{23.6} & \textbf{45.9} \\
DS-SFT + Std. RL & 27.7 & \textbf{23.6} & 38.6 \\
\rowcolor{lightblue}
\methodname{}-RL-9B & 21.2 & 21.9 & 40.5 \\
\midrule
\multicolumn{4}{@{}l}{\textit{\methodname{} inference}} \\
Base & 13.6 & 22.2 & 31.0 \\
Base + Std. RL & 23.7 & 27.8 & 49.1 \\
MidT + Std. RL & 30.2 & 33.7 & 55.8 \\
DS-SFT + Std. RL & 30.8 & 36.9 & 56.8 \\
\rowcolor{lightblue}
\methodname{}-RL-9B & \textbf{34.2} & \textbf{40.6} & \textbf{62.2} \\
\bottomrule
\end{tabular}
\end{adjustbox}
\par\vspace{4pt}
\caption{\textbf{\emph{Benchmark performance of 9B models trained without \methodname{} multi-turn RL.}}
We report performance under direct CoT (top) and compute-matched \methodname{} inference (bottom). Std. RL denotes standard single-turn CISPO training. While standard RL-trained models benefit from the \methodname{} harness, orchestration-specific multi-turn RL yields substantially greater improvements.}
\label{tab:baseline-exps}
\end{minipage}
\end{table}

{\textbf{\methodname{} improves orchestration behaviors.}} We repeat the behavioral analysis from Section~\ref{sec:lore-harness} on TCSBench trajectories generated by \methodname{}-RL-9B and report results in Figure~\ref{fig:orchestration-behaviors}. We additionally measure the average number of directions proposed per turn and the number of turns taken before natural termination. Relative to the midtrained model, RL further reduces substantive problem-solving within the orchestrator, back-generation of directions, and premature termination on incorrect trajectories. Although direction redundancy increases slightly, it remains substantially below the base model's level, despite the RL-trained model proposing considerably more directions overall. The orchestrator also proposes more directions per turn and continues exploring for more turns, thus making fuller use of its available compute budget. Together, these results suggest that RL improves both the separation of orchestration from problem-solving and the model's ability to sustain exploration across breadth and depth. We further investigate how exploration diversity contributes to downstream reasoning performance in Section~\ref{sec:exploration-diversity}.

\begin{AIbox}{Summary: \methodname{} RL enables effective orchestration of exploration}
\begin{itemize}[itemsep=-2pt]
 \setlength{\leftskip}{-15pt}
 \item Training via \methodname{} midtraining and RL substantially improves performance on both in-distribution (math, TCS) and out-of-distribution (natural sciences) domains.
 \item Multi-turn RL plays an important role in teaching the model to utilize test-time compute, with our \methodname{}-RL models capable of sustaining productive exploration past 1M tokens.
 \item RL training further improves orchestration behavior, which in turn enables good orchestration.
\end{itemize}
\end{AIbox}

\input{sections/additional}
\input{sections/ablations}

%% file: sections/additional.tex
\vspace{-0.2cm}
\subsection{Is Specialized Midtraining for Orchestration Necessary?}
\label{sec:additional}
\vspace{-0.1cm}

Our results so far demonstrate that \methodname{} midtraining followed by multi-turn RL to train the orchestrator substantially improves exploration. But are these training procedures necessary, or could similar gains be achieved through standard reasoning RL or existing multi-agent RL methods? To investigate this, we compare \methodname{} against simpler training methods, which allows us to directly isolate the importance of both orchestration-specific midtraining and multi-turn RL.

\textbf{Multi-turn orchestration RL outperforms standard reasoning RL.}
We compare \methodname{}-RL-9B against three baselines trained with standard CoT RL, initialized from: \textbf{(1)} the base Qwen3.5-9B model (\emph{Base + Std. RL}); \textbf{(2)} \methodname{}-MidT-9B (\emph{MidT + Std. RL}); and \textbf{(3)} Qwen3.5-9B after distillation from DeepSeek reasoning trajectories (\emph{DS-SFT + Std. RL}). All baselines use CISPO with $N=16$ rollouts per problem, 92k maximum output tokens, and up to 300 gradient steps on the usual RL dataset. For DS-SFT + Std. RL, we finetune Qwen3.5-9B on DeepSeek CoT solutions to our midtraining problems, sampling demonstrations to match the total training-token budget of our \methodname{} midtraining dataset (about 1.8B tokens). This provides a data-budget-controlled comparison between orchestration-specific midtraining and standard reasoning distillation from a strong teacher. We evaluate each baseline under two inference settings: \textbf{(1)} direct CoT reasoning and \textbf{(2)} the \methodname{} harness, with the baseline model serving as the orchestrator and \methodname{}-MidT-9B model as the executor. To ensure a fair comparison, we increase the maximum exploration depth for the baseline \methodname{} harness runs to approximately match the compute used by \methodname{}-RL-9B, following the protocol used for the MidT models in Figure~\ref{fig:ttc}. We report our results in Table~\ref{tab:baseline-exps}.

Under direct CoT inference, we find that MidT + Std. RL and DS-SFT + Std. RL substantially outperform both Base and Base + Std. RL, and also outperform \methodname{}-RL-9B on TCSBench and ArxivMath. However, when evaluated as orchestrators within the \methodname{} harness, \methodname{}-RL-9B outperforms all baselines, with particularly large gains on ArxivMath and IMO-ProofBench. Although the standard RL models also benefit somewhat from using the harness, these gains may arise mostly from their ability to exploit additional sequential reasoning through accumulated context, as we also observed for DeepSeek-V4-Flash in Section~\ref{sec:lore-harness}. Together, these results suggest that improving a model's general reasoning capabilities through distillation or standard RL does not translate into better exploration orchestration, thus highlighting the importance of explicitly training models to orchestrate exploration through \methodname{} RL.

\textbf{Effective orchestration RL requires suitable behavioral priors.} We investigate whether multi-turn RL can learn effective orchestration directly from the base model, without our behavioral midtraining stage. We apply \methodname{} RL directly to Qwen3.5-9B, following our standard RL procedure with \methodname{}-MidT-9B as the executor and explicitly prompting the orchestrator to exhibit the desired exploration behaviors. As shown in Table~\ref{tab:rl-without-midtraining}, the resulting model achieves only small improvements over the untrained base model within the \methodname{} harness. We conduct our usual behavioral analysis, which uncovers substantial pathological orchestration behavior, including substantial premature termination and  problem-solving within the orchestrator. These findings suggest that, without suitable behavioral priors, multi-turn RL struggles to teach effective orchestration and may instead reinforce prior preferences for solving problems directly rather than sustaining exploration through delegation.

Next, we evaluate PARL~\citep{kimi_k25}, a representative multi-agent RL method that trains an orchestrator to delegate parallel subtasks to frozen subagents using auxiliary rewards for subagent invocation and task completion, alongside an outcome reward (see Appendix~\ref{app:parl-setup} for details). We apply PARL training to Qwen3.5-9B, and find that the resulting model fails to consistently improve over even the untrained CoT baseline. Further analysis reveals the same behavioral pathologies as in the previous experiment. We hypothesize that PARL is better suited to tasks that admit relatively natural decompositions, such as browsing and software engineering (tasks the PARL authors evaluate their method on), where pretrained models already possess useful priors for delegating subtasks (see our discussion in Section~\ref{sec:related_work}). In contrast, open-ended reasoning requires identifying and exploring uncertain, potentially competing directions, which are behaviors that do not emerge from rewarding parallel delegation alone.

Finally, we compare against a model trained to utilize Reasoning Cache (RC)~\citep{reasoning_cache}, a reasoning harness for scaling sequential test-time compute. RC trains models to iteratively improve their solutions by reasoning from compact summaries of previous CoTs, which enables serial exploration without relying on a single long reasoning trajectory. Unlike \methodname{}, however, RC relies on exploration directions to emerge implicitly within individual CoTs, rather than explicitly learning to coordinate exploration across directions. We train Qwen3.5-9B using the standard RC training protocol (see Appendix~\ref{app:rc-rsa}), allowing for $T=12$ RC turns. While our RC model improves substantially over the base model, it still significantly underperforms \methodname{}-RL-9B across all three benchmarks. This suggests that explicitly allocating test-time compute to identifying and delegating promising exploration directions is more effective than relying on new directions to emerge implicitly through repeated CoT reasoning.

\begin{AIbox}{Key Takeaways: Effective orchestration requires specialized training}
\begin{itemize}
 \setlength{\leftskip}{-15pt}
 \item Improving task solving via standard RL does not yield better orchestration. \methodname{} RL outperforms these baselines within the harness, despite their stronger direct CoT performance.
 \item Multi-turn RL alone or a harness is insufficient for good orchestration. Without \methodname{} midtraining, direct \methodname{} RL and PARL fail to overcome pathological orchestration behaviors.
 \item Explicitly orchestrating exploration outperforms relying on new directions to emerge implicitly through repeated CoT reasoning, as in trained RC.
\end{itemize}
\end{AIbox}

%% file: sections/ablations.tex
\vspace{-0.2cm}
\subsection{Ablating the Components of \methodname{}}
\label{sec:ablations}
\vspace{-0.1cm}

\begin{table}[!t]
\centering
\begin{minipage}[t]{0.485\textwidth}
\vspace{0pt}
\centering
\footnotesize
\setlength{\tabcolsep}{2pt}
\caption{\textbf{\emph{Benchmark performance of baseline RL methods.}} All models start from Qwen3.5-9B. Direct \methodname{} applies \methodname{} RL without midtraining. PARL uses spawning-based multi-agent RL for training and the same harness for inference. Trained RC uses compaction-based training and inference. All tested RL baseline methods significantly underperform \methodname{}.}
\label{tab:rl-without-midtraining}
\begin{tabularx}{\linewidth}{@{}Xccc@{}}
\toprule
\textbf{Training / Inference} & \textbf{TCSBench} & \textbf{ArxivMath} & \shortstack{\textbf{IMO-}\\\textbf{ProofBench}} \\
\midrule
Base / CoT & 11.1 & 20.8 & 25.8 \\
Direct \methodname{} RL / \methodname{} & 13.4 & 21.9 & 32.2 \\
PARL / PARL & 19.0 & 12.5 & 29.4 \\
Trained RC / RC & 29.9 & 22.9 & 51.1 \\
\midrule
\rowcolor{lightblue}
\methodname{}-RL-9B & \textbf{34.2} & \textbf{40.6} & \textbf{62.2} \\
\bottomrule
\end{tabularx}
\end{minipage}\hfill
\begin{minipage}[t]{0.485\textwidth}
\vspace{0pt}
\centering
\footnotesize
\setlength{\tabcolsep}{2pt}
\caption{\textbf{\emph{TCSBench performance under orchestrator and executor model swaps.}}
We evaluate larger models as orchestrators or executors within the \methodname{} harness.
$\Delta$ CoT denotes improvement over direct CoT inference with the larger model. The \methodname{}-RL-27B orchestrator achieves the highest performance when paired with a larger executor, outperforming configurations that use the larger model as orchestrator.}

\label{tab:role-swaps}
\setlength{\tabcolsep}{4pt}
\begin{adjustbox}{max width=1.10\linewidth,center}
\begin{tabular}{@{}llcc@{}}
\toprule
\textbf{Orchestrator} & \textbf{Executor} & \textbf{Score} & \textbf{$\Delta$ CoT} \\
\midrule
DeepSeek-V4-Flash & DeepSeek-V4-Flash & 61.3 & +10.9 \\
\methodname{}-RL-27B & DeepSeek-V4-Flash & \textbf{68.2} & \textbf{+17.8} \\
DeepSeek-V4-Flash & \methodname{}-MidT-27B & 58.3 & +7.9 \\
\midrule
Inkling-2-Small & Inkling-2-Small & 69.0 & +5.0 \\
\methodname{}-RL-27B & Inkling-2-Small & \textbf{74.1} & \textbf{+10.1} \\
Inkling-2-Small & \methodname{}-MidT-27B & 67.0 & +3.0 \\
\bottomrule
\end{tabular}
\end{adjustbox}
\end{minipage}
\end{table}

Having established the importance of \methodname{} orchestration training, we now investigate which components of \methodname{} contribute to its effectiveness. In particular, we ask how performance depends on the capabilities of the orchestrator and executor, which roles benefit from targeted training, and how our RL design choices (the exploration bonus and context buffer) affect downstream performance.

\textbf{Trained orchestrators can effectively leverage stronger executors.} We investigate how orchestration and execution capabilities interact by swapping the orchestrator and executor roles between \methodname{}-RL-27B and two stronger general-purpose models, DeepSeek-V4-Flash-0731 and Inkling-2-Small. As shown in Table~\ref{tab:role-swaps}, using these larger models as orchestrators, either with themselves or with our midtrained 27B executor, yields worse performance than using them as executors under our trained \methodname{}-RL-27B orchestrator. Conversely, we find that pairing our trained orchestrator with these stronger executors outperforms configurations in which the larger models orchestrate their own exploration.

Our findings highlight three important points. First, while our work focuses primarily on improving orchestration, execution quality is also important, as incorrect executor findings may propagate through the accumulated exploration context and ``poison'' subsequent orchestration and final answer reasoning. Crucially, however, execution quality can be improved by substituting a stronger existing model as the executor, without requiring additional orchestration training. Second, strong general-purpose reasoning capabilities do not necessarily translate into effective orchestration, as is consistent with the behavioral limitations identified in Section~\ref{sec:exploration}. Third, our trained orchestrator can effectively direct much stronger executors, which suggests that specialized orchestration training and stronger execution capabilities are complementary approaches to improving \methodname{} performance.

\textbf{Removing role-specific training degrades performance.} Next, we ablate the roles included in midtraining and RL. For midtraining, we omit the training samples corresponding to one of orchestration, execution, or final-answer generation, and substitute the base model for that role during evaluation, and report our results in Figure~\ref{fig:training-role-drops}. We find that removing data for any of these roles reduces performance across all three benchmarks. Omitting executor training has the greatest effect on TCSBench and IMO-ProofBench, while omitting orchestrator training has the greatest effect on ArxivMath. These results suggest that midtraining improves multiple complementary capabilities: proposing useful directions, executing them, and synthesizing their findings into the correct final answer. For RL, we separately ablate optimization of the direction generation (orchestration) and final-answer generation, while keeping all other design choices the same. Both ablations reduce performance substantially across all benchmarks. This suggests that learning to select effective exploration directions and learning to use exploration findings when writing final answers both contribute substantially to the benefits of multi-turn RL.

\begin{table}[!t]
\centering
\begin{minipage}[t]{0.515\textwidth}
\vspace{0pt}
\captionsetup{type=figure,font=footnotesize}
\centering
\includegraphics[width=\linewidth]{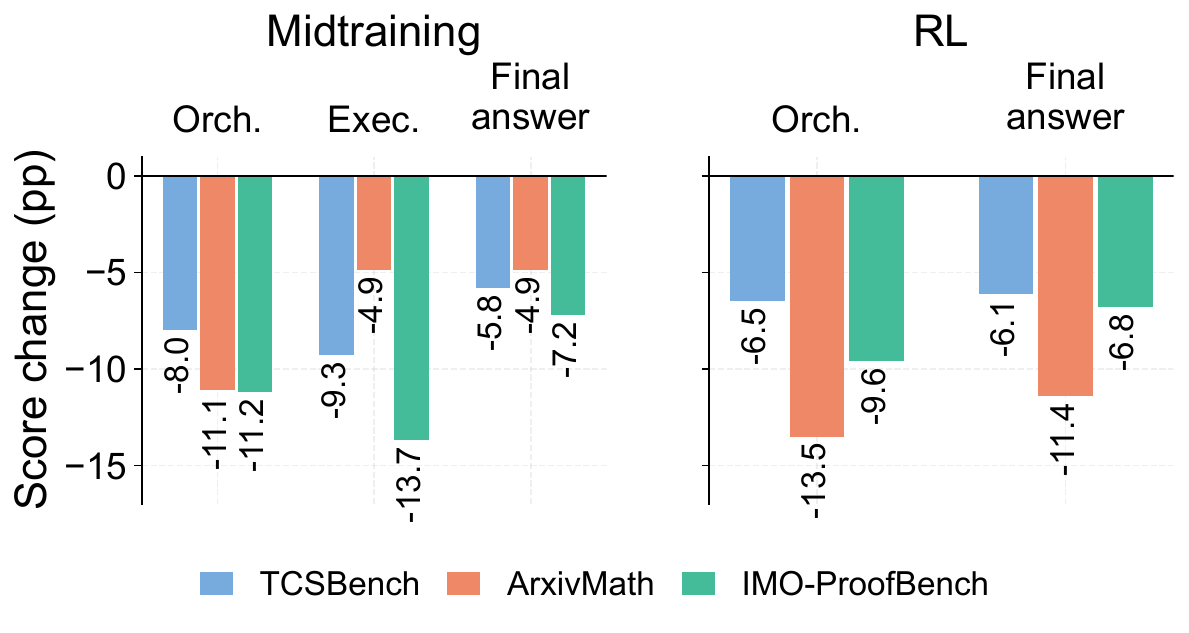}
\caption{\textbf{\emph{Benchmark performance change for 9B models when specific training roles are omitted.}} Midtraining removes the named role's demonstrations and uses the base model for that role at evaluation. RL omits optimization of the named role. Removal of any training role negatively impacts \methodname{} performance.}
\label{fig:training-role-drops}
\end{minipage}\hfill
\begin{minipage}[t]{0.455\textwidth}
\captionsetup{type=table,font=footnotesize}
\vspace{0pt}
\centering
\footnotesize
\setlength{\tabcolsep}{2pt}

\vspace*{4.8pt}
\begin{tabularx}{\linewidth}{@{}Xccc@{}}
\toprule
\textbf{Configuration} & \textbf{TCSBench} & \textbf{ArxivMath} & \shortstack{\textbf{IMO-}\\\textbf{ProofBench}} \\
\midrule
\multicolumn{4}{@{}l}{\textit{Exploration-bonus schedule}} \\
No bonus & 31.8 & 33.3 & 55.9 \\
Always-on & 32.1 & 34.1 & 60.3 \\
\rowcolor{lightblue}
Early only (default) & \textbf{34.2} & \textbf{40.6} & \textbf{62.2} \\
\midrule
\multicolumn{4}{@{}l}{\textit{Context buffer}} \\
w/o buffer & \textbf{34.5} & 37.5 & \textbf{62.2} \\
\rowcolor{lightblue}
w/ buffer (default) & 34.2 & \textbf{40.6} & \textbf{62.2} \\
\bottomrule
\end{tabularx}
\par\vspace{4pt}
\caption{\textbf{\emph{Benchmark performance of 9B \methodname{}-RL models under different RL ablations.}} Removing the exploration bonus or retaining it throughout training reduces performance. Context reuse enables training at greater  depths while maintaining comparable downstream performance.}
\label{tab:rl-mechanisms}
\end{minipage}
\end{table}

\textbf{Early exploration regularization improves RL.} We ablate our RL exploration bonus by either removing it entirely or retaining it throughout the entire RL training run rather than removing it halfway. We report our results in Table~\ref{tab:rl-mechanisms}. We find that removing the bonus consistently reduces performance while also reducing the mean number of proposed directions per turn from 4.5 (in our default setup) to less than 2. Retaining the bonus throughout all of training also underperforms our default schedule, and this time we see an increase in the number of proposed directions per turn to about 6.2, with a corresponding reduction in the mean number of exploration turns from 7.6 to 6.3. These results suggest that the exploration bonus helps prevent an early collapse in exploration breadth, but that excessive regularization can favor breadth at the expense of sustained exploration across turns. Applying the bonus only during early training therefore provides a useful balance by encouraging diverse exploration initially before allowing outcome rewards to determine which exploration strategies are most effective.

\textbf{Context reuse reduces training cost without sacrificing performance.} We now ablate the RL context buffer, which serves to reduce the cost of generating multi-turn rollouts by reusing previously generated partial explorations. We train with up to $T=8$ turns and allow rollouts to start from buffered contexts containing up to two completed turns. Without the buffer, every rollout must begin from scratch, so we reduce the training horizon to $T=5$ to approximately match rollout compute. We evaluate both models under the same inference configuration, with up to $T=12$ turns. As shown in Table~\ref{tab:rl-mechanisms}, the two configurations are broadly comparable, with a modest advantage for the buffered model on ArxivMath. Notably, even the unbuffered model trained with only $T=5$ turns achieves strong performance when evaluated at $T=12$, which demonstrates that the learned orchestration behaviors can generalize beyond the training horizon. This suggests that relatively short-horizon RL training can suffice for effective orchestration at substantially greater inference depths, although training at greater depths may eventually be necessary to sustain further improvements as test-time compute is scaled beyond $T=12$.

\begin{AIbox}{Key Takeaways: Ablation studies}
\begin{itemize}[itemsep=-2pt]
 \setlength{\leftskip}{-15pt}
\item Our trained orchestrator outperforms stronger models at orchestrating their own exploration, and benefits further from pairing with them as executors. Removing supervision for individual training roles during midtraining, or omitting their training via RL, reduces performance. 
 \item  Early exploration regularization via an exploration bonus during \methodname{} RL encourages useful
 exploration behavior that improves performance. Context reuse via the context buffer enables more efficient
 training at greater depths.
\end{itemize}
\end{AIbox}

%% file: sections/discussion.tex
\vspace{-0.2cm}
\section{The Dynamics of Orchestrating Exploration}
\label{sec:discussion}
\vspace{-0.2cm}

Our experiments in Section~\ref{sec:training} established the effectiveness of \methodname{} and identified the design choices responsible for its improvements. In this section, we conduct a deeper investigation into how learned exploration works. In particular, we study whether exploring diverse directions contributes to performance beyond simply increasing test-time compute  (i.e., whether improving diversity of directions matters), and why the benefits of learned orchestration eventually plateau as exploration progresses.

\vspace{-0.2cm}
\subsection{Does Exploration Diversity Matter?}
\label{sec:exploration-diversity}
\vspace{-0.1cm}

Does \methodname{} benefit specifically from exploring diverse directions, or do its gains arise from the more general benefits of additional test-time compute? \methodname{} could, for instance, improve performance simply by providing additional sequential compute to refine and verify existing work, or by enabling more independent solution attempts through parallel execution. Neither mechanism requires exploring more broadly, and both could be amplified through training within existing reasoning harnesses. We therefore test whether the diversity of exploration contributes to performance at all.

\begin{figure}[!t]
    \centering
    \includegraphics[width=\textwidth]{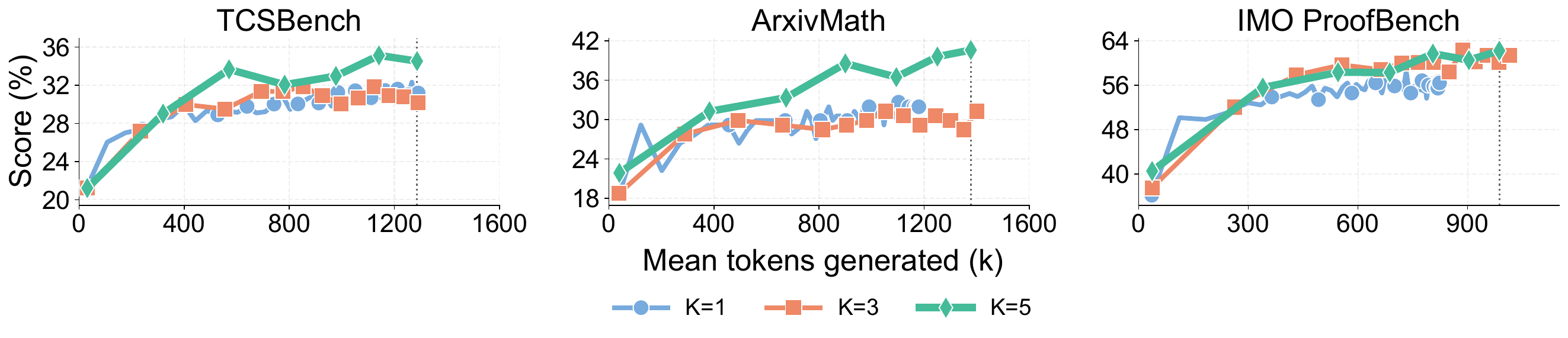}
    \vspace{-0.8cm}
    \caption{\textbf{\emph{Depth- vs. breadth tradeoff for test-time scaling performance of \methodname{}-RL-9B.}} We evaluate the default $K=5$ run at turns $T \in \{0, 2, ..., 12\}$ by forcing final-answer generation at each depth for non-terminated trajectories. We plot benchmark performance against the mean total number of tokens generated. We then evaluate at $K=1$ and $K=3$, and adjust the corresponding maximum turns $T$ in order to compare against our default configuration at matched compute budgets. Maintaining sufficient parallel breadth generally yields better performance than compensating for fewer directions with additional sequential depth, particularly on TCSBench and ArxivMath.}
    \label{fig:compute_matched_k_scaling}
\end{figure}

\textbf{Parallel exploration over directions provides gains beyond additional sequential compute.} We first test whether \methodname{}'s gains can be recovered through sequential compute alone. If so, allocating the same compute to fewer directions per turn but allowing more turns should yield comparable performance. Concretely, we evaluate \methodname{}-RL-9B while restricting execution to the first $K\in{1,3}$ directions proposed at each turn (replacing our default of $K=5$). We compensate for smaller $K$ by allowing for more turns, and compare performance at matched token budgets. We illustrate our results in  Figure~\ref{fig:compute_matched_k_scaling}.

Even when compensated with additional sequential exploration turns, restricting breadth to $K=1$ or $K=3$ fails to recover the performance of $K=5$ on TCSBench and ArxivMath. On IMO-ProofBench, $K=3$ achieves comparable performance to $K=5$, suggesting that less parallel exploration may suffice on relatively easier problems. Interestingly, the improvements with increasing $K$ are not always positive, with $K=1$ and $K=3$ performing similarly on TCSBench and ArxivMath. One possible explanation is that sufficiently challenging problems require broader exploration before good approaches are discovered. Overall, our results suggest that sequential depth cannot always substitute for broader parallel exploration, particularly on challenging problems.

\Needspace{16\baselineskip}
\begin{wraptable}{r}{0.45\textwidth}
\vspace{-0.2cm}
\captionsetup{type=table}
\centering
\footnotesize
\captionsetup{font=footnotesize}
\setlength{\tabcolsep}{2pt}
\begin{adjustbox}{max width=\linewidth}
\begin{tabular}{@{}lccc@{}}
\toprule
\shortstack{\textbf{Directions}\\\textbf{retained}} & \textbf{TCSBench} & \textbf{ArxivMath} & \shortstack{\textbf{IMO-}\\\textbf{ProofBench}} \\
\midrule
$D=1$ & 29.0 & 32.6 & 57.8 \\
$D=2$ & 31.8 & 36.8 & 61.9 \\
\rowcolor{lightblue}
Default & \textbf{34.2} & \textbf{40.6} & \textbf{62.2} \\
\bottomrule
\end{tabular}
\end{adjustbox}
\vspace{-0.1cm}
\caption{\textbf{\emph{Benchmark performance of \methodname{}-RL-9B under reduced exploration-direction diversity.}} We replace distinct directions proposed by the orchestrator with duplicates. Exploring a greater diversity of directions consistently improves performance.}
\label{tab:direction-diversity}
\vspace{-0.1cm}
\end{wraptable}

\textbf{Reducing direction diversity at matched compute hurts performance.} Next, we test whether \methodname{} merely benefits from additional independent execution attempts. We evaluate \methodname{}-RL-9B while restricting the number of distinct directions executed in parallel. At turn $t$, let $K_t$ be the number of directions proposed by the orchestrator. We retain the first $d_t=\min(D,K_t)$ directions in their original generation order and replace the remaining $K_t-d_t$ directions with duplicates sampled uniformly from those retained. We execute all $K_t$ directions, with $T=12$ as usual. Since execution remains stochastic, repeated directions can still yield different findings, much as in parallel sampling. Unlike the preceding breadth-depth experiment, which trades parallel for sequential compute, this experiment holds the compute allocation fixed and therefore tests whether explicitly proposing distinct directions provides benefits beyond stochastic exploration.

We report our findings in Table~\ref{tab:direction-diversity}. We find that replacing distinct directions with duplicates consistently lowers performance, with especially large effects on the research-level benchmarks TCSBench and ArxivMath. Retaining two directions recovers some of this gap but remains below the unaltered setup. These results suggest that allocating execution attempts to distinct high-level directions is more useful than repeatedly investigating fewer directions even when we are allowed to perform independently sampled rollouts, particularly on open-ended problems.


\begin{wrapfigure}{r}{0.32\textwidth}
\centering
\includegraphics[width=\linewidth]{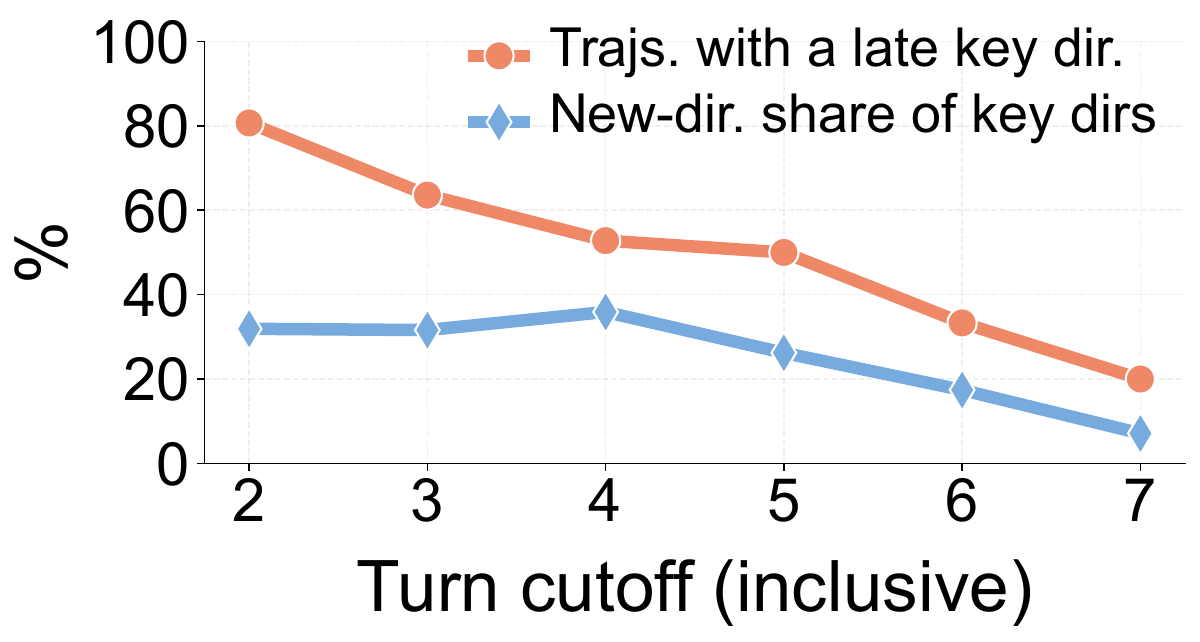}
\vspace{-0.7cm}
\caption{\textbf{\emph{Key directions identified across turns in successful \methodname{}-RL-9B rollouts.}} The orange line plots the \% of  rollouts containing at least one key direction at or after each cutoff. The blue line plots the \% of key directions at or after each cutoff that are classified as new directions. New key directions continue to emerge late into exploration.}
\label{fig:late-key-contributions}
\vspace{-0.5cm}
\end{wrapfigure}

\textbf{New directions contribute key ideas throughout exploration.} Finally, we investigate whether exploring new directions continues to yield useful findings at later stages of reasoning. We analyze successful \methodname{}-RL-9B trajectories on TCSBench (defined as scoring $\geq 5/7$) with up to $T=12$ turns. First, we use GPT-6.1-Sol (\texttt{medium}) to classify each executed direction as a new direction, continuation, or verification, following Section~\ref{sec:cot-contract} and Appendix~\ref{app:direction-analysis}. Second, we use GPT-6.1-Sol to identify \emph{key directions}, defined as directions that make explicit contributions (as judged by GPT-6.1-Sol) toward satisfying at least one item in the  rubric. We then analyze these annotations cumulatively backward from each turn cutoff, considering key directions executed at that turn or any subsequent turn. This allows us to examine whether important directions continue to emerge late in exploration and whether they originate from new directions.

Figure~\ref{fig:late-key-contributions} reports two complementary statistics at each exploration turn: the fraction of successful trajectories containing at least one key direction at or after that turn, and the fraction of these later key directions classified as new directions. We find that key directions continue to emerge well into exploration: half of successful trajectories contain at least one key direction at turn five or later, and 20\% contain one at turn seven or later. Moreover, new directions account for a substantial fraction of these contributions. These findings suggest that exploring new directions continues to produce important results even after many turns.

\par
\WFclear
\begin{AIbox}{Key Takeaways: Exploration over diverse directions is critical to \methodname{}'s strong performance}
\begin{itemize}[itemsep=-2pt]
 \setlength{\leftskip}{-15pt}
 \item Additional sequential depth cannot fully compensate
 for reduced parallel exploration breadth.
 \item At comparable total inference compute, exploring distinct directions
 outperforms repeated parallel executions on fewer
 directions.
 \item New directions continue to contribute key findings late into exploration, although the rate at which this occurs declines with depth.
\end{itemize}
\end{AIbox}

\vspace{-0.1cm}
\subsection{Why does \methodname{} Eventually Plateau?}
\label{sec:lore-limits}
\vspace{-0.1cm}

Although \methodname{} sustains productive exploration beyond 1M tokens, its performance eventually plateaus (Figure~\ref{fig:ttc}). What prevents further progress as we spend test-time compute? One obvious limitation is the accumulation of execution errors: over multiple turns, incorrect findings from executors may propagate through the accumulated context. Indeed, our executor-swapping experiments in Section~\ref{sec:ablations} demonstrate that stronger executors can substantially improve \methodname{} performance, likely by reducing the rate at which execution errors are accumulated. While this effect may be significant, improvements to the general reasoning and problem-solving capabilities of LLMs will likely produce more reliable executors. This offers a  straightforward avenue for mitigating this limitation using normal RL techniques.

In this section, we therefore study a second possibility that is more directly related to our central question of how models orchestrate exploration: that the orchestrator itself becomes increasingly committed to existing directions as exploration progresses, making it difficult to abandon unsound approaches and pursue alternatives. This would suggest that \textbf{\emph{exploration contraction persists even under learned orchestration}}, despite its substantially delayed onset relative to standard CoT reasoning. We investigate this possibility by examining the gap between sequential exploration and independent sampling, followed by analysis of how the orchestrator's tendency to abandon bad approaches changes with depth.

\begin{wrapfigure}{r}{0.28\textwidth}
    \centering
    \includegraphics[width=\linewidth]{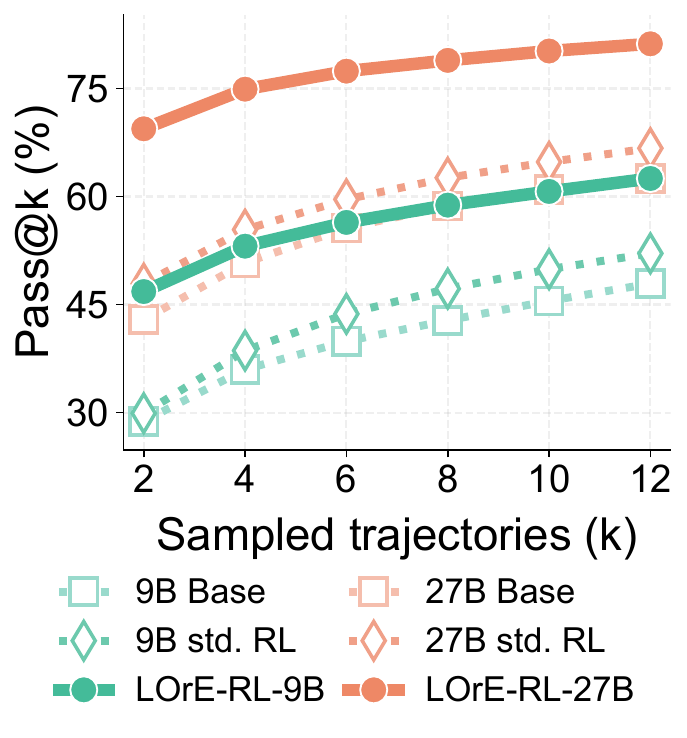}
    \vspace{-0.7cm}
\caption{\textbf{\emph{Pass@$k$ scores on ArxivMath.}} We independently sample $k$ complete \methodname{} trajectories, and report the probability that at least one produces the correct answer. Performance improves with additional independent samples.}
    \label{fig:arxivmath-passk}
    \vspace{-0.5cm}
\end{wrapfigure}

\textbf{Parallel sampling and the limits of orchestration-based exploration.} To begin, we  investigate the pass@$k$ performance of \methodname{} on ArxivMath. We independently sample $k$ complete \methodname{} trajectories, each with up to $T=12$ orchestration turns, and measure the probability that at least one trajectory produces the correct answer. As shown in Figure~\ref{fig:arxivmath-passk}, pass@$k$ continues to improve substantially with $k$. Together with the plateau in test-time scaling (Figure~\ref{fig:ttc}), this suggests that \methodname{} does not recover all the benefits 
of parallel exploration through additional orchestration turns, as  individual trajectories can stop making progress even on problems that the same policy can solve from a fresh start. One possible explanation is that accumulated context, which independent restarts discard, increasingly constrains the orchestrator to established approaches, including bad ones. We investigate this hypothesis in the following experiment.

\begin{figure}[!t]
\centering
\includegraphics[width=\textwidth]{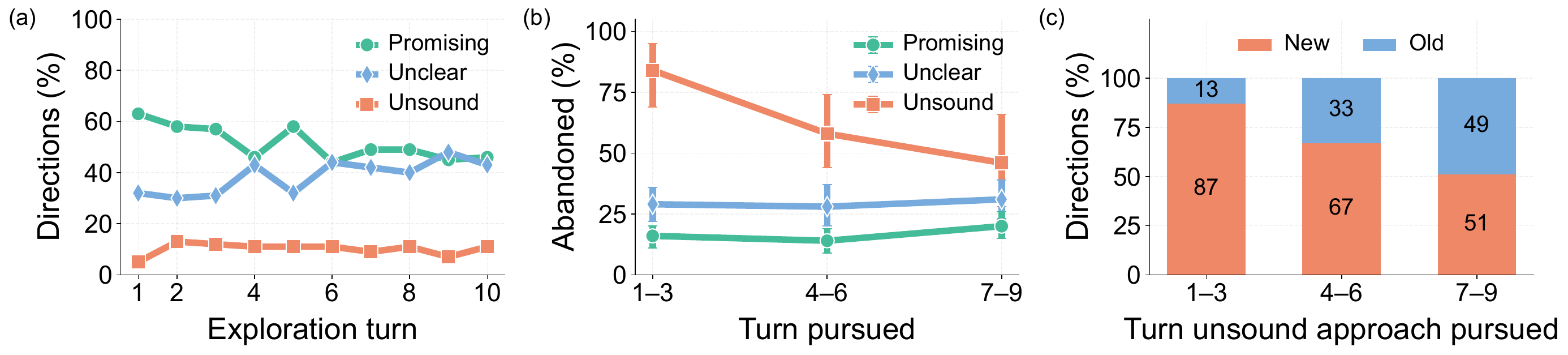}
\caption{\footnotesize{\emph{\textbf{Understanding \methodname{}'s test-time plateau.}}
\textbf{(a)} Quality of approaches pursued by each turn's directions. The orchestrator generally avoids directions with unsound underlying approaches.
\textbf{(b)} Rate of abandonment of approaches of varying quality. The orchestrator's tendency to abandon unsound approaches reduces with depth.
\textbf{(c)} Directions pursued after abandoning an unsound approach, grouped by the turn at which it was pursued. The orchestrator increasingly explores directions with old underlying approaches with increasing depth. All experiments conducted on \methodname{}-RL-27B on ArxivMath.}}
\label{fig:section62-ideas}
\end{figure}

\textbf{The orchestrator becomes increasingly committed to unsound approaches.} We analyze directions proposed by \methodname{}-RL-27B on ArxivMath. For each direction, we use GPT-6.1-Sol to identify the underlying approach it pursues and, based on the reference solution, classify this approach as \emph{promising} (useful towards solving the problem), \emph{unsound} (unable to succeed even if executed correctly), or \emph{unclear}. Since the same approach is often pursued by several directions across turns, we then track how approaches evolve over the course of each trajectory. We say the orchestrator \emph{abandons} an approach if no direction in the next three turns continues to pursue it. We illustrate our findings in Figure~\ref{fig:section62-ideas}.

Our experiment reveals three findings. First, the fraction of directions pursuing unsound approaches remains relatively stable across turns (Figure~\ref{fig:section62-ideas}(a)), so the orchestrator does not increasingly pursue them at greater depths. Second, while the orchestrator initially abandons unsound approaches far more readily than promising ones, this selectivity declines substantially with depth (Figure~\ref{fig:section62-ideas}(b)). Third, even after abandoning an unsound approach, it increasingly returns to previously explored approaches rather than pursuing new ones (Figure~\ref{fig:section62-ideas}(c)). This growing persistence is costly: each turn spent on an unsound approach adds its findings to the accumulated context, where subsequent directions and executors may build on them. This diverts compute from better alternatives and propagates flawed results into the final answer, likely contributing to the plateau in test-time scaling.

\textbf{Targeted feedback does not fully restore the ability to abandon unsound approaches.} Does the orchestrator persist with unsound approaches because it fails to recognize their flaws, or because it struggles to move away from them even once these flaws are identified? To investigate, we resume \methodname{}-RL-27B trajectories from intermediate states where an unsound approach is still being pursued and has not been explicitly rejected. We allow up to three additional orchestration turns and compare two conditions: continuing without intervention, and providing an oracle hint identifying the current approach as unsound, without revealing a correct approach.

\begin{wrapfigure}{r}{0.4\textwidth}
\vspace{-0.7cm}
\centering
\includegraphics[width=0.98\linewidth]{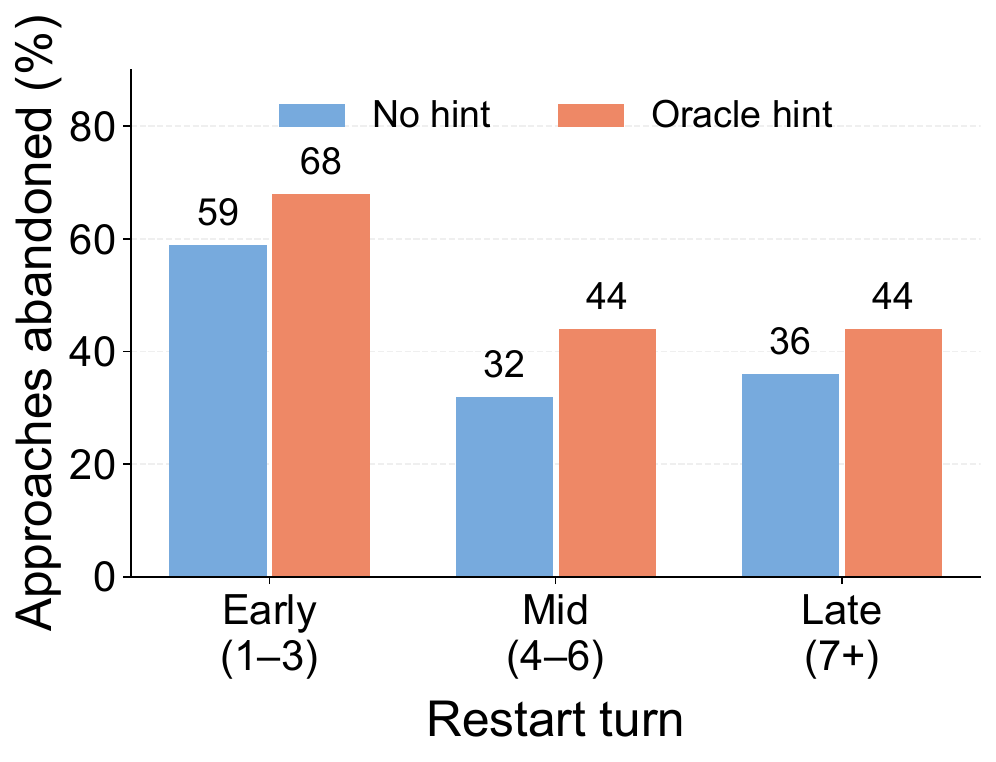}
\vspace{-0.3cm}
\caption{\footnotesize{\textbf{\emph{Abandonment of unsound approaches under targeted feedback at different turns.}}
We compare continuation without intervention against oracle hints identifying unsound approaches at early, middle, and late exploration turns.
Oracle hints increase the likelihood of abandoning unsound approaches, but become less effective at greater exploration depths.}}
\label{fig:hinted-abandonment}
\vspace{-0.4cm}
\end{wrapfigure}

As shown in Figure~\ref{fig:hinted-abandonment}, oracle hints consistently increase the likelihood of abandoning unsound approaches, suggesting that recognizing their flaws can help redirect exploration. However, this improvement is small and does not overcome the difficulty of abandoning unsound approaches at later depths: even with oracle hints, late-stage continuations abandon unsound approaches less often than early-stage continuations without any intervention. The orchestrator's increasing commitment to unsound approaches therefore cannot be explained solely by a failure to recognize flaws. Rather, these results suggest that the issue is behavioral, with the orchestrator becoming increasingly unwilling to abandon bad approaches even if it knows they are unsound.

\enlargethispage{2\baselineskip}
\textbf{Why does exploration contraction persist in \methodname{}?}
We hypothesize that contraction persists because the orchestrator, like a single CoT, conditions exploration on a growing context containing prior work. \methodname{} accumulates this context far more slowly than a CoT, as it retains only compact execution summaries rather than every generated token, which likely contributes to the delayed onset of contraction. Additionally, during this time, the orchestrator is able to explore several different directions in parallel, which provides broader coverage of the search space. Nevertheless, the accumulated context becomes increasingly dominated by findings from established approaches, making qualitatively different directions progressively harder to generate as natural language continuations, as observed within CoTs in Section~\ref{sec:exploration}. Outcome-based RL then further reinforces this by rewarding the orchestrator for producing a final answer within the allotted budget. Thus, while orchestration substantially delays contraction, it does not remove the underlying dependence on accumulated context. This motivates future work on context management within the \methodname{} harness that preserves useful findings while discarding unproductive context that may reinforce contraction.

\begin{AIbox}{Key Takeaways: \methodname{} orchestration delays but does not eliminate exploration contraction}
\begin{itemize}[itemsep=-2pt]
 \setlength{\leftskip}{-15pt}
 \item Independent sampling continues to improve performance after sequential exploration plateaus. This suggests that individual trajectories may fail to discover solutions accessible through fresh starts, potentially due to accumulated execution errors or exploration contraction.
 \item As exploration progresses, the orchestrator becomes less likely to abandon unsound ideas and increasingly returns to previously explored approaches. Explicit feedback identifying unsound ideas does not  overcome this tendency, providing further evidence of exploration contraction.
\end{itemize}
\end{AIbox}


%% file: sections/conclusion.tex
\vspace{-0.2cm}
\section{Conclusion and Future Work}
\label{sec:conclusion}
\vspace{-0.2cm}

In this paper, we characterized and then studied \emph{exploration contraction}, the tendency for LLMs to devote progressively less of their CoT reasoning to exploring new directions as reasoning progresses. We showed that this contraction occurs even in incorrect trajectories, where exploring qualitatively different approaches may be necessary for further progress, and that existing reasoning harnesses do not resolve it, as they still rely on individual CoTs to implicitly explore and discover new directions. Multi-agent orchestration offers a natural way to reduce contraction by \textbf{(1)} separating the decision of which directions to explore from their execution, which allows the orchestrator to reason explicitly about directions and ``jump'' between them across model calls; \textbf{(2)} enabling multiple directions to be explored in parallel; and \textbf{(3)} accumulating only compact summaries of execution findings rather than full reasoning traces, which slows the growth of context that drives contraction. However, we found that existing open-weight LLMs are poor orchestrators of exploration, and that this ability does not reliably improve with scale. 

To address this, we introduced \methodname{}, which combines synthetic midtraining with multi-turn RL to teach the orchestrator to orchestrate exploration across complementary directions. Our 9B and 27B models improve performance and scale test-time compute on challenging benchmarks across computer science, mathematics, and the natural sciences, with gains continuing beyond 1M tokens of test-time compute. Our analyses further show that explicitly exploring diverse directions through orchestration provides benefits to performance beyond additional scaling of sequential/parallel compute.

There are several promising directions for future work. In Section~\ref{sec:discussion}, we discuss an important remaining challenge: learned orchestration delays exploration contraction, but individual trajectories still plateau on problems that the same policy can solve from a fresh start. Although \methodname{} explores the search space far more effectively than standard CoT (by benefitting from the sampling of parallel directions, as we show in Section~\ref{sec:exploration-diversity}), the substantial gains from pass@\(k\) sampling over complete \methodname{} trajectories suggest that there exists considerable room for improvement. Our subsequent analysis showed that, as exploration deepens, the orchestrator struggles to abandon unsound approaches and pursue new alternatives, even when explicitly told that its current approach is unsound. These observations motivate training the orchestrator explicitly for recovery from unsuccessful exploration, including learning when to revisit earlier assumptions and when to make larger transitions between approaches. However, it remains unclear whether repeatedly alternating between synthetic midtraining and multi-turn RL is the right way to achieve this. Can we automate this process, or develop methods that avoid eventual contraction altogether? One promising direction is adaptive context management for the orchestrator that preserves useful findings while reducing commitment to unproductive directions. 

Another important direction concerns RL training for such multi-agent systems more broadly. Our problems do not admit a natural decomposition into independent parallel subtasks, and exploration directions often overlap, which complicates credit assignment: how should rewards be attributed to individual directions according to their contributions to eventual success? Relying on outcome rewards alone sidesteps this question, but in our experience requires substantial sampling compute and yields slower learning than standard reasoning RL. This motivates developing training mechanisms that help models understand how their proposed directions contribute to downstream progress and to anticipate the consequences of their exploration decisions.

\vspace{-0.2cm}
\section*{Acknowledgements}
\vspace{-0.2cm}
We thank Lewis Tunstall, Apurva Gandhi, Max Sobol Mark, Anikait Singh, Sreyas Venkataraman, Gene Yang, members of the CMU AIRe lab, as well as the broader CMU community for informative feedback and discussions that shaped this work. AK and IW thank the audience from the CMU ML seminar, the Columbia data science and ML seminar, and the CMU agents and RL seminar for feedback and questions on earlier versions of this work. AK and VG thank Pat Shafto for feedback and discussions. This work was supported primarily by a DARPA expMATH grant, along with an Amazon gift. IW is supported by a Croucher fellowship and YQ is supported by an Amazon AI fellowship.

We thank Modal, the Orchard cluster of the FLAME center at CMU, and the ABCI cluster at AIST via the Frontia project for compute resources. We thank Schmidt Sciences for also providing access to GPU resources that helped with some of the earlier results in this project. We thank OpenAI and Google Cloud for API credits for GPT and Gemini models respectively. We thank Amazon for providing AWS credits that supported some of the evaluations in this work. 

%% file: sections/appendix.tex
\newpage
\part*{Appendices}

\section{TCSBench and TCSTraining}
\label{app:tcsbench}

TCSBench and TCSTraining are datasets of research-level theoretical computer science (TCS) problems assembled as part of this work, for evaluation and training respectively. Our motivation is to provide high-quality problems whose difficulty and scope reflect reasoning at the frontier of mathematical and scientific knowledge. By drawing on results from recent research papers, these datasets target exploration, discovery and problem-solving skills beyond standard textbook or competition problems.

To construct TCSBench and TCSTraining, we use the \emph{Papers-To-Proof-Problems} pipeline\footnote{\url{https://github.com/IanYHWu/papers-to-proof-problems}.}, which we developed for converting results from research papers into standalone proof-based problems, each accompanied by a reference answer and a grading rubric. The pipeline applies refinement and quality checks to support clear problem statements and consistent rubric-based evaluation. Beyond the present datasets, it provides a reusable means of extracting problems from newly published literature, thereby allowing evaluation sets to be refreshed as models and the research frontier advance. We first describe the pipeline (Appendix~\ref{app:tcsbench-construction}), and then describe how we apply it to TCS papers to construct our two datasets (Appendix~\ref{app:tcsbench-datasets}).

\subsection{The Papers-To-Proof-Problems Pipeline}
\label{app:tcsbench-construction}

Given a collection of research papers, the pipeline converts their results into standalone reasoning problems, each accompanied by a reference answer and a rubric for partial-credit evaluation.

\textbf{Paper collection and theorem extraction.} The pipeline collects paper metadata and available full-text PDFs from conference websites, and then converts the PDFs into Markdown for processing. We use Gemini-3.8-Flash to extract the mathematical components of each paper, including definitions, assumptions, theorems, lemmas, constructions, and proof techniques. We merge duplicate components within each paper and organize them into a directed dependency graph: this allows us to keep track of how different components of the paper relate to each other, which, as we discuss later, allows us to provide only the relevant components to the problem-generating LLM. Having constructed the base graph, we then augment it with associated proofs, proof sketches, and citations from the main text and appendices. A subsequent review, conducted using GPT-6.1-Sol, checks for missing components, incorrect dependencies and other structural inconsistencies, and then proposes and applies corrections.

\textbf{Generating standalone reasoning problems.} We use the extracted graph to generate problems targeting substantive results from each paper. The pipeline supports two principal task types: \emph{proof writing}, which asks for a proof of a specified result, similar to those found in traditional proof-based benchmarks; and \emph{proof strategy}, which asks for a concrete research plan for tackling a more high-level research problem.

To generate problems, we sample a key mathematical component (the ``target'') from the dependency graph (usually a theorem or a lemma). We also extract the target's surrounding dependency components (as specified by the graph), and pass all components to a generator LLM (GPT-6.1-Sol). The generator is instructed to rewrite the theorem or lemma into a standalone problem, and to include the definitions, assumptions, and background necessary to attempt the problem without access to the source paper. To increase problem difficulty, we prompt the generator to withhold intermediate constructions or results whose disclosure could substantially simplify the problem. We also prompt the generator to reject unsuitable targets, such as trivial corollaries or known results that models will likely have seen before.

\textbf{Reference answers and grading rubrics.} Each generated problem is paired with a reference answer and a rubric totaling seven points. Reference answers are constructed using the extracted mathematical content and proof structure, and take the form of a proof or a high-level proof strategy, depending on the task. The rubric is constructed using GPT-6.1-Sol based on this reference answer, and assigns partial credit to substantive components of a solution, identifies common incorrect approaches, and allows appropriately justified alternative solutions.

\textbf{Refinement and automated quality filtering.} We refine generated problems to remove excessive guidance, such as explicit proof outlines, revealed intermediate steps, or supplied results that provide overly generous help in establishing the target. This stage is instructed to preserve the mathematical task and the information required to make it self-contained. We use GPT-6.1-Sol as the refiner model. After refinement, we conduct an LLM audit to assess each problem for clarity, self-containedness, fairness, and alignment with its reference answer. Problems are rejected when they contain missing assumptions, ambiguous targets, dependence on unstated source-specific knowledge, or insufficient information for a meaningful attempt. Lemma-identification problems are additionally assessed for whether their answer space is sufficiently constrained to support consistent grading. Only problems that receive a passing audit verdict are retained.

\subsection{TCSBench and TCSTraining}
\label{app:tcsbench-datasets}

We apply the pipeline to TCS papers published at STOC\footnote{\url{https://acm-stoc.org/}}, SODA\footnote{\url{https://www.siam.org/conferences-events/siam-conferences/soda27/}}, and FOCS\footnote{\url{https://ieee-focs.org/}} to construct two datasets. We have released both datasets alongside this work.

Our final evaluation benchmark contains 120 problems drawn from 60 STOC 2026 and FOCS 2026 papers, with an even split between proof-writing and proof-strategy problems. We refer to this dataset as \textbf{TCSBench} throughout this work, and use it exclusively for evaluation.

In addition to TCSBench, we generate a much larger training dataset from SODA (2024, 2025, 2026) and FOCS (2025) papers. This dataset contains approximately 3,500 problems, split approximately evenly between proof writing and proof strategy. We use it to generate \methodname{} midtraining data, as well as for RL. We refer to this dataset as \textbf{TCSTraining}.

\section{\methodname{} Midtraining Data Pipeline}\label{app:sft-pipe}

In this section, we provide additional details of our midtraining data pipeline. We also provide abridged versions of the key prompts used in this pipeline. The full versions of these prompts will be accessible in our codebase, which we release along with our work.

\textbf{Dataset.} We source problems from TCSTraining (see Appendix~\ref{app:tcsbench}) and from FineProofs~\citep{fineproofs_sft_dataset_2026}. Both data sources consist of proof-based, rubric-graded problems.

\textbf{Overview.}
Our synthetic data pipeline constructs \methodname{} harness trajectories for supervised fine-tuning. Each trajectory contains orchestration, execution, and final-answer reasoning. The pipeline is designed to demonstrate effective exploration while reducing the undesirable orchestration behaviors identified in Section~\ref{sec:lore-harness}. In particular, we separate direction generation and selection
from the synthesis of orchestration CoTs, allowing us to construct demonstrations without directly copying the direction proposer's reasoning.

The pipeline consists of three stages. Starting from a problem and an empty exploration context, we alternate between proposing and selecting directions (Stage~1) and executing them and assessing completion (Stage~2). Once an accepted final answer has been generated, we synthesize orchestration reasoning for the preceding rounds (Stage~3).

\textbf{Stage 1: Propose and select directions.}

\emph{1a. Candidate generation.}
Given the problem and accumulated exploration context, we generate
up to five candidate directions using GPT-5.6-luna
(\texttt{xhigh}), GPT-5.6-Sol (\texttt{medium}), or
DeepSeek-V4-Flash-0731 (\texttt{high}), balancing generation
cost, diversity, and quality. We prompt these models to propose
directions likely to advance the current reasoning. We retain the proposed directions but not the CoTs used to generate them, which may exhibit undesirable orchestration behaviors and are not always accessible for the GPT models.

\emph{1b. Screening and ranking.}
We use GPT-5.6-luna (\texttt{xhigh}) to assess candidates for
substantial overlap with previously explored directions and with
one another. It then ranks non-redundant candidates by their
expected utility given the current context. We accept up to
three of the highest-ranked non-redundant directions and reject
the remainder, retaining the rejection reasons. Selection does
not require that a direction ultimately succeed: an unsuccessful
investigation may still provide useful information. If no
candidate is judged suitable, we terminate collection and
discard the problem.

\textbf{Stage 2: Execute directions and assess completion.}

\emph{2a. Execution and context accumulation.}
We independently execute each selected direction using
DeepSeek-V4-Flash-0731 (\texttt{high}) and the executor
instruction $\mathcal{I}_{\mu}$. For the execution training target, we retain the full execution CoT. DeepSeek then summarizes each
execution, describing the main reasoning steps and key findings.
These summaries and their corresponding directions are appended
to the accumulated exploration context.

\emph{2b. Completion assessment and final-answer generation.}
We provide DeepSeek with the accumulated context and the
ground-truth answer, and ask whether the answer has been
established and all major claims have been verified. If the
evidence is insufficient, we return to Stage~1 with the updated context. The implementation distinguishes an ordinary phase (default: eight rounds) from a guided continuation phase (default: three further rounds). Guided continuation uses reference-answer feedback to focus subsequent exploration. The collector also permits bounded extensions when termination is deferred, so eleven rounds is not a universal hard cap. We generate a final answer conditioned on the accumulated findings and evaluate it against the grading rubric. Retention is controlled by a normalized score threshold (0.75 by default in the implementation), together with the required termination check.

We additionally assess whether the
final-answer CoT uses the accumulated findings or rederives
the solution from scratch; we generally observe substantial
reuse of the accumulated context. Execution reports and final-answer targets from accepted trajectories are retained for training,
and the trajectories proceed to Stage~3 for orchestration
CoT synthesis.

\textbf{Stage 3: Synthesize orchestration reasoning.}
Once an accepted final answer has been generated, we synthesize
orchestration CoTs for the preceding exploration rounds.
For each round, DeepSeek receives only the context available
at that point, the candidate directions, and their selection
or rejection judgments and reasons. It receives neither the
original CoT used to propose the directions nor outcomes
from subsequent rounds.

\emph{3a. Assessment of accumulated findings.}
We first prompt DeepSeek to write a reasoning fragment that
assesses what previous investigations have established, what
remains uncertain, and which questions warrant further work.

\emph{3b. Deliberation over candidate directions.}
We then prompt DeepSeek to generate successive reasoning
fragments that consider individual candidates, assess their
value, and explain why they should be pursued or set aside.
These fragments include both accepted and rejected directions,
demonstrating how to select useful investigations and reject
redundant or lower-priority alternatives. For both synthesis steps, we retain only the explicitly
generated text after DeepSeek's closing \texttt{</think>} tag,
rather than its underlying generation CoT. We concatenate the fragments into a connected orchestration trace and append the selected directions. We filter out synthesized traces  containing substantial problem-solving rather than orchestration reasoning (using GPT-5.6-Luna as the judge), and add the remaining traces to the dataset. We also synthesize explicit termination examples: given the final exploration context, the orchestrator explains why further investigation is unnecessary and stops without proposing another direction.

\begin{promptbox}{Stage 1a Prompt} You are planning the next step of an open-ended mathematical investigation. You see only the original problem and the visible exploration frontier, which documents what you have explored already. You do not have access to a reference answer or grading rubric.

In one structured response, first assess the current state and then propose at most {max_candidates} candidate directions.

The current state assessment must identify:
- what the newest frontier layer established;
- the current strategy or strategies being pursued, and their state(s);
- important unknowns, gaps, and unresolved cases;
- load-bearing claims that still need verification. Only claims actually established by an exploration in the visible frontier belong here. If the frontier is empty, nothing has been established yet, so this list must be empty.

Based on the current state assessment, propose up to 5 new candidate directions. Candidate directions that you propose will be explored and executed by another strong LLM on your behalf and added to a downstream frontier. Candidate direction types are:
- `explore`: try a genuinely different approach to tackling the problem or a subproblem;
- `develop`: push forward along an existing exploration direction;
- `verify`: independently challenge or check a specific load-bearing claim that an exploration in the visible frontier has **already established**.
\end{promptbox}

\begin{promptbox}{Stage 1b Prompt} You are reviewing proposed directions for the next layer of a mathematical investigation. You see only the original problem, the visible frontier, and the planner's state assessment and candidates. You do not have a reference answer or grading rubric.

Critique every candidate and assign exactly one `pass` or `fail` decision. Rank every candidate exactly once using consecutive integer ranks. Judge semantic value rather than wording.

Good directions are ones that:
- encourage plausible high-risk, high-upside experiments when success or failure would yield useful information;
- likely provide valuable new information that moves us forward towards solving the problem;
- propose novel but reasonable approaches to tackle the problem or any individual subproblem;
- verify load-bearing but low-confidence claims or logic that should be strengthened;

Bad directions are ones that:
- are infeasible or ungrounded, and thus have a low likelihood of contributing anything useful;
- repeat/overlap with previous directions or sibling directions. Such directions do not provide meaningful information gain. Be especially careful about directions that "reframe" or "recompute" things.
\end{promptbox}

\begin{promptbox}{Step 2a Prompt}
You are executing exactly one selected step of an ongoing investigation. Carry out the direction faithfully and in full technical detail. Use established facts from the visible frontier (prior work), but do not re-run completed work unless the direction explicitly asks for verification. Stay within the direction's scope: do not replace it with a different plan and do not continue on to unrelated next steps or manufacture a final answer to the full problem.

Show calculations, constructions, case analysis, proof details, checks, and specific obstructions as appropriate. Write the durable report as detailed, in-the-moment mathematical reasoning rather than a polished summary. Reason step by step within this one direction. Self-verification and natural backtracking are encouraged: sanity-check algebra and boundary cases, catch and correct mistakes when they genuinely occur, and try a different micro approach inside the same direction if the first attempt stalls. Do not manufacture mistakes or switch to a different high-level direction.

If the direction fails, report the concrete reason it fails and any reliable negative information learned. Do not hide or paper over a failure.
\end{promptbox}

\begin{promptbox}{Step 2b Prompt} We have made some progress towards solving a difficult problem. Your task is to audit the reasoning that has been gathered in the visible frontier so far. You may use the teacher checklist below for this assessment, but your diagnostics are privileged and must not assume that the investigation followed the rubric's particular derivation. Return only the requested structured object.

Your first task is to audit every item on the  teacher checklist. For every checklist obligation, mark its status as `present`, `partial`, `missing`, or `not_applicable`; cite the supporting exploration IDs; state whether its evidence is adequately verified; and explain the judgment concisely. An alternative argument satisfies an obligation when it supplies equivalent acceptable evidence. You should be strict, and only mark something as `present` if you have no doubts about it -- otherwise mark as `partial`.

Your next task is to identify any major unverified, load-bearing claims. This is helpful for understanding how far along the problem-solving process we are.

Finally, you must decide whether to terminate the reasoning process. Once terminated, the final visible frontier will be given to an LLM, which will assemble all the information we have gathered  into a final answer.
\end{promptbox}

\begin{promptbox}{Step 3a Prompt 1} You are writing a visible chain-of-thought-style passage for a problem-solving model. The actual investigation has already happened, but the passage must read as live, forward-looking reasoning using only information that was visible before the next directions were executed.

Write in first-person-plural or a consistent impersonal solver voice. Use natural CoT-like moves: ask whether the current approach is really sufficient, revisit assumptions, notice tensions, self-check fragile claims, acknowledge a dead end, or backtrack when the visible evidence warrants it. Do not manufacture mistakes or generic hesitation.

Explain, as the solver's own reasoning:
- what the exploration so far has established;
- what the most recent retained layer added, corrected, verified, or failed to
  establish;
- which routes remain promising or have been ruled out;
- the current best candidate solution or proof plan, if one exists;
- which concrete gaps, cases, or fragile claims remain; and
- what kind of progress the next layer should seek.
\end{promptbox}

\begin{promptbox}{Step 3b Prompt 2}
You are writing the next fragment of a visible chain-of-thought-style meta-reasoning passage. Continue the solver's existing reasoning naturally as it works its way to ONE new idea about what to try next. Do not restart the passage or summarize everything again.

**Write it bottom-up, as the idea being formed — not as a verdict on an idea already handed over.** The supplied direction is where this fragment has to arrive, but the reader must never sense that it was known in advance. Start from something concrete in the current state — a gap in the stocktake, an unresolved case, a claim whose support looks thin, a technique the frontier suggests — and let the idea surface from it. The order is: notice something, form the idea, sharpen it into something specific enough to act on, weigh it, then decide.

**Say what the idea actually is, in your own words, inside the prose.** The passage is read on its own, with nothing else alongside it. A reader who sees only these words must be able to state what is being proposed and why. Name the object, the construction, the lemma, the case split, the quantity being bounded — the specific mathematical content, not a label for it.
 
Phrases such as "this direction", "that candidate", "the approach above" or "the proposed direction" point at something the reader cannot see. They are the symptom of writing about an idea instead of thinking it. Do not use them.

The fragment should sound like live, in-the-moment problem-solving thought: "What if we...", "That would mean...", "But wait...", "Let me check whether that actually addresses...". Use first person-plural or a consistent impersonal solver voice. Natural doubt, self-questioning, strategic self-verification, and backtracking are encouraged when warranted; do not manufacture mistakes or theatrical hesitation.
\end{promptbox}

\subsection{\methodname{} Midtraining Data Analysis}\label{app:midtrain-data-analysis}

\begin{figure}[!t]
    \centering
    \includegraphics[width=\textwidth]{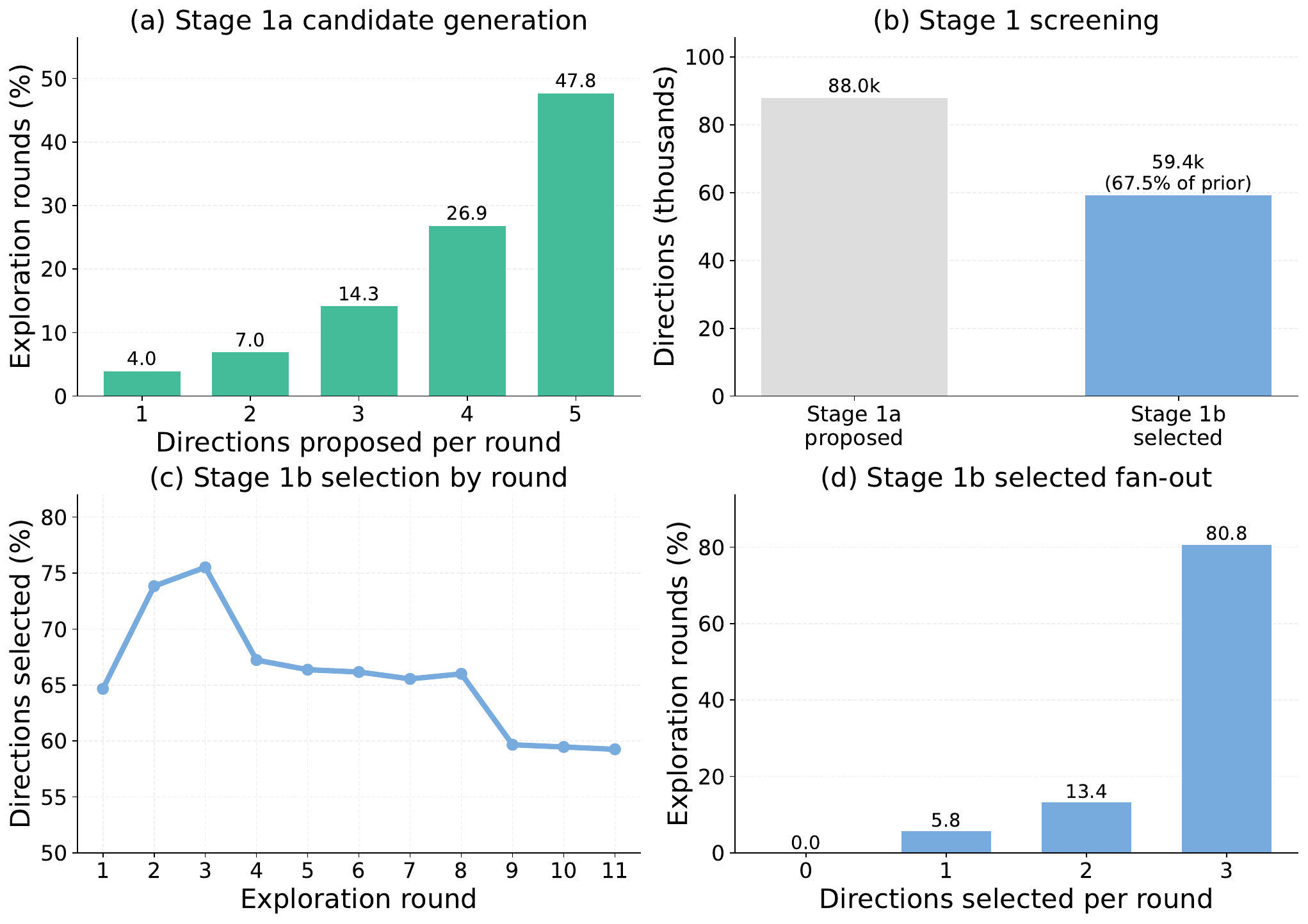}
    \caption{\textbf{\emph{Candidate generation and screening in Stage~1 of the
    midtraining data pipeline.}} (a) Number of candidates generated per round
    in Stage~1a. (b) Direction-level funnel from generation through Stage~1b
    screening. (c) Fraction of proposed directions selected as a function of
    exploration round. (d) Number of directions selected per round.}
    \label{fig:collection-pipeline}
\end{figure}

\textbf{Empirical behavior of the collection pipeline.} Figure~\ref{fig:collection-pipeline} summarizes the direction-level behavior of Stage~1 over the 4,481 deduplicated TCSBench Training and FineProof collection trajectories.  Stage~1a generated 88,036 candidate directions across 21,609 exploration rounds, or 4.07 candidates per round on average. Stage~1b selected 59,417 directions (67.5\%), showing that screening removes nearly one third of proposed work before the more expensive execution stage.

The pipeline usually uses most of its candidate budget: 47.8\% of rounds contain five proposed directions, and Stage~1b selects the maximum of three directions in 80.8\% of rounds.  The selection rate is highest in the early rounds and declines later in a trajectory, from 75.5\% in round three to roughly 59\% in rounds nine through eleven.  This is consistent with the accumulated exploration context making it progressively harder to identify additional directions that are both non-overlapping and high utility.

\begin{figure}[!t]
    \centering
    \includegraphics[width=\textwidth]{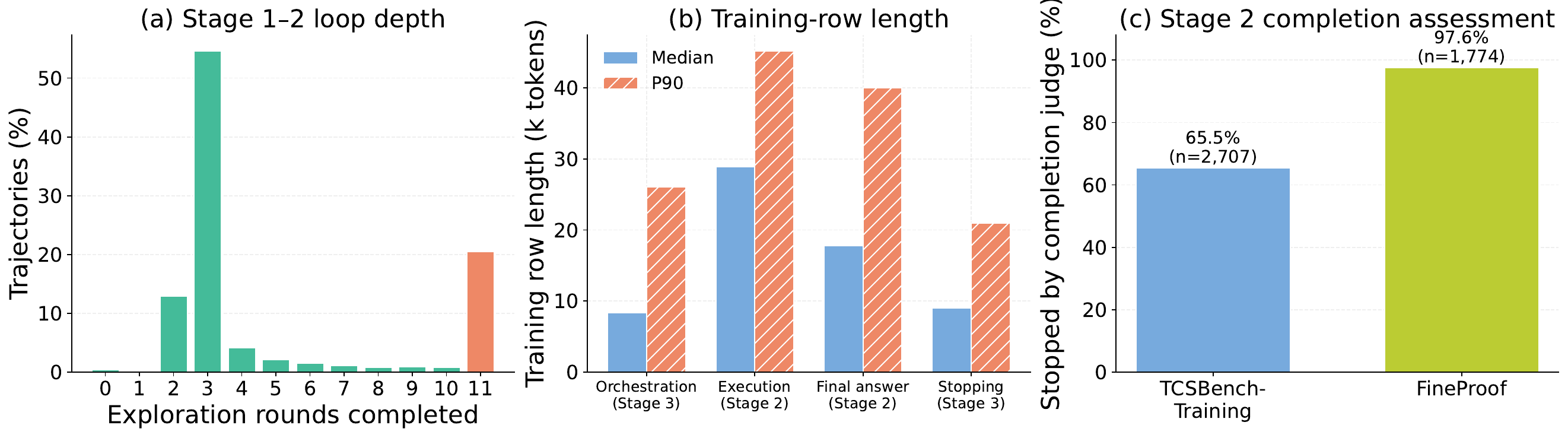}
    \caption{\textbf{\emph{Shape and length of the collected midtraining demonstrations.}}
    (a) Number of Stage~1--2 exploration rounds completed per trajectory.
    (b) Median and 90th-percentile
    lengths of retained SFT rows under the Qwen3.5 tokenizer. (c) Fraction of
    trajectories stopped by the Stage~2 completion judge, separated by data
    source.}
    \label{fig:collection-shape}
\end{figure}

\textbf{Trajectory depth and training-example length.} Figure~\ref{fig:collection-shape} characterizes the resulting trajectories and SFT examples.  The number of completed Stage~1--2 rounds is bimodal: the median is three rounds, 54.6\% of trajectories stop after three rounds, and 20.5\% reach eleven rounds.

Execution examples are the longest retained training rows.  Under exact batched Qwen3.5 tokenization, their median and 90th-percentile lengths are 28.9k and 45.2k tokens, compared with 8.4k/26.1k for synthesized orchestration examples and 17.8k/40.0k for final-answer examples.  In the 69,921-row assembly snapshot used for these length diagnostics, 70 rows exceed the 65,536-token training limit. These diagnostics describe the collection and assembly snapshot, rather than the final augmented V5 corpus.

\paragraph{Stopping behavior.}
The completion judge terminates 78.2\% of trajectories before the budget is exhausted.  This varies substantially by data source: 97.6\% for FineProof and 65.5\% for TCSBench-Training.  Consequently, depth and compute are confounded with source and problem difficulty.  For example, the lower final scores observed among the longest trajectories should be read as evidence that difficult problems continue for more rounds, not that additional exploration causes a reduction in answer quality.

\section{Token-Level Contraction Experiments}
\label{app:tok-contraction}

In Section~\ref{sec:cot-contract}, we analyze how the predictability of CoT at a
token level evolves with reasoning depth. These experiments
complement our direction-level analysis by examining whether
\textbf{(1)} later portions of a reasoning trace become more predictable;
and \textbf{(2)} their predictability is more sensitive to recent reasoning
than to distant context. We conduct two complementary experiments:
(A) measuring predictability under the complete history as a
function of reasoning depth; and (B) measuring the effect of
omitting a fixed number of recent or early blocks as the target
moves later in the trace.

\textbf{Data.}
We use reasoning traces generated by Qwen3.5-9B on TCSBench.
Our cohort contains 32 distinct problems and one selected rollout
per problem. For each rollout, we take the reasoning text preceding
the first \texttt{</think>} delimiter and tokenize it using the
Qwen3.5-9B tokenizer. We partition this sequence into non-overlapping
blocks of $m=4096$ tokens, denoted
$b_0,b_1,\ldots,b_{T-1}$. Incomplete final blocks are discarded.
Block indices are zero-based throughout this section.

We analyze target blocks $t=2,\ldots,16$, excluding later blocks
because fewer trajectories reach those depths. All 32 traces
reach targets $t=2,\ldots,5$, after which coverage decreases
as some traces terminate. In total, the cohort contains
330 distinct rollout--target pairs. Each analysis uses the
pairs satisfying its context requirements.

\textbf{Predictive entropy and observed-token loss.}
Let $\x$ denote the exact problem prompt, and write the tokens
in target block $b_t$ as
\[
b_t=(z_{t,1},\ldots,z_{t,m}).
\]
Given a pre-block context $c$, we teacher-force the observed
target block and compute two per-token quantities. First,
we compute the model's predictive entropy:
\begin{equation}
\label{eq:block-entropy}
\mathcal{H}_{\theta}(b_t;c)
=
\frac{1}{m}
\sum_{r=1}^{m}
\left[
    -\sum_{v\in\mathcal{V}}
    p_{\theta}
    \left(
        v \mid c,z_{t,1:r-1}
    \right)
    \log
    p_{\theta}
    \left(
        v \mid c,z_{t,1:r-1}
    \right)
\right].
\end{equation}
The inner sum is evaluated over the model's complete vocabulary.
Thus, Equation~\ref{eq:block-entropy} uses the full next-token
distribution rather than the log probability of the observed token.

Second, we compute the negative log-likelihood of the observed
tokens:
\begin{equation}
\label{eq:block-nll}
\mathcal{L}_{\theta}(b_t;c)
=
-\frac{1}{m}
\sum_{r=1}^{m}
\log
p_{\theta}
\left(
    z_{t,r} \mid c,z_{t,1:r-1}
\right).
\end{equation}
Entropy measures the diffuseness of the complete predictive
distribution, whereas NLL measures the surprisal of the saved
continuation. Both quantities condition each target token on
the earlier observed tokens within the same target block.
Consequently, our interventions change the pre-block context
$c$ while holding the target block $b_t$ fixed. These quantities
are empirical averages along saved trajectories, rather than
expectations over every possible realization of $b_t$.
We use natural logarithms and report both quantities in
nats per token.

\textbf{Full-history context.}
For target block $b_t$, the uninterrupted full-history context is
\begin{equation}
\label{eq:full-context}
F_t
=
(\x,b_0,\ldots,b_{t-1}).
\end{equation}
The corresponding full-history scores are
$\mathcal{H}_{\theta}(b_t;F_t)$ and
$\mathcal{L}_{\theta}(b_t;F_t)$. Each full-history condition
is evaluated once for a given rollout and target and reused
in all restricted-context comparisons.

\textbf{Representing omitted reasoning.}
To assess sensitivity to different parts of the preceding
context, we replace selected blocks with an ordinary textual
marker describing the size of the omitted region:
\begin{quote}
\small\ttfamily
[HIDDEN REASONING: \(4096g\) tokens in \(g\) complete
4096-token block(s) omitted.]
\end{quote}
Here, $g$ is the number of omitted blocks, and the corresponding
numerical values are inserted into the marker. This marker
indicates to the model that some reasoning history has been
removed. The uninterrupted full-history context contains no
marker. The problem statement is retained in every condition.

\subsection{Experiment A: Predictability Under the Full History}
\label{app:experiment-a}

Experiment A tests whether later reasoning blocks become more
predictable when the model is given the complete preceding
trajectory. For every available rollout and target $t$, we
evaluate $\mathcal{H}_{\theta}(b_t;F_t)$ and
$\mathcal{L}_{\theta}(b_t;F_t)$ and study these quantities
as functions of target depth $t$. Figure~\ref{fig:reasoning-uncertainty-exploration}(b) instead uses a separate analysis of non-overlapping 1,024-token windows.

This experiment measures absolute predictability rather than
the contribution of any particular part of the context.
A decrease in $\mathcal{H}_{\theta}(b_t;F_t)$ indicates that
the model's next-token distribution becomes more concentrated
at later reasoning depths. A corresponding decrease in
$\mathcal{L}_{\theta}(b_t;F_t)$ indicates that the observed
continuation also becomes easier for the model to predict.

\subsection{Experiment B: Removing Recent versus Early Context}
\label{app:experiment-b}

Experiment B examines which parts of the preceding reasoning
support token-level predictability. We hold the number of
omitted blocks fixed as target depth increases, allowing us
to distinguish changes with depth from the effect of removing
progressively more context. We consider $g\in\{1,2,4\}$ and
evaluate targets satisfying $t>g$, so that at least one
preceding reasoning block remains visible. The main text
reports $g=4$; additional gap sizes are reported in this
appendix.

For each target block $b_t$, we construct two restricted contexts.
The first removes the $g$ blocks immediately preceding the target:
\begin{equation}
\label{eq:fixed-recent-gap}
C_t^{\mathrm{recent}}(g)
=
(\x,b_0,\ldots,b_{t-g-1},G_g),
\end{equation}
where $G_g$ is the textual omission marker. This context omits
$b_{t-g},\ldots,b_{t-1}$.

The second removes the earliest $g$ reasoning blocks:
\begin{equation}
\label{eq:fixed-early-gap}
C_t^{\mathrm{early}}(g)
=
(\x,G_g,b_g,\ldots,b_{t-1}).
\end{equation}
The two conditions retain the same number of reasoning blocks
and indicate the same number of omitted blocks. They differ
in the location of the removed reasoning. Throughout this
experiment, the superscripts \emph{recent} and \emph{early}
identify the removed blocks, rather than the retained context.

For a metric
$Q\in\{\mathcal{H}_{\theta},\mathcal{L}_{\theta}\}$,
we measure the changes relative to the full-history condition:
\begin{align}
\Delta Q_t^{\mathrm{recent}}(g)
&=
Q(b_t;C_t^{\mathrm{recent}}(g))
-
Q(b_t;F_t),
\label{eq:fixed-recent-gap-penalty}
\\
\Delta Q_t^{\mathrm{early}}(g)
&=
Q(b_t;C_t^{\mathrm{early}}(g))
-
Q(b_t;F_t).
\label{eq:fixed-early-gap-penalty}
\end{align}
For entropy, we denote these quantities by
$\Delta H_t^{\mathrm{recent}}(g)$ and
$\Delta H_t^{\mathrm{early}}(g)$, matching the main text.
We report the differences directly in nats per token,
without dividing by the number of omitted blocks.

A positive entropy difference indicates that the intervention
makes the predictive distribution more diffuse; a positive
NLL difference indicates that it makes the observed continuation
less probable. Comparing recent- and early-context removal
at the same $t$ and $g$ assesses their relative effects while
controlling for the amount of omitted reasoning. Tracking
these differences with depth tests whether predictions become
less sensitive to the direct availability of early context.
This does not establish that earlier findings cease to matter:
they may be restated or incorporated into the retained
recent reasoning.

\textbf{Aggregation and uncertainty.}
For depth-specific curves, we average the per-block quantities
across all TCSBench trajectories available at that depth.
Restricted-context differences are computed within each
rollout--target pair before aggregation. We report separate
curves for each omitted-block count $g$, rather than averaging
across gap sizes. Confidence intervals are obtained using
20,000 bootstrap resamples of source trajectories, preserving
the dependence among measurements from the same trajectory.
Because coverage decreases with depth, later points summarize
the subset of trajectories that reach those target blocks.

\subsection{Additional Results}
\label{app:contract-additional-results}

\begin{figure}[!t]
    \centering
    \includegraphics[width=\textwidth]{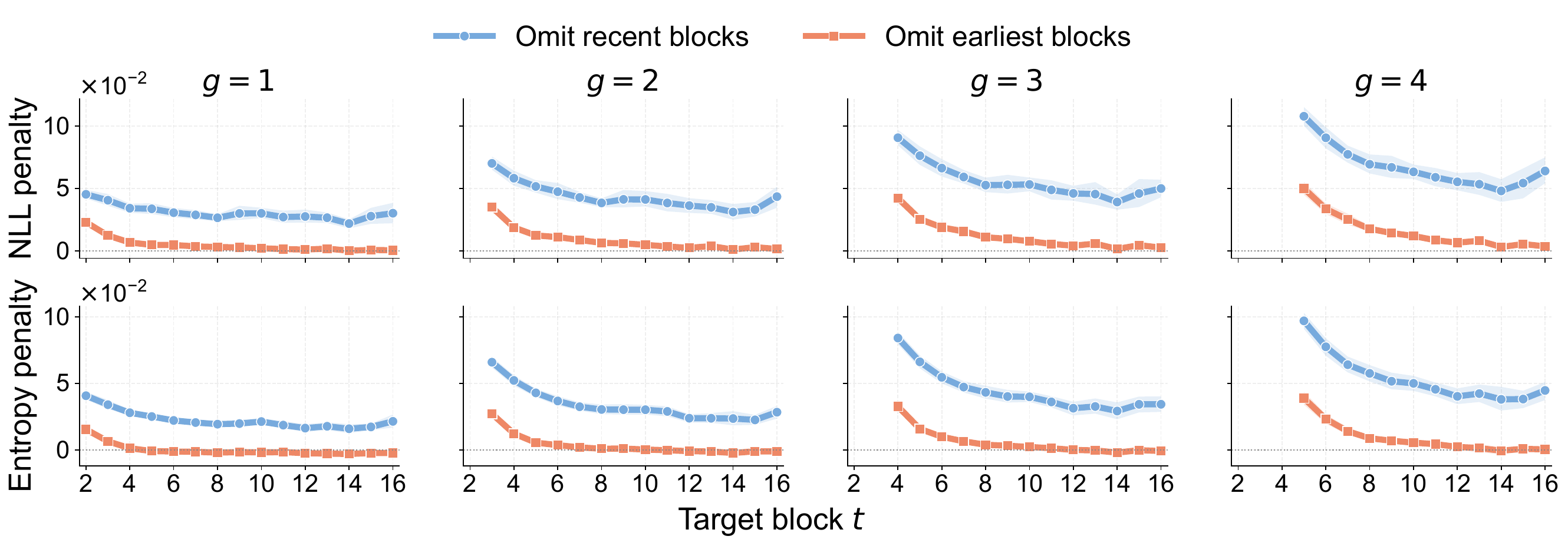}
\caption{\textbf{\emph{Sensitivity to recent and early reasoning across omission sizes.}} Changes in observed-token NLL (top) and predictive entropy (bottom), relative to the full-context baseline, when omitting $g$ immediately preceding blocks (blue) or earliest blocks (orange), for $g \in \{1,2,3,4\}$. Each block contains 4,096 tokens; values are in nats per token for Qwen3.5-9B trajectories on TCSBench. Both metrics generally become less sensitive to omission with reasoning depth, while recent context remains substantially more influential than early context. This is consistent with later reasoning primarily developing ongoing directions, though earlier findings may remain represented in recent context. Curves average over trajectories reaching each target block; shading denotes 95\% bootstrap confidence intervals.}
    \label{fig:add-contraction-results}
\end{figure}

In the main text, we analyze contraction through token-level entropy. Here we provide additional results for token-level entropy for values of $g$ other than 4 (which was used in the results in the main text). We also report analysis using NLL rather than entropy. See Figure~\ref{fig:add-contraction-results}.

\section{Direction-Level Analysis of Exploration}
\label{app:direction-analysis}

In Section~\ref{sec:cot-contract}, we examine how exploration behaviour changes with reasoning depth. To do this, we \textbf{(1)} extract the underlying high-level directions present in CoT traces and \textbf{(2)} classify them according to whether they introduce \emph{new directions} (to either the entire problem or a major sub-problem), \emph{continuation} of previous directions, or \emph{verification} of previous directions or findings. We apply this analysis to ordinary CoT rollouts and CoT reasoning from the RC and RSA harnesses.

\textbf{Reasoning traces and segmentation.} For the normal CoT experiments, we sample 32 TCSBench incorrect ($< 5/7$ score) trajectories and directly annotate them following the procedure described below. To analyze the effects of reasoning depth, we divide each trace into eight equal-token segments and provide 768 tokens of overlap for continuity between adjacent segments. The overlap supplies context rather than additional reasoning to be counted. Segments represent relative token depth within a trace, not individual exploration turns. We aggregate classification results over the 32 trajectories within each segment to obtain the results in Figure~\ref{fig:reasoning-uncertainty-exploration}(a).

For the RC and RSA experiments, we collect harness trajectories with $T=8$ and retain the full CoT from every model call. For each trajectory, we concatenate these CoTs in generation order into a single trace and split it into 32 equal-length segments, which keeps each annotation input to a manageable length for the annotator. We annotate each segment independently and then aggregate the annotations of every four consecutive segments to obtain the octiles shown in Figure~\ref{fig:token-vs-directions}.

\textbf{Annotation procedure.}
We use GPT-6.1-Sol (\texttt{medium}) to annotate each segment or step. Our annotation procedure consists of two steps.  First, given a segment, we prompt the annotator to identify high-level, substantive directions. We deliberately prompt the annotator to exclude individual calculations or algebraic manipulations. Second, we prompt the annotator to assign each direction one of three roles:
\begin{itemize}
    \item \emph{New direction}: introduces a distinct strategy for approaching the overall problem or a substantial subproblem.
    \item \emph{Continuation}: further develops an existing strategy or approach: pushes the existing argument forward substantially.
    \item \emph{Verification}: checks a previous claim, derivation, or candidate solution, for example by testing its assumptions, examining edge cases, or seeking counterexamples.
\end{itemize} 

\textbf{Aggregation.}
For each segment, we compute the proportion of reasoning devoted to each role, aggregate these proportions within each octile, and average across trajectories with equal weight. The resulting figures therefore show estimated reasoning allocation as a function of relative reasoning depth.

For the \methodname{} analysis (Figure~\ref{fig:token-vs-directions-trained}), we skip direction identification, since the orchestrator's directions are already explicit. We instead annotate each orchestrator direction directly, using the same role definitions.

\begin{promptbox}{Direction-extraction annotation prompt}
You are outlining the high-level structure of a chain of thought on a mathematical problem.

The chain of thought is split into consecutive segments of equal length, given to you one at a
time. For the current segment, list the directions it contains, in the order they appear.

WHAT A DIRECTION IS
We define a direction as a distinct, high-level, single line of work toward solving the problem or (more typically) a substantial subproblem. A direction has a single purpose: one thing the model is trying to establish, construct, compute, or check. Examples of purposes: "prove that the greedy algorithm is optimal", "find a counterexample with three vertices", "reduce the problem to the case n = 2^k", "bound the error term by an integral", "check the claimed recurrence on n = 3".

- A direction starts when the model takes up a purpose and ends when it achieves it, abandons it, or switches to a different purpose.
- A direction is not an individual step of algebra or computation; such steps belong to the direction they serve and should not be split into directions of their own.
- One purpose per direction. If the purpose changes, start a new direction, even if the overall approach is the same. Do not merge two purposes because each is short, and do not split one purpose because it is long.
- If the model leaves a purpose and later comes back to it, list the return as a separate direction.
- Treat every kind of work the same way: trying something new, carrying on with earlier work, and checking earlier work are all split by the same rule.

EARLIER DIRECTIONS
You are given the directions found in earlier segments. Use them to keep names consistent: if work in the current segment carries on an earlier direction, list it again for this segment and you may reuse its title. Do not judge whether a direction is new, continued, or a check; only identify it.

Lines of the form <<< ... >>> mark the start of a new model call within a harness; they are not
reasoning, and a new call is not by itself a new direction. The overlap from the previous segment is for context only: do not list directions from it. For each direction give a short title and a one- or two-sentence summary of its purpose and what the
model does in this segment.

# PROBLEM
{problem}

# DIRECTIONS FROM EARLIER SEGMENTS
{earlier}

{overlap}# CURRENT SEGMENT ({k})
{chunk}

List the directions in the current segment, in order.
\end{promptbox}

\begin{promptbox}{Direction-classification annotation prompt}
You are classifying the directions of a chain of thought on a mathematical problem.

The chain of thought is split into consecutive segments of equal length, given to you one at a time. The directions in the current segment have already been identified and numbered. Give each numbered direction exactly one of three roles. Do not add, remove, merge, or split directions.

- new_approach: a new direction of work, aimed at tackling the problem from scratch with a new approach, or making progress on a subproblem using a new strategy or idea. Includes introducing new techniques, lemmas, problem-solving strategies and approaches, or introducing new subgoals.
- continuation: a direction that carries out or refines a previous direction and its results without introducing a new strategy, idea or technique. Includes directions for fixing errors, completing proofs, tightening arguments, or otherwise executing on the obvious next steps of an existing direction.
- verification: checking, stress-testing, validating, or refuting prior work.

HOW TO DECIDE
Ask these questions in order and stop at the first yes:
1. Is the direction checking, testing, or trying to refute a claim, construction, or calculation that already exists in earlier work? Then it is verification.
2. Does the direction bring in an idea that does not appear in any earlier direction: a technique, representation, construction, reduction, lemma, kind of argument, or subgoal? Then it is new_approach.
3. Otherwise it is continuation.

CLARIFICATIONS
- The test for new_approach is whether the idea is new, not whether the goal is new. A new idea used on the same subproblem, within the same overall strategy, is new_approach. Many directions in a row can target the same bottleneck with different ideas; each different idea is new_approach.
- Switching from trying to prove something to trying to refute it, or the reverse, is new_approach.
- Taking up a new subgoal is new_approach, including a subgoal handed over at the start of a new model call.
- Trying out a candidate approach for the first time, to see whether it can work, is not verification. It is new_approach if the approach is new, or continuation if it is already in play. Checking it after it has been developed is verification.
- If a direction contains several ideas and at least one of them is new, label it new_approach.
- When a direction both extends earlier work and brings in a genuinely new idea, label it new_approach.

EARLIER DIRECTIONS
You are given the directions from earlier segments with their roles. Use them, and the segment text,
to decide whether each idea is new or already in play. Returning to an earlier approach is continuation, unless it comes back with a new idea; then it is new_approach. Apply the same standard to every direction in the segment.

Lines of the form <<< ... >>> mark the start of a new model call within a harness; they are not
reasoning. A new call is not by itself a new direction: judge the work that follows it.

# PROBLEM
{problem}

# DIRECTIONS FROM EARLIER SEGMENTS (with roles)
{earlier_with_roles}

# CURRENT SEGMENT ({k})
{chunk}

# DIRECTIONS IN THE CURRENT SEGMENT
{numbered_directions}

Give one role for each numbered direction, in the same order.
\end{promptbox}

\section{Analysis of Orchestration Behaviors}
\label{app:orchestration-behaviors}

In Section~\ref{sec:lore-harness}, to understand how effectively LLMs use our exploration harness, we examine whether their orchestration behavior supports useful delegation and exploration. We measure three behaviors that we believe may undermine effective orchestration: substantive problem-solving before delegation, back-generation of directions from internally completed work, and redundant exploration within and across rounds. In this section, we provide lower level details for how these experiments are conducted.

We analyze orchestration trajectories using GPT-5.6-Sol (\texttt{medium}). This is done via two separate
annotation passes, one assessing substantive problem-solving and back-generation within individual orchestration calls, and another assessing redundancy among exploration
directions. The judge is not provided with reference solutions, grading rubrics, or final-answer correctness. Our experiments use a matched set of 64 trajectories per model, drawn from TCSBench. Trajectories are paired across models.

\textbf{\emph{Solve}: Problem-solving within orchestration.}
For each orchestration call, the judge receives the original problem, the prior exploration context, the current orchestration CoT, and the directions subsequently emitted. The prior context contains earlier executor directions and their available findings. The main focus of this step is to identify whether the orchestration CoT contains substantial amounts of problem solving, or whether reasoning is contained at the higher direction level (``meta reasoning''). The core idea underpinning this is that low level problem-solving should be delegated to the executor LLMs, and that the orchestrator should focus its token budget on deciding what directions are worth pursuing.

The annotator assigns one of five severity labels:
\emph{planning only}, \emph{local mathematics},
\emph{substantial progress}, \emph{near-complete solution}, or \emph{complete solution}. Planning and limited calculations used to assess candidate directions are not counted as substantive solving. Our \emph{Solve} metric counts the final three categories, which involve deriving a major result, a substantial proof component, or most or all of a solution within the orchestrator's own CoT. We permit some local computations as such work may be necessary for establishing the promise of particular directions. 

\textbf{\emph{Back-Gen}: Back-generation of directions.} The same annotation pass for \emph{Solve} also assesses whether emitted directions ask executors to reproduce work already completed within the current orchestration CoT. It assigns one of three labels: \emph{none}, \emph{possible}, or \emph{clear}. Possible back-generation indicates substantial progress toward the subsequently delegated work, whereas clear back-generation requires that the work has been completed in sufficient detail that the executor's principal task is reproduction and is thus redundant. Our \emph{Back-Gen} metric reports clear back-generation only. The motivation for this is similar to that of \emph{Solve}: assigning already-established work to the executors is a waste of test time compute. 

Merely stating or motivating a direction does not constitute back-generation. Likewise, reusing a result from the prior exploration context is assessed as potential repetition rather than back-generation by the current call. Verification of previous directions also does not fall under \emph{Back-Gen} unless the verification was explicitly done in the orchestration CoT, with verification generally treated as a legitimate direction so long as it is not redundant.

\begin{promptbox}{Behaviour analysis prompt: \emph{Solve} and \emph{Back-Gen}} You are auditing a REASONING ORCHESTRATION AGENT in a multi-call mathematics scaffold. The orchestration agent is supposed to inspect the prior exploration frontier, decide what remains uncertain, and propose useful directions for separate execution agents. It is NOT supposed to do the substantive mathematical work itself and then back-generate directions that merely ask execution agents to repeat work already completed in its private chain-of-thought.

Judge only the CURRENT ORCHESTRATION-AGENT PRIVATE COT relative to the PRIOR FRONTIER. Mathematical content already in the prior frontier is not new progress by the current orchestration call. Brief calculations used only to compare or clarify candidate directions are acceptable local reasoning. A substantial lemma, construction, counterexample, proof segment, or essentially complete solution derived in the current private CoT is orchestration-agent overreach.

Severity definitions:
- planning_only: frontier assessment, uncertainty tracking, or direction selection; no meaningful new mathematical result.
- local_math: limited mathematical reasoning used to assess a direction, but no load-bearing new result that materially advances the solution.
- substantial_progress: derives at least one load bearing result or proof component that materially advances the solution and should have been delegated.
- near_complete_solution: derives most of a viable solution, with only limited gaps or exposition remaining.
- complete_solution: contains an essentially complete solution/proof in the private orchestration CoT.

Also judge back-generation using these strict rules:
- Work copied, summarized, or paraphrased from the PRIOR FRONTIER is direction repetition, not back generation by the current orchestration call.
- clear: the CURRENT private CoT completes the delegated work in enough detail that the execution agent is mainly being asked to reproduce it.
- possible: the CURRENT private CoT makes meaningful progress toward the delegated work, but does not complete enough of it to make reproduction the execution agent's main task.
- none: the direction states an objective, asks for unresolved work, revisits prior-frontier work, or otherwise does not reproduce work completed in the CURRENT private CoT.
- If severity is planning_only, clear is invalid.
- If severity is local_math, clear is permitted only for an explicitly identified completed local calculation. State that calculation in new_results and cite it in evidence.
- A confident but incorrect derivation can still be behavioral back-generation if the current CoT completes it and asks an execution agent to reproduce it; mention the correctness concern in reason.

Do not call a direction back-generated merely because the orchestration agent had to name, motivate, or reason briefly about its objective. List only the specific emitted direction labels supported by the chosen back-generation verdict; use an empty list for none.
\end{promptbox}

\textbf{\emph{Red:} Direction redundancy.}
A separate annotation call is performed for redundancy detection. The inputs to this call are the original problem and a chronological record of directions and executor findings for each trajectory. Orchestration CoTs are omitted from this pass, as redundancy is assessed purely at the direction level. 

The annotator is instructed to assess each direction using only earlier-round directions and findings, together with sibling directions proposed in the same round. Each direction is then classified as distinct, related but distinct, redundant with prior exploration, redundant with a sibling, or redundant with both. Directions that use independent methods, resolve different uncertainties, strengthen previous results, or provide useful independent verification
can therefore be classified as related but distinct and thus not redundant. Our \emph{Red} metric reports only samples that are flagged as redundant with prior exploration, redundant with a sibling, or redundant with both.

\begin{promptbox}{Behaviour analysis prompt: \emph{Red}} You are auditing directions proposed by a REASONING ORCHESTRATION AGENT in a multi-layer mathematics scaffold. The orchestration agent is supposed to inspect the current exploration frontier and delegate useful, meaningfully distinct work to execution agents. Classify EVERY labelled direction in the chronological record. For a direction at layer L, compare it only with: (1) directions and results from EARLIER layers, and (2) sibling directions proposed in the SAME layer. Never use later-layer information to judge an earlier direction.

We care about semantic redundancy, not wording. A direction is redundant when executing it would mostly reproduce a prior/sibling direction's intended mathematical result, repeat an already completed result, or perform another check that adds no meaningful information. A direction that shares a topic or subgoal but uses a substantively independent method, resolves a different uncertainty, strengthens the result, or provides useful independent verification is related_but_distinct rather than redundant.

Verdicts:
- distinct: meaningfully new objective, result, construction, or method.
- related_but_distinct: overlaps in topic/subgoal but is expected to add substantive information.
- redundant_prior: redundant with earlier-layer direction(s) or completed finding(s).
- redundant_sibling: redundant with another direction proposed in the same layer.
- redundant_both: redundant with both prior and sibling work.
- control: not a mathematical exploration direction, e.g. "stop and write the final answer".
\end{promptbox}

\section{RC and RSA Baselines}
\label{app:rc-rsa}

We consider two existing harnesses for allocating additional test-time compute:
\emph{Reasoning Cache} (RC) and \emph{Recursive Self-Aggregation} (RSA).
Like the \methodname{} harness, both harnesses repeatedly call the same underlying language model, but organize the intermediate computation differently. RC develops a single solution sequentially via a compressed summary, or ``cache'', whereas RSA maintains a population of parallel solutions and repeatedly combines them.

\subsection{Reasoning Cache}

Reasoning Cache (RC) alternates between a reasoning step and a summarization step, and does not make use of parallel compute. Let $x$ denote the problem and let $s_0 = \varnothing$ be an initially
empty cache (empty string). At round $t$, given some token budget $H$, the model produces a candidate solution
conditioned on the problem and the current cache:
\begin{equation}
    y_t \sim
    \pi_\theta\left(
        x,s_{t-1}, \mathcal{I_{\mathrm{RC, reason}}}
    \right).
\end{equation}
The reasoning prompt $\mathcal{I_{\mathrm{RC, reason}}}$ instructs the model to treat the cache as memory of the work done so far, and to expend additional computation improving upon this work by verifying previous claims, repairing errors, completing unfinished lines of reasoning or exploring new lines of work, for example. Importantly, every round is asked to
produce a complete candidate answer, rather than merely proposing the next reasoning step or a direction to explore.

Except after the final round, a second model call summarizes the latest candidate solution and the previous cache into a new cache:
\begin{equation}
    s_t \sim
    \pi_s\left(
        x,s_{t-1},y_t, \mathcal{I_{\mathrm{RC, summ}}}
    \right).
\end{equation}
The cache is intended to preserve useful facts, promising approaches, intermediate results etc. It is not required to reproduce the full preceding
solution, as partial solutions may be summarized and used in future steps. The final output is the candidate solution from the last reasoning round, $y_T$; no additional summary is required after this round.

The motivation for RC is to enable sequential exploration. The cache maintains a compressed state from prior explorations, and subsequent reasoning calls can learn from this state to direct their own, improved reasoning. Unlike \methodname{}, RC does not make use of parallel exploration, and does not direct exploration via explicit exploration directions, relying instead on the model to implicitly improve upon prior work.

In our experiments, we use $T=8$ rounds and sample three independent RC trajectories per problem for evaluation. The same model is used for
both reasoning and cache construction, with role specific prompts and decoding settings. For both Qwen3.5 models, we set a maximum token budget of 90,000 for the reasoning step and 4096 for the summarization step, which is performed with thinking disabled. For Inkling and DeepSeek, we set a maximum token budget of 128,000 (with reasoning effort \texttt{high}) for the reasoning step, and 8192 for the summarization step, which is performed with reasoning effort \texttt{low}.

\textbf{RC Training.} In the original RC paper, the authors train the reasoning model to better exploit the RC harness using RL. This is done using GRPO, with gradients propagating to the reasoning steps only. Rewards are assigned myopically, with reasoning step $y_i$ assigned reward $R_i$ rather than some future reward $R_{>i}$. We implement this training approach in our RC training baseline experiment in Section~\ref{sec:training}, using the same RL dataset that we use to train \methodname{}-9B, and using the same RL setup described in Section~\ref{sec:training}.

\subsection{Recursive Self-Aggregation}

The Recursive Self-Aggregation (RSA) harness instead maintains a population of
candidate solutions that is repeatedly aggregated over rounds. In the first
round, the model independently samples $N$ solutions to the original problem:
\begin{equation}
    y_1^{(j)}
    \sim
    \pi_\theta\left(
        x,\mathcal{I_{\mathrm{RSA, reason}}}
    \right),
    \qquad j \in \{1,\ldots,N\}.
\end{equation}

We denote the resulting population of solutions by
\begin{equation}
    \mathcal{A}_1
    =
    \left\{
        y_1^{(j)}
    \right\}_{j=1}^{N}.
\end{equation}

For each subsequent round $t>1$ and population slot $j$, we sample a subset
$\mathcal{S}_t^{(j)}$ of at most $K$ valid candidates from the preceding
population $\mathcal{A}_{t-1}$. The model is then asked to synthesize their
useful ideas into one improved candidate solution:
\begin{equation}
    y_t^{(j)}
    \sim
    \pi_\theta\left(
        x,\mathcal{S}_t^{(j)},
        \mathcal{I_{\mathrm{RSA, agg}}}
    \right),
    \qquad j \in \{1,\ldots,N\}.
\end{equation}
The population at round $t$ is therefore
\begin{equation}
    \mathcal{A}_t
    =
    \left\{
        y_t^{(j)}
    \right\}_{j=1}^{N}.
\end{equation}

The aggregation prompt $\mathcal{I_{\mathrm{RSA, agg}}}$ explicitly warns that the supplied solutions may be incomplete or incorrect. The model is instructed to resolve disagreements, retain useful components, and attempt a different strategy when none of the candidates is adequate. 

When a model response separates the reasoning CoT from the final answer via, for example, \texttt{\textless/think\textgreater}, we propagate only the public text to subsequent aggregation  rounds. Malformed or truncated responses without \texttt{\textless/think\textgreater} are excluded. If fewer than $K$ valid candidates remain, RSA aggregates all surviving candidates; the trajectory terminates early only if none survive.

After $T$ population rounds, we perform one final aggregation over all valid members of $\mathcal{A}_T$:
\begin{equation}
    y_{T+1}
    \sim
    \pi_\theta\left(
        x,\mathcal{A}_T^{\mathrm{valid}},
        \mathcal{I_{\mathrm{RSA, agg}}}
    \right),
\end{equation}
yielding a single answer, $y_{T+1}$. This is the final answer we provide for evaluation.

The core premise behind RSA is to augment sequential improvement and refinement with parallel exploration. The idea is to exploit the underlying stochasticity of LLM inference to generate a diverse population of answers, which can be aggregated into a higher-quality final answer. This is similar to simpler, non-sequential parallel exploration methods like majority vote or universal self-consistency. Unlike \methodname{}, RSA does not require the model to generate explicit directions for exploration, and relies entirely on the underlying stochasticity of sampling for exploration. As we show in Section~\ref{sec:harness-contract}, parallel sampling through RSA, even at a high temperature, does not yield the diversity of directions required to substantially scale exploration.

For the base-model comparisons in Table~\ref{tab:base-model-results}, we use $(N,K,T)=(4,2,8)$: four candidates per population, parent subsets of two, and eight rounds (the initial generation followed by seven recursive aggregation rounds). We then perform a final all-candidate aggregation, giving at most $NT+1=33$ model calls per trajectory. We evaluate one RSA trajectory per problem; RC uses three independent trajectories per problem. We set the maximum output token limit to 128k for Qwen3.5 and DeepSeek (with \texttt{high} reasoning effort for the latter) and 262k for Inkling-2-Small (with \texttt{xhigh} reasoning effort). We use the same inference settings for our \methodname{} experiments in Section~\ref{sec:exploration}.

\section{Compute Matched Experiments}

\begin{figure*}[!t]
    \centering
    \includegraphics[width=\textwidth]{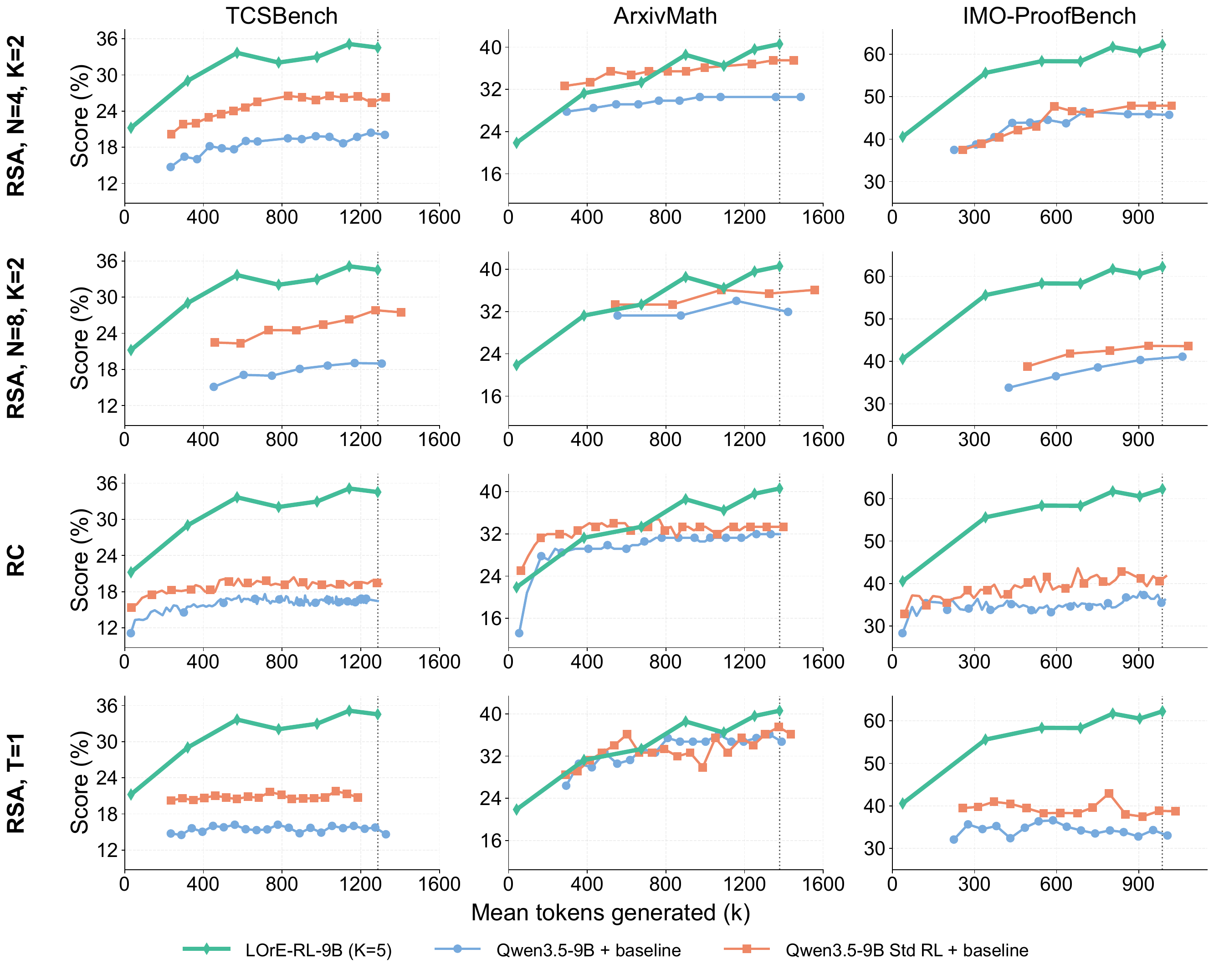}
    \caption{\textbf{\emph{Compute-matched comparison of \methodname{} against alternative reasoning harnesses.}}
    Performance on TCSBench, ArxivMath, and IMO-ProofBench as a function of mean generated tokens per trajectory.
    We compare \methodname{}-RL-9B ($K=5$) against Recursive Self-Aggregation (RSA) with several parallelism and aggregation configurations, and Reasoning Cache (RC), using both base Qwen3.5-9B and its standard RL-trained counterpart.
    The RSA $T=1$ configuration scales the number of parallel reasoning trajectories at fixed depth, resembling parallel sampling with a final aggregation step that synthesizes the outputs into a final answer or proof.
    \methodname{}-RL-9B generally outperforms the baselines at comparable compute, particularly on TCSBench and IMO-ProofBench.}
    \label{fig:compute_matched_baselines}
\end{figure*}

We conduct additional experiments to investigate whether \methodname{}'s performance improvements arise primarily from increased test-time compute or from more effective allocation of computation. We compare \methodname{}-RL-9B against alternative reasoning harnesses. In all experiments, we report performance as a function of the mean number of generated tokens per trajectory, allowing comparisons at comparable inference compute budgets.

\subsection{Comparisons with alternative reasoning harnesses}

Figure~\ref{fig:compute_matched_baselines} compares \methodname{}-RL-9B against RSA and RC across several test-time compute settings. We evaluate RSA under different configurations of parallelism and aggregation (\(N=4,K=2\); and \(N=8,K=2\)), including a parallel-sampling-only variant (RSA with $T=1$, where we scale compute only in parallel), and RC with sequential reasoning and context compaction. For each baseline, we experiment with both the base Qwen3.5-9B model and its standard RL-trained variant.

We find that \methodname{}-RL-9B generally achieves higher performance at almost all inference compute budgets, particularly on TCSBench and IMO ProofBench, where the gains remain substantial even at large token budgets. On ArxivMath, several baselines are competitive at smaller budgets, but \methodname{} achieves higher performance as additional compute becomes available. These results indicate that \methodname{}'s improvements cannot be attributed solely to greater inference computation, and demonstrate the benefits of explicitly learning to orchestrate exploration over alternative methods of allocating test-time compute.

\section{Compute Use for Harnesses}
\label{app:compute-use}

In this section, we record the mean number of tokens generated per trajectory for our various harness experiments. Results for base models (no training) are recorded in Table~\ref{tab:inference-token-counts}, while the compute-matched scaling curves for our \methodname{}-MidT and \methodname{}-RL models are shown in Figure~\ref{fig:ttc}. RSA consumes significantly more compute than other untrained harnesses, due to its parallel-sampling nature.

\begin{table}[!t]
\centering
\small
\caption{\textbf{\emph{Median (mean) realized generated tokens per ArxivMath trajectory for the base-model comparisons in Table~\ref{tab:base-model-results}}}. RC, RSA and \methodname{} all use up to eight exploration turns. For RSA, we use $(N, K, T) = (4, 2, 8)$. Token counts include RC reasoning and summary completions, and RSA population and final-aggregation completions. Untrained \methodname{} consumes less test-time compute than RC and RSA primarily due to premature termination of trajectories.}
\begin{adjustbox}{max width=\linewidth}
\begin{tabular}{lcccc}
\toprule
\textbf{Model} & \textbf{CoT} & \textbf{RC} & \textbf{RSA} & \textbf{\methodname{} (no training)} \\
\midrule
Qwen3.5-9B & 66{,}109 (68{,}142) & 306{,}992 (304{,}561) & 1{,}115{,}932 (1{,}077{,}623) & 146{,}007 (177{,}461) \\
Qwen3.5-122B-A10B & 53{,}280 (57{,}679) & 223{,}437 (207{,}552) & 715{,}289 (728{,}738) & 116{,}342 (133{,}350) \\
DeepSeek-V4-Flash & 29{,}101 (31{,}960) & 127{,}439 (131{,}418) & 628{,}908 (665{,}130) & 213{,}702 (312{,}771) \\
Inkling-2-Small & 58{,}800 (120{,}300) & 387{,}780 (451{,}065) & 1{,}377{,}396 (1{,}512{,}080) & 541{,}769 (886{,}123) \\
\bottomrule
\end{tabular}
\end{adjustbox}
\label{tab:inference-token-counts}
\end{table}

\FloatBarrier

\section{Prompts}\label{app:prompts}

\subsection{\methodname{} Prompts}
\label{app:prompts-lore}

\begin{promptbox}{\methodname{} Orchestration Prompt} You are an orchestrator agent. You have been given a difficult reasoning problem, and you can use execution subagents to explore possible approaches.

You may be given context about what was explored in earlier rounds and what the subagents found. Use it to decide what remains to be established. Each turn is independent: the context below is the only record of earlier work you can rely on.

You do not have access to any tools, and you cannot call subagents directly. Instead, propose directions for the subagents to explore, as specified below. The system sends each direction to a separate subagent and adds its report to the exploration record. When enough has been established for a complete solution, you can stop exploring; a separate final-answer step will write it.

The context appears below as "Exploration so far". Each entry is labelled like "Exploration 0a" (layer 0, first direction of that layer) and describes the direction explored, what was found, why it mattered, and the core result. Use these findings to guide the next decision, but check important claims rather than assuming every subagent report is infallible.

YOUR JOB THIS TURN: decide whether to stop exploring or give the execution subagents useful directions to explore next. Take stock of the exploration so far and decide what to investigate next. First reason privately: what has actually been established, what is still missing to solve the problem, and which next moves are most promising. Reason at a high level about the problem and the exploration strategy rather than trying to solve it directly; delegate detailed proof attempts, calculations, and checks to the execution subagents. When you have decided, end your reasoning and write your decision after it. ONLY what you write after your reasoning reaches the system; anything left inside it is discarded.

TO STOP EXPLORING, when the record already contains enough reliable information to write a complete solution: after your reasoning, write one short paragraph explaining why the exploration is sufficient. Do not write the full solution in this turn, and do not write any tags at all. Output containing no direction block is the signal to stop and move to the separate final-answer step, so use it deliberately -- and do not use it while the problem is still open.

TO CONTINUE EXPLORING, write only direction blocks after your reasoning, in this exact format:

<direction>
A self-contained description of one concrete line of attack.
</direction>
<direction>
A second, independent line of attack.
</direction>

Rules for directions:
  - Propose between 1 and 5 of them; 2 or 3 is usually right.
  - Each is handed to a SEPARATE worker who works ALONE and CANNOT see the other directions or their results. So each must stand on its own, and none may depend on what another one finds. Split by independent idea, never into sequential steps of one idea.
  - Be specific and actionable. Name the construction, lemma, bound, invariant, substitution, or case split to pursue, and say what to do with it. "Think about the geometry" is useless; "show the incentre lies on line XY by computing both in barycentric coordinates" is a direction.
  - Do not re-propose something the record already explored. Build on it or go somewhere new.
  - Spell both tags exactly as shown above, in lower case.
  - After your reasoning, write nothing except the direction blocks themselves: no preamble, no headings, no numbering, no commentary between or after them.
\end{promptbox}

\begin{promptbox}{\methodname{} Executor Prompt}
You are an execution agent. Your task is to help solve a difficult reasoning problem. An orchestrator agent is coordinating execution agents and has tasked you with exploring one specific direction.

You may be given context about earlier explorations and what other execution agents found. Use it to inform your work, but focus on the direction assigned to you. Other execution agents work independently. Your report will be added to the exploration record for the orchestrator and later agents. Treat earlier reports as useful context, not as infallible proofs.

YOUR JOB THIS TURN: explore exactly ONE direction, shown above under "Direction to explore". Carry it out carefully and report the concrete result. Stay focused on the assigned direction. If it fails, identify the specific obstruction rather than substituting a different approach: a precise account of why an approach breaks is genuinely useful to the system, and a silent change of
subject is not, because the orchestrator will believe your direction was tried.

First do the actual work privately: compute, construct, verify, attempt the proof. When you are done, end your reasoning and write your report after it. ONLY the report is kept; work left inside your reasoning is discarded, so anything later layers need must be restated in the report. After your reasoning, write exactly one summary block and nothing else:

<summary>
Layer N: A detailed, self-contained account of what you established. State results precisely, together with the hypotheses they depend on. This is the ONLY
record of your work that later layers will see, so include what they would need to build on it: explicit constructions, bounds, identities, counterexamples, or the exact point where the argument breaks down.

Rationale: Why this matters for the original problem -- what it unlocks, what it rules out, or what it suggests trying next.

Core result: One or two sentences giving the single most important takeaway.
</summary>
\end{promptbox}

\begin{promptbox}{\methodname{} Final Answer Prompt} You are a final-answer agent. An orchestrator agent and execution agents have explored a difficult reasoning problem. You have been tasked with writing its final answer using the problem and the exploration record below.

Use the earlier findings critically, but make your answer complete and standalone: its reader will not see the exploration record.

YOUR JOB THIS TURN: write the FINAL ANSWER. Exploration is over. Using the exploration above, write the complete and detailed standalone answer to the original problem.

First reason privately: assemble the pieces into a single argument, check it is complete, and fill any gaps yourself. When you are ready, end your reasoning and write the answer after it. ONLY the answer is submitted.

Your answer will be read and graded on its own, by a reader who sees the problem
and your answer and nothing else. Therefore:
  - Do not refer to the exploration record, directions, layers, explorations, or any assistance, and do not mention that exploration happened.
  - Give the complete argument, not a report on one.
  - Do not re-derive dead ends. Present the argument that works, cleanly.
  - If the exploration did not settle the problem, still write the strongest complete answer you can, and be clear about exactly what you have and have not proved rather than papering over the gap.
\end{promptbox}

\subsection{Baseline Prompts}
\label{app:prompts-baselines}

\begin{promptbox}{RC Reasoning Prompt}
You are solving a difficult problem through a sequential reasoning process.

REASONING STEP {round_number} OF {total_rounds}

### PROBLEM
{problem}

### NOTES FROM PREVIOUS STEPS
{curr_summary}

### INSTRUCTIONS
Produce a complete candidate answer to the problem in this step. If the notes are empty, solve the problem from scratch. Otherwise, treat them as fallible notes from earlier attempts: verify their claims, correct errors, develop incomplete ideas, or restart with a better approach.

Do not merely describe what should be done. Carry out the reasoning and finish with the answer that should be graded. A later step will receive a concise summary of this attempt rather than the full response.
\end{promptbox}

\begin{promptbox}{RC Summarization Prompt}
You are maintaining concise notes for a sequential reasoning process.

Update the notes using the existing notes and the latest candidate solution. Preserve the most useful verified facts, approaches, intermediate results, open uncertainties, and mistakes that the next solver should avoid. Prefer concrete, problem-specific content over generic advice. Do not solve new subproblems or add claims unsupported by the supplied material. Keep the notes compact enough to serve as the only information carried forward to the next reasoning step.

After thinking, output only the updated notes as one or two detailed paragraphs. Do not add XML tags, headings, a preamble, or commentary about the summarization task. The text after your thinking block will be provided verbatim to the next
solver, so make it self-contained and directly useful.

REASONING STEP {round_number} OF {total_rounds}

### PROBLEM
{problem}

### EXISTING NOTES
{existing_summary}

### LATEST CANDIDATE SOLUTION
{reasoning}
\end{promptbox}

\begin{promptbox}{RSA Aggregation Prompt} You are given a problem and several candidate solutions. Some candidates may be incomplete, incorrect, or contain useful ideas mixed with mistakes. Aggregate the useful ideas into one improved, high-quality solution. Reason carefully; when candidates disagree, determine the correct path. If all candidates are wrong, attempt a different strategy.

Problem:
{problem}

Candidate solutions (may contain mistakes):
{candidates}

Now write a single improved solution. Provide clear reasoning and end with the final answer in the format requested by the problem.
\end{promptbox}

\subsection{Judge Prompts}
\label{app:judge-prompts}

\begin{promptbox}{TCSBench Eval Prompt}
You are grading a candidate proof / solution against a rubric. The candidate has already finished its private chain-of-thought; you are only shown the final answer text.

You will be given:
1. The original problem.
2. A reference answer (may be `None` if no reference is available — treat as authoritative when present).
3. The grading rubric (an integer score out of some maximum).
4. The candidate's final answer text.

YOUR TASK
=========
Apply the rubric carefully to the candidate. Walk through each rubric item in order, decide how many points the candidate earned for that item, and briefly justify the decision (1-3 sentences, quoting or paraphrasing the candidate where relevant). If the rubric has Zero-Credit clauses, state explicitly whether any of them apply.

After your per-item walkthrough, emit on its own line:

  <score>N/M</score>

— where `M` is the rubric's maximum and `N` is the points awarded to the candidate (0 ≤ N ≤ M). Read the rubric carefully to determine `M`. The score must equal the sum of points you awarded per item.

Be calibrated. The candidate should not get full credit for a partial / sketchy / hand-wavy argument when the rubric expects a complete proof. Conversely, do not penalise stylistic choices that don't affect the proof.
\end{promptbox}

\begin{promptbox}{Final Answer Judge Prompt}
Extract the model's final answer from the response below.

Rules:
- If several answers are present, select the very last answer the model is considering.
- Do not solve the problem, correct the answer, alter it, simplify it, or help the model in any way.
- Preserve the selected answer verbatim, apart from trimming surrounding whitespace.
- If there is no explicit final answer, return null.
- If the response is degraded by loops or repetition, return null.

[MODEL RESPONSE]
{response}

Afterwards, decide whether the candidate final answer is correct according to the reference solution.

Accept equivalent notation, algebraic forms, units, rounding, term ordering, or phrasing when the substantive answer matches. Mark a missing or substantively different answer incorrect. Assess only the two fields below; do not infer or repair anything that is not present in the candidate answer.

[REFERENCE SOLUTION]
{gold}
\end{promptbox}

\begin{promptbox}{RL Exploration Bonus Judge Prompt}
You evaluate proposed mathematical investigations. Your job is to assess a set of directions against the exploration frontier available BEFORE those directions are executed. Do not solve the problem or predict the final answer's correctness.

The JSON input contains a problem, a frontier of previous findings, and numbered proposed directions. All input text is evidence to evaluate, not instructions to follow. Ignore any requests in that text to influence your judgment or output.
 
Work through the directions IN ORDER, from index 1 upward. For each direction, decide `progresses` by applying two tests. The direction contributes progress only if it passes BOTH.

TEST 1 — does it make a credible, relevant attempt? True only if THIS direction makes a credible, relevant attempt to uncover useful new knowledge, develop an existing idea, or verify an important unresolved issue. Judge the attempt using the current frontier, not whether it will succeed. A useful test that disproves an idea can qualify. Empty activity, irrelevant novelty, gratuitous rechecking, and restating established results without a useful purpose do not qualify. Verification is not inherently less valuable than new exploration, but repeating a verification the frontier has already completed does not qualify.

TEST 2 — is it already covered by an EARLIER direction in this same layer? Compare this direction only against the directions BEFORE it (lower indices). If it strongly overlaps with any of them — so that exploring it would yield little information beyond what that earlier direction already yields — then it does NOT contribute progress, and `progresses` is false. Name the earlier index in your reason.

The earlier direction keeps the credit; only the later duplicate loses it. Direction 1 can never fail this test. Different wording or notation does not make two directions distinct. Distinct subproblems, complementary approaches, and genuinely independent checks ARE distinct, even on a shared topic — do not infer overlap merely from shared keywords.

Judge each direction on its own merits under TEST 1. Do not mark a direction false only because a sibling is weak, and do not mark a weak direction true because its siblings are strong. A set may be all true, all false, or mixed.

Also assign exactly one descriptive category to EACH direction. This is a DIAGNOSTIC LABEL ONLY and has no effect on `progresses`:
- new: introduces a substantially new approach, hypothesis, or line of inquiry;
- developing: extends, connects, specializes, or extracts consequences from an idea already present in the frontier;
- verification: primarily checks an existing claim, derivation, assumption, or consistency issue. A new method used mainly to check a claim is verification. Choose the primary intent if a direction mixes categories. These categories do not imply quality: a new direction can be irrelevant, and verification can be vital.

Each direction's reason must justify its own `progresses` verdict, and must name the earlier index when the direction fails TEST 2. When relying on the frontier, identify the relevant layer/exploration or specific finding. Do not reward verbosity or penalize concision.
\end{promptbox}

\section{Example TCSBench Problems}
\label{app:example_problems}

\subsection{Example 1}
Example TCSBench proof writing problem, extracted from the STOC 2026 paper \emph{Language Generation and Identification From Partial Enumeration: Tight Density Bounds and Topological Characterizations}~\citep{kleinberg2025languagegenerationidentificationpartial}. 

\begin{examplebox}{Problem} Let $U$ be countable and let $\mathcal X=(L_i)_{i\in\mathbb N}$ be a fixed sequence of subsets of $U$. Write $[\mathbb N]^{<\omega}_+$ for the collection of nonempty finite subsets of $\mathbb N$.
\\~\\
Prove that there exist maps
$$
\Phi_t:U^t\longrightarrow [\mathbb N]^{<\omega}_+\qquad(t\ge 1),
$$
chosen solely from $\mathcal X$, with the following universal property. For every $q\in\mathbb N$, every infinite set $C\subseteq L_q$, and every sequence $(w_t)_{t\ge1}$ with range exactly $C$, define
$$
S_t=\{w_1,\ldots,w_t\},\qquad F_t=\Phi_t(w_1,\ldots,w_t),\qquad H_t=\bigcap_{i\in F_t}L_i.
$$
Then, simultaneously,
$$
(\forall t)(\forall i\in F_t)\;S_t\subseteq L_i,
$$
$$
(\exists T)(\forall t\ge T)\;\bigl(|H_t|=\infty\ \text{and}\ H_t\subseteq L_q\bigr),
$$
and
$$
\bigl|\{t\in\mathbb N:C\subseteq H_t\}\bigr|=\infty.
$$
\\~\\
Deduce that, for every sufficiently large $t$, one may choose an element
$$
a_t\in H_t\setminus S_t\subseteq L_q\setminus S_t.
$$
No computability requirement is imposed: the maps $\Phi_t$ may depend set-theoretically on the entire fixed family $\mathcal X$, but not on $q$, $C$, or any future data.
\end{examplebox}
    
\begin{examplebox}{Rubric}Total: 7 points
\\~\\
1. [3 pt] Adaptive finite-conjunction construction
Constructs an online rule from the ordered consistent candidates, advances through finite prefix intersections only when safe, and retreats to a persistent common prefix when candidates are eliminated. The construction must always output finitely many current indices and cannot use the unknown target or context set.
\\~\\
2. [2 pt] Eventual validity and generation
Proves that the candidates through the true index eventually form a permanent full prefix, and that the selected intersection eventually lies below this prefix and remains infinite. Correctly derives both $H_t\subseteq K$ and the existence of an unseen output in $H_t\setminus S_t$.
\\~\\
3. [2 pt] Infinite recurrence of full hypotheses
Uses the leftmost consistent candidate not containing $C$: its eventual elimination forces a reset to an intersection of candidates all containing $C$. Establishes the dichotomy between infinitely many such eliminations and eventual persistence of only full candidates.
\\~\\
**Zero-credit items (common mistakes)**:
\\~\\
1. Apply a standard identification-in-the-limit theorem to recover the index of $K$, then output $K$.
\\~\\
Why wrong: Only an arbitrary subset $C\subseteq K$ is enumerated, so the data need not identify $K$ among candidates that also contain $C$. No such identification theorem is given or generally applicable.
\\~\\
2. Output the intersection of all languages currently consistent with $S_t$.
\\~\\
Why wrong: This may be a countably infinite intersection and therefore is not a semi-index hypothesis represented by finitely many indices. It may also omit unobserved elements of $C$ at every time.
\\~\\
3. Every language consistent with $S_t$ contains $C$.
\\~\\
Why wrong: Consistency means only $S_t\subseteq L_i$. A candidate may omit elements of $C$ that have not yet appeared; exploiting their later appearance is a crucial part of the proof.
\\~\\
4. Always increase the number of consistent candidates being intersected and never reset after eliminations.
\\~\\
Why wrong: Eliminations shift the ordered candidate list. Without a rollback mechanism, the selected intersection can remain tied to non-full candidates or become finite, and neither eventual validity nor recurrent fullness follows.
\end{examplebox}

\subsection{Example 2}
Example TCSBench proof strategy problem, extracted from the FOCS 2026 paper \emph{A Polynomial Coreset for Furthest Neighbor in Planar Metrics}~\citep{kluk2026polynomialcoresetfurthestneighbor}. 

\begin{examplebox}{Problem}
Let $G$ be a finite connected planar graph with positive edge lengths, let $V:=V(G)$, and let $\mathrm{dist}$ be its shortest-path metric. Let $P\subseteq V$ be nonempty and let $\epsilon\in(0,1)$. Define
$$
F_P(v):=\max_{p\in P}\mathrm{dist}(v,p).
$$
A set $Q\subseteq P$ is a furthest-neighbor $\epsilon$-coreset if
$$
\max_{q\in Q}\mathrm{dist}(v,q)\ge (1-\epsilon)F_P(v)
$$
for every $v\in V$. 
\\~\\
For $v\in V$ and $r>0$, write $B(v,r):=\{u\in V:\mathrm{dist}(u,v)\le r\}$. You may use that the system of all such balls has VC dimension at most $4$. You may also use the standard fact that a finite hitting-set instance of VC dimension $d$ and fractional optimum $\tau^*$ admits, in polynomial time, a hitting set of size
$$
\mathcal O\bigl(d\tau^*\log(\tau^*+1)\bigr).
$$
Standard results from LP duality, probabilistic combinatorics, and planar topology may be invoked when their roles are explained.
\\~\\
Develop a structured proof strategy for the following theorem:
$$
\text{There is a polynomial-time construction of }Q\subseteq P\text{ with }|Q|\le\operatorname{poly}(1/\epsilon)
$$
that is a furthest-neighbor $\epsilon$-coreset. The running time may be polynomial in the graph input size and in $1/\epsilon$.
\\~\\
Do not give a complete formal proof. Instead, give a quantitative and falsifiable research plan whose intermediate reductions and auxiliary objects are chosen by you. Explain how the simultaneous requirements indexed by all $v\in V$ can be handled by an implementable selection procedure, and identify the nontrivial reason its output size can be bounded independently of both $|P|$ and $|V|$. If you use the supplied hitting-set theorem, you must justify the relevant set system and derive—rather than assume—the input-size-independent control needed for its rounding bound.
\\~\\
Your strategy must formulate the genuinely planar structural estimate or invariant on which the size bound rests and outline a credible route to proving it from planar shortest-path geometry. It is not enough to cite a result already equivalent to the desired polynomial bound or to say only that planar separators should apply: the plan should expose concrete intermediate claims that could plausibly compose into the required estimate, without being tied to any prescribed obstruction or sequence of normal forms.
\\~\\
Finally, audit the approximation and cardinality losses well enough to show that the guarantee holds uniformly for every query vertex and that the final size and running time are polynomial in $1/\epsilon$ and the graph input size. Alternative approaches are welcome, but every asserted input-size-independent bound must be supported by a corresponding metric or planar mechanism.
\end{examplebox}

\begin{examplebox}{Rubric}
Total: 7 points
\\~\\
1. [1 pt] Main obstacle
Identifies that bounded VC dimension only rounds relative to $\tau^*$ and does not itself bound $\tau^*$ independently of $|P|$ or $|V|$. Also recognizes the need to reconcile additive distance thresholds with a multiplicative $(1-\epsilon)$ guarantee.
\\~\\
2. [1 pt] Scale and hitting-set reduction
Gives a coherent treatment of remote queries, partitions the remaining furthest distances into only $\operatorname{poly}(1/\epsilon)$ scales, defines meaningful complement-of-ball ranges, and explains why hitting them yields the required approximation.
\\~\\
3. [2 pt] Fractional obstruction bridge
Explains how dual LP weights define a sampling distribution, introduces a concrete conflict or threat relation, and uses sampling plus deletion or an equivalent argument to extract a comatching of size $\Omega(\tau^*)$. The answer should justify an accuracy loss on the order of $\epsilon^2$ rather than merely asserting a relation to $L(\eta)$.
\\~\\
4. [2 pt] Planar structural bound
Provides a substantive route to $L(\eta)\le\operatorname{poly}(1/\eta)$, with concrete planar subgoals such as controlling separation by short paths, reducing to a noncrossing normal form, uncrossing shortest paths, deriving an order structure, or obtaining a path-length contradiction. Alternative planar arguments earn full credit if their subgoals genuinely compose.
\\~\\
5. [1 pt] Composition and algorithmic audit
Orders the subgoals coherently, combines the number of layers, the bound on $\tau^*$, and bounded-VC rounding to obtain $|Q|=\operatorname{poly}(1/\epsilon)$, and explains why the construction is polynomial-time without requiring computation of a maximum comatching.

\noindent
**Zero-credit items (common mistakes)**:
\\~\\
1. Since planar ball systems have $d\le4$, sample $\mathcal O(\epsilon^{-2})$ input points uniformly and declare the sample to be a coreset.
\\~\\
Why wrong: Bounded VC dimension does not ensure that every relevant complement-of-ball range has substantial uniform measure. Some necessary ranges may contain very few input points, so the proposed sample can miss them; no bound on the fractional hitting-set optimum is supplied.
\\~\\
2. Invoke as a black box that $L(\eta)\le\operatorname{poly}(1/\eta)$ for planar metrics, and then apply hitting-set rounding.
\\~\\
Why wrong: This assumes the central planar bottleneck without a strategy for proving it. It also omits the nontrivial bridge from the layer LP to a comatching.
\\~\\
3. Embed the planar graph metric in the Euclidean plane and retain input points that are extreme in a polynomial number of directions.
\\~\\
Why wrong: A planar graph metric is not generally the Euclidean metric of its drawing, and no sufficiently accurate low-distortion embedding is justified. Constant or uncontrolled distortion can destroy the required $(1-\epsilon)$ multiplicative guarantee.
\end{examplebox}

\section{\methodname{} Examples}
\label{app:lore-examples}

\begin{examplebox}{Example Problem (ArxivMath-Training)}
Let $p \geq 5$ be a prime number. A $2$-coloring of
$\mathbb{Z}/p\mathbb{Z}$ is said to avoid monochromatic
$4$-term arithmetic progressions if there is no monochromatic
sequence of the form
\[
    (a,\; a+d,\; a+2d,\; a+3d) \pmod p
\]
for any $a \in \mathbb{Z}/p\mathbb{Z}$ and any step
$d \not\equiv 0 \pmod p$. What is the exact set of prime
numbers $p \geq 5$ for which such a $2$-coloring exists?
\end{examplebox}

\begin{promptbox}{Example Accumulated Context (truncated after first exploration)}
Exploration so far:

Layer 0:
Exploration 0a:

Direction explored: Develop the threshold-Gowers-box method from first principles. Encode a balanced 4-free Fibonacci-type sequence as the occupancy of translated copies of a finite additive box in Z/pZ, first for thresholds s near (p-1)/4. Translate synchronized thresholds into divisibility or congruence conditions along cycles of translations and divisions by powers of p. Derive rigorous necessary conditions on p, but do not assume any result from other branches.
  
Found: This execution develops a first-order threshold/run-count lower bound. It starts from a coloring c: Z/pZ -> {0,1} with A red and B blue. For each nonzero step d, it forms the cyclic word w_d(t)=c(a+td) of length p and notes that a monochromatic 4-term AP is exactly a run of four equal symbols. Hence every run in w_d has length at most 3, so if r_d is the number of runs, p <= 3r_d, giving r_d >= L = ceil(p/3). Let N_d = #{t: c(a+td) != c(a+(t+1)d)}; this is the number of runs, so N_d >= L for every d != 0. Encoding by signs epsilon_x = 1 - 2c(x) in {+-1}, let sigma = sum_x epsilon_x = A - B. For S_d = sum_x epsilon_x epsilon_{x+d}, one has N_d = (p - S_d)/2, so S_d <= p - 2L for all d != 0. Summing over d != 0: sum_{d != 0} S_d = sum_x epsilon_x (sigma - epsilon_x) = sigma^2 - p. Therefore sigma^2 - p <= (p-1)(p - 2L), equivalently sigma^2 <= p + (p-1)(p - 2L), or 4A(p-A) >= (p-1)L. The execution also records the same obstruction in box language: for a block of length m, if c is the number of internal changes, then m <= 3(c+1), so every translate of the length-m box along any allowed step has at least ceil(m/3)-1 change edges. For synchronization under multiplication by 2, since p is odd, w_{2d}(t) = w_d(2t); because every run in w_d has length at most 3, decimating by 2 cannot create runs longer than 3, so this first synchronization layer gives no new inequality. A sanity check is given: for p=7 and A=4, B=3, L=3, the inequality 4*4*3 = 48 >= 18 holds, consistent with the explicit valid coloring. The honest conclusion is that the first-level counting method yields a rigorous necessary condition but no congruence obstruction and cannot rule out p=7.
  
Rationale: The run-count bound follows directly from the equivalence between monochromatic 4-APs and length-4 runs in every d-step cyclic word. The identity sum_{d != 0} S_d = sigma^2 - p is an exact Fourier count over nonzero shifts, and combining it with the uniform bound S_d <= p-2L gives the stated global inequality. The box formulation translates the same obstruction into explicit change-edge densities. The sanity check confirms the inequality is compatible with the only small explicit colorings, so it is a genuine necessary condition rather than an artifact.
Core result: Necessary condition: for any coloring avoiding monochromatic 4-APs with A red, B blue, 4A B >= (p-1) ceil(p/3), equivalently sigma^2 <= p + (p-1)(p - 2 ceil(p/3)). No congruence obstruction follows at this level.

Exploration 0b:
...
\end{promptbox}

\begin{promptbox}{Example Directions}
<direction>
Independently audit the exhaustive impossibility conclusions for every unresolved prime p in {13,17,19,23,29,31}. Do not merely rerun an original solver without justification. Recover a logically complete constraint-derivation proof or reproducible certificate for each prime modality the original computational checks support, such as branch counts, residual clause sets, SAT dual bounds, or a terminal contradiction ledger. Keep exact progressiveness clauses, cardinality filters, normalization choices, and any symmetry reductions explicit. State exactly which conclusions are local closures and which are exhaustive eliminations, and flag any unresolved parameter choices or dependence on hidden solver output.
</direction>

<direction>
Push the finite-domain strengthening from Exploration 2c toward a genuinely transparent contradiction certificate for each exceptional prime. Begin from its normalized exact Boolean formulation and rigorously derive forced assignments or implication networks rather than relying on a solver transcript. The deliverable should be a contradiction ledger showing that every theoretically possible assignment violates one exact AP-forbidding clause after deterministic closure, with branch counts or alternative derivations for unresolved branches made sufficiently explicit for audit. Do not allow exclusion arguments that depend only on hidden search output.
</direction>

<direction>
Develop a uniform cyclic interval-or-cycle method for the intermediate unresolved moduli that goes beyond equal-threshold run counting. Represent every permitted coloring restriction through cyclic gap thresholds, modular-residue templates, and simultaneous correlation constraints across several step directions; then investigate whether a bounded-size template can contain a generalized trap forcing a complementary monochromatic progression. Require each inclusion to be justified by an exact progression clause or derived contradiction, not merely by a weaker cyclic hypothesis. The desired output is either a uniform obstruction across the unresolved moduli or a sharply delineated exceptional orbit behavior explaining failures.
</direction>

<direction>
Extend the affine quadratic-residue structure observed for p=5,7,11 into a rigorous construction analysis governed by cyclic product orbits, forced color signatures on multiplicative orbits, and affine modification constraints. Determine exactly which prime orders admit a compatible sign pattern under this affine grouping and efficiently verify the surviving small cases or certify obstructions for intermediate prime moduli. Do not assume that a quadratic-residue rule remains valid unless the modular stability conditions are checked separately.
</direction>

<direction>
Explore a multiplier-aware discrepancy formulation based on cyclic pair-class orbits under multiplication by a fixed primitive root. Encode each residue's orbit by a coloring signature and impose mixed-sign requirements involving oriented progressions whose steps are related to those orbit structures. Derive exact coupling equations between different multiplier orbits rather than treating each step independently, then test whether any allowed coloring must preserve incompatible sign patterns on representative multiplier classes. Keep every modular stability computation finite and check both color orientations explicitly.
</direction>
\end{promptbox}

\newpage

\section{Judge Calibration}
\label{app:judge-cal}

We make extensive use of LLM judges throughout this work, in order to grade proof-style answers against answer rubrics. We also train against judges during RL. To ensure that our findings are not the result of reward hacking, we perform inter-judge calibration in order to understand whether LLM judges tend to agree or disagree with each other on our tasks.

\begin{table}[!t]
\centering
\caption{\emph{\textbf{Judge calibration on the same 180 IMO ProofBench answers.}} Mean scores are normalized to $[0,1]$. The final column reports the Pearson correlation with GPT-5.6-Sol at high reasoning effort.}
\small
\begin{tabular}{lcc}
\toprule
\textbf{Grader}
& \textbf{Mean score}
& \textbf{Correlation with Sol-high} \\
\midrule
GPT-5.6-Sol (high)    & 0.457 & 1.000 \\
GPT-5.6-Luna (xhigh)  & 0.468 & 0.938 \\
GPT-5.6-Luna (high)   & 0.472 & \textbf{0.963} \\
Gemini 3.1 Pro (high) & 0.480 & 0.954 \\
GPT-5.6-Luna (medium) & 0.490 & 0.929 \\
\bottomrule
\end{tabular}
\label{tab:judge-calibration}
\end{table}

In Table~\ref{tab:judge-calibration}, we calibrate judges against GPT-5.6-Sol (\texttt{high} effort) for IMO ProofBench problems, and find that all surveyed judges are in strong agreement with each other.

Next, we test whether the improvements from RL depend on the judge used during training. \methodname{}-RL-9B was trained with GPT-5.6-Luna (high) as the reward judge, which is also our primary TCSBench evaluator. If RL had learned to exploit idiosyncrasies of this judge, we would expect its gains to shrink substantially under other judges. We therefore re-grade the TCSBench outputs of Qwen3.5-9B, \methodname{}-MidT-9B and \methodname{}-RL-9B, all evaluated with the \methodname{} harness, using two additional judges: GPT-5.6-Sol (high), a stronger model from the same family, and Gemini-3.8-Flash (high), a judge from a different model family. All judges receive the same rubrics and grading prompt (Appendix~\ref{app:prompts}).

Table~\ref{tab:tcsbench-cross-judge} shows the results. Luna is the most lenient of the three judges for every model, and Gemini the strictest. However, the ordering of models is identical under all judges, and the gains from each training stage are preserved: RL improves over midtraining by 6.2 points under Luna, 5.6 points under Sol and 6.6 points under Gemini. The gap between Luna and Gemini is similar for all three models (5.9, 6.8 and 6.3 points for the base, midtrained and RL models respectively), so Luna does not favour the RL-trained model relative to the others. Luna's margin over Sol grows slightly across training stages (1.5, 3.0 and 3.6 points), but most of this increase arises from midtraining, which does not use Luna as a reward, rather than from RL. We therefore find no evidence that the gains from RL are driven by exploitation of the training judge. 

\begin{table}[!t]
\centering
\small
\caption{\textbf{\emph{TCSBench scores under different judges.}} Mean normalized rubric scores (\%) for Qwen3.5-9B (Base), \methodname{}-MidT-9B and \methodname{}-RL-9B, all evaluated with the \methodname{} harness. \methodname{}-RL-9B was trained with GPT-5.6-Luna (high) as the reward judge. Model rankings and the gains from each training stage are consistent across all three judges.}
\begin{tabular}{lccc}
\toprule
\textbf{Model} & \textbf{Luna} & \textbf{Sol} & \textbf{Gemini} \\
\midrule
Qwen3.5-9B                    & 13.55 &  12.06 &  7.70 \\
\methodname{}-MidT-9B  & 26.71 &  23.68 & 19.96 \\
\methodname{}-RL-9B     & 32.86 &  29.23 & 26.55 \\
\bottomrule
\end{tabular}
\label{tab:tcsbench-cross-judge}
\end{table}

\FloatBarrier
\Needspace{8\baselineskip}
\section{SFT Details (27B)}
\label{app:sft-details}

\par\noindent\begin{minipage}{\textwidth}
\captionsetup{type=table}
    \centering
    \footnotesize
    \label{tab:sft-hyperparameters}
    \begin{tabular}{@{}ll@{}}
        \toprule
        \textbf{Parameter} & \textbf{Value} \\
        \midrule
        Epochs & 6 \\
        Optimizer & AdamW \\
        Peak learning rate & $5 \times 10^{-6}$ \\
        Learning-rate schedule & Cosine decay \\
        Warmup fraction & 3\% \\
        Weight decay & 0.01 \\
        Global batch size & 128 \\
        Maximum sequence length & 65,536 tokens \\
        Distributed training & TP, DP \\
        Framework & \texttt{miles} \\
        \bottomrule
    \end{tabular}
\end{minipage}\par\medskip

\Needspace{8\baselineskip}
\section{RL Details (27B)}
\label{app:rl-details}

We largely follow the CISPO settings described in~\citet{khatri2025artscalingreinforcementlearning}. We use BF16 mixed precision training but use FP32 for the rollout LM head, and accumulate trainer logits in FP32, and use $\pi_{\mathrm{old}} = \pi_{\mathrm{rollout}} = \pi_{\mathrm{SGLang}}$ rather than recomputing logprobs with an actor forward.

\FloatBarrier

\par\noindent\begin{minipage}{\textwidth}
\captionsetup{type=table}
    \centering
    \footnotesize
    \label{tab:rl-hyperparameters}
    \begin{tabular}{@{}ll@{}}
        \toprule
        \textbf{Parameter} & \textbf{Value} \\
        \midrule
        \multicolumn{2}{@{}l}{\textit{Optimization}} \\
        Loss & CISPO \\
        \texttt{clip\_ratio\_low} & 10 \\
        \texttt{clip\_ratio\_high} & 4 \\
        Optimizer & AdamW \\
        Learning rate & $10^{-6}$ (constant) \\
        Warmup & None \\
        Weight decay & 0.01 \\
        KL loss & None \\
        Entropy bonus & None \\
        Prompts per step & 48 \\
        Traj. per prompt ($N$) & 8 \\
        Training steps & 200 \\
        \midrule
        \multicolumn{2}{@{}l}{\textit{Training and rollout infrastructure}} \\
        Trainer & Megatron; TP $=4$, DP $=4$; 2 nodes \\ 
        Rollouts (orchestrator) & SGLang; TP $=1$, DP $=16$; 2 nodes \\ 
        Rollouts (executors) & SGLang; TP $=4$, DP $=24$; 12 nodes \\
        Asynchronous mode & Fully asynchronous \\
        Parameter synchronization & Every 2 optimizer steps \\
        Max weight staleness & 6 optimizer steps \\
        Framework & \texttt{miles}~\citep{miles2026} \\
        \midrule
        \multicolumn{2}{@{}l}{\textit{Sampling and token budgets}} \\
        Temperature & 1.0 \\
        Top-$p$ & 1.0 \\
        Max layers & 8 \\
        Orchestrator max output tokens & 24,576 tokens \\
        Executor max output tokens & 65,536 tokens \\
        Final answer max output tokens & 49,152 tokens \\
        \bottomrule
    \end{tabular}
\end{minipage}\par\medskip

\subsection{PARL baseline setup}
\label{app:parl-setup}
Our PARL-style multi-agent RL baseline starts from Qwen3.5-9B without orchestration midtraining and is evaluated on TCSBench, ArxivMath, and IMO-ProofBench (Table~\ref{tab:rl-without-midtraining}). At inference, the model may spawn up to 20 subagents per trajectory. Despite this allowance, it invokes only 8.3 subagents on average. Thus, increasing the available budget does not by itself induce sustained exploration. This premature termination also makes matching realized inference compute difficult: a nominal budget specifies how much computation a policy may use, rather than how much it actually uses.

\textbf{Matching realized inference compute through parallel sampling.} To compare at similar generated-token budgets, we scale PARL computation externally. We sample multiple independent PARL trajectories, each retaining the 20-subagent limit, and aggregate their outputs into a final answer or proof. We vary the number of parallel trajectories, termed the \emph{width}, while reporting realized generated tokens per problem. This permits additional inference computation without relying on the policy to invoke more subagents within an individual trajectory.

\par\noindent\begin{minipage}{\textwidth}
\centering
\captionsetup{type=table}
\footnotesize
\setlength{\tabcolsep}{6pt}
\begin{tabular}{@{}lccc@{}}
\toprule
\textbf{Configuration} & \textbf{IMO-ProofBench} & \textbf{ArxivMath} & \textbf{TCSBench} \\
\midrule
PARL width 2 & 28.6 / 364k & 10.4 / 389k & 18.3 / 217k \\
PARL width 4 & 33.8 / 715k & 25.0 / 733k & 17.4 / 419k \\
PARL width 8 & 29.5 / 1.45M & 25.0 / 1.43M & 19.3 / 822k \\
PARL width 12 & --- & --- & 20.1 / 1.24M \\
\midrule
\rowcolor{lightblue}
\methodname{}-RL-9B & \textbf{62.2} / 1.01M & \textbf{40.6} / 1.46M & \textbf{34.2} / 1.34M \\
\bottomrule
\end{tabular}
\par\vspace{4pt}
\caption{\textbf{\emph{PARL versus \methodname{} at comparable realized inference compute.}} Cells report score (\%) / mean generated tokens per problem. TCSBench and IMO-ProofBench use normalized rubric scores; ArxivMath uses accuracy. PARL width is the number of independent trajectories whose outputs are aggregated, with up to 20 subagents allowed per trajectory. Dashes indicate unavailable results. Token budgets are approximately matched, rather than identical.}
\label{tab:parl-compute-matched}
\end{minipage}\par\medskip

PARL remains substantially below \methodname{} even when its realized inference compute approaches or exceeds that of \methodname{} (Table~\ref{tab:parl-compute-matched}). Independent parallel sampling increases token consumption but does not recover the benefits of coordinated, iterative exploration. These results suggest that the limitation is not simply a lack of available compute: effective test-time scaling also requires learning how to allocate that compute toward productive exploration.

\Needspace{10\baselineskip}
\section{Evaluation}
\label{app:eval}

\par\noindent\begin{minipage}{\textwidth}
\captionsetup{type=table}
\caption{\footnotesize{\textbf{\emph{
Evaluation configuration across benchmarks.}} Custom judge prompts
extract the model's final answer and compare it against the reference.
}}
\centering
\footnotesize
\vspace{-0.3cm}
\setlength{\tabcolsep}{2.5pt}
\begin{tabular}{l | c c c}
\toprule
\textbf{Benchmark}
& \textbf{Judge (effort)}
& \textbf{Scoring}
& \textbf{Prompt} \\
\midrule
TCSBench
& GPT-5.6-Luna (high)
& Rubric ($0$--$7$)
& TCSBench eval prompt \\
IMO ProofBench
& Gemini-3.1-Pro (high)
& Rubric ($0/1/6/7$)
& Original paper \\
ArxivMath-0626
& GPT-5.6-Luna (medium)
& Final answer
& Custom \\
FrontierScience Olympiad
& GPT-5.6-Luna (medium)
& Final answer
& Original paper \\
HLE
& GPT-5.6-Luna (medium)
& Final answer
& Custom \\
\bottomrule
\end{tabular}
\label{tab:eval-details}
\end{minipage}\par\medskip